\documentclass{article}
\ifdefined\pdftexversion
\pdfoutput=1
\fi

\usepackage[T1]{fontenc}
\usepackage[expansion=false]{microtype}
\usepackage{graphicx}
\usepackage{booktabs}
\usepackage[table]{xcolor}
\usepackage{amsmath,amssymb,amsthm,mathtools}
\usepackage{enumitem}
\usepackage{hyperref}

\usepackage{adapolar_preprint}
\DeclareMathAlphabet{\mathcal}{OMS}{cmsy}{m}{n}

\definecolor{adapolarbg}{HTML}{EEF4FA}
\definecolor{oxfordnavy}{HTML}{145094}
\definecolor{brickred}{HTML}{C74F1D}

\AtBeginDocument{%
  \setlength{\abovedisplayskip}{5.0pt plus 1.5pt minus 1.5pt}%
  \setlength{\belowdisplayskip}{5.0pt plus 1.5pt minus 1.5pt}%
  \setlength{\abovedisplayshortskip}{2.5pt plus 1pt minus 1pt}%
  \setlength{\belowdisplayshortskip}{3.5pt plus 1pt minus 1pt}%
}
\newcommand{\adapolar}{\textsc{AdaPolar}}
\newcommand{\R}{\mathbb{R}}
\newcommand{\E}{\mathbb{E}}
\newcommand{\tr}{\operatorname{tr}}
\newcommand{\diag}{\operatorname{diag}}
\newcommand{\polar}{\operatorname{polar}}
\newcommand{\clip}{\operatorname{clip}}

\newtheorem{theorem}{Theorem}[section]
\newtheorem{proposition}[theorem]{Proposition}
\newtheorem{lemma}[theorem]{Lemma}

\preprinttitlerunning{AdaPolar: Noise-Aware Polar Optimization for Deep Learning}

\begin{document}

\twocolumn[
\preprinttitle{AdaPolar: Noise-Aware Polar Optimization for Deep Learning}

\preprintsetsymbol{corr}{*}

\begin{preprintauthorlist}
\preprintauthor{Mingyu Gao}{scir,hit}\quad
\preprintauthor{Yijun Liu}{scir,hit}\quad
\preprintauthor{Changhong Cai}{dlut}\quad
\preprintauthor{Youxin Jiang}{scir,hit}\par\vspace{2pt}
\preprintauthor{Yilin Wang}{hit}\quad
\preprintauthor{Qingfu Zhu}{scir,hit}\quad
\preprintauthor{Wanxiang Che}{scir,hit,corr}\par\vspace{5pt}
{\small\textsuperscript{1}\,Research Center for Social Computing and Information Retrieval (SCIR)\quad
\textsuperscript{2}\,Harbin Institute of Technology, Harbin, China\par\vspace{1.5pt}
\textsuperscript{3}\,School of Mathematical Sciences, Dalian University of Technology, Dalian, China}\par\vspace{3.5pt}
{\scriptsize\ttfamily \{mygao,yijunliu,yxjiang,qfzhu,car\}@ir.hit.edu.cn\quad cch20050630@mail.dlut.edu.cn\quad 2023112963@stu.hit.edu.cn}
\end{preprintauthorlist}

\preprintaffiliation{scir}{Research Center for Social Computing and Information Retrieval (SCIR)}
\preprintaffiliation{hit}{Harbin Institute of Technology, Harbin, China}
\preprintaffiliation{dlut}{School of Mathematical Sciences, Dalian University of Technology, Dalian, China}

\preprintcorrespondingauthor{Wanxiang Che}{car@ir.hit.edu.cn}

\preprintkeywords{Matrix Optimization, Polar Decomposition, Adaptive Preconditioning, Stochastic Gradient Noise, Deep Learning}

\vskip 0.12in
]

\printAffiliationsAndNotice{}

\begin{abstract}
A small singular value of a stochastic gradient can reflect either a weak, persistent learning signal or minibatch noise---two cases calling for opposite updates. Because raw singular energy multiplies cross-batch persistence by directional scale, large-scale noise can outrank weak steady signals and damping raw momentum suppresses the wrong modes. \adapolar{} follows one principle: \emph{equalize gradient scales first, then shape the singular spectrum}. Short-axis preconditioning ($k = \min(m,n)$) removes scale skew without $\mathcal{O}(m^2)$ states, turning selective polar shrinkage from hurting raw momentum into improving whitened updates even under optimized learning-rate schedules. Across basis refreshes, one scalar per row keeps rotated moments realizable, while our order-preserving quintic and online noise floor combine implicit and adaptive shrinkage into \textbf{two tall polar GEMMs} under \textbf{one shared base learning rate}. Pretraining \texttt{LLaMA-1.2B} ($25.2\text{B}$ tokens), \adapolar{} reaches $2.4460$ validation loss, matches AdamW using \textbf{$35\%$ fewer tokens} ($1.53\times$) and \textbf{$32\%$ less wall time} ($1.48\times$; $+3.7\%$ full-run overhead), and transfers with unchanged defaults across heavy-tail noise, vision, $4\,\text{kHz}$ nanopore decoding, and LoRA.
\end{abstract}

\section{Introduction}
\label{sec:intro}

Matrix-aware optimizers have reshaped deep network training by changing how update energy is distributed across singular directions of a weight matrix $W \in \R^{m \times n}$. Muon~\citep{jordan2024muon,liu2025muonscalable} observed that SGD and Adam updates have large condition numbers dominated by a few modes, proposing to orthogonalize momentum toward $M_t(M_t^\top M_t)^{-1/2}$ so every nonzero singular mode receives unit gain~\citep{li2025normuon,pethick2025scion}.

\begin{figure*}[t]
\centering
\includegraphics[width=0.98\textwidth]{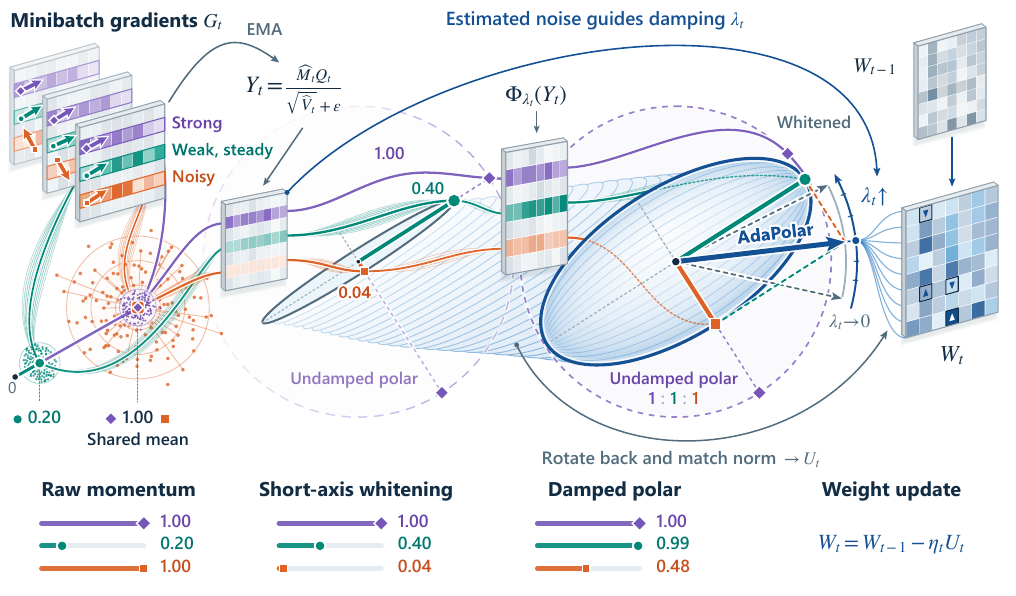}
\vspace{-10pt}
\caption{\textbf{\adapolar{} favors a weak, consistent signal over a noisy mode with five times its raw momentum.} Across $144$ minibatches, the strong (purple) and noisy (orange) modes share mean $1.00$ but differ in spread, while the weak mode (green, mean $0.20$) repeats steadily (radii $\propto \mathrm{std}^{1/4}$). Dashed circles mark undamped polar ($1{:}1{:}1$). Short-axis whitening rescales amplitudes to $(1.00, 0.40, 0.04)$, and damped polar $\Phi_{\lambda_t}$ ($\delta_0{=}0.12$) elevates the weak steady signal to $0.99$ while curbing the noisy mode to $0.48$.}
\label{fig:hero}
\vspace{-4pt}
\end{figure*}

Under stochastic gradients, however, mapping every nonzero singular value to $1$ raises a basic question: \emph{which singular directions actually deserve equal amplification?} Recent studies report seemingly opposite empirical findings. In clean language model speedruns, \citet{goyal2026spectrally} find that amplifying tiny singular modes drives most of Muon's gain, and \citet{chaitanya2026finegrained} show that sub-threshold bulk modes remain positively aligned with reference gradients. Conversely, in low-SNR reinforcement learning and noisy regimes, \citet{fan2026pion} and \citet{yang2026prism} find that flattening the spectral tail degrades training---with \citet{yang2026prism} and \citet{milsom2026muontikh} noting that scalar Tikhonov damping directly on raw Muon momentum fails to improve or degrades validation loss.

Figure~\ref{fig:hero} explains why both observations coexist: raw singular values confound \emph{gradient scale} with \emph{cross-batch directional consistency}. Because raw momentum multiplies consistency by channel scale, a weak signal that repeats steadily across minibatches (green, raw $0.20$) can appear far smaller than high-variance noise inflated by large scale (orange, raw $1.00$). Thresholding raw singular values thus suppresses genuine weak signal while sparing large-scale noise ($0.20 < 1.00$); short-axis whitening first reverses their order ($0.40$ vs.\ $0.04$) so damped polar elevates the steady signal ($0.99$) while curbing noise ($0.48$). Coordinate or Kronecker preconditioners---AdamW~\citep{kingma2015adam,loshchilov2019decoupled}, Shampoo~\citep{gupta2018shampoo}, and SOAP~\citep{vyas2025soap}---equalize scales without flattening singular skew ($\mathcal{O}(m^2+m^3/F)$ tall-axis cost), whereas hybrids such as Muon$^2$~\citep{liu2026muon2} and SOAP-Muon~\citep{vyas2025soapmuon} run undamped Newton--Schulz after rescaling, re-inflating whitened noise tails.

\adapolar{} turns this principle---\emph{equalize gradient scales first, then shape the singular spectrum}---into a practical optimizer in three steps (Table~\ref{tab:taxonomy}, Figure~\ref{fig:mechanism}):
\begin{enumerate}[leftmargin=12pt,itemsep=1.5pt,topsep=1.5pt]
\item \textbf{Why and when damping works (\S\ref{sec:motivation}, \S\ref{sec:stage1_polar}; Figure~\ref{fig:mechanism}a):} Short-axis whitening ($k = \min(m,n)$) removes directional scale skew without $\mathcal{O}(m^2)$ states, flipping scalar shrinkage from hurting raw momentum to improving whitened polar---even under hindsight-optimal LR schedules (App.~\ref{app:scalar_and_reversal})---while matching unknown-axis $k\times k$ filters up to $\mathcal{O}(\frac{1}{km})$ (Theorem~\ref{thm:affine}).
\item \textbf{Consistent moments across refreshes (\S\ref{sec:carry}; Figure~\ref{fig:mechanism}b):} Refreshing an eigenbasis breaks moment validity under SOAP's diagonal permutation, while naive diagonal rotation smears coherent gradients. Rotating the known mean as a vector and diffusing only the Schur residual (\texttt{carry}) keeps moments realizable using one scalar per row (Theorem~\ref{thm:schur}).
\item \textbf{Two-GEMM shrinkage under one LR (\S\ref{sec:monotone_s8}; Figure~\ref{fig:mechanism}c):} Statistical damping bounds $(k\times k)$ Gram conditioning so our $5$-step monotone quintic (\texttt{Monotone-Q5}) eliminates \texttt{NS5}'s gain inversions, retains $\ge 98.38\%$ of optimal one-step alignment under matched update and risk budgets (Theorem~\ref{thm:s8}), and fuses into \textbf{$2$ tall polar GEMMs} under \textbf{one shared base LR $\eta_0$}.
\end{enumerate}

\section{Singular Values and Directional Reliability}
\label{sec:motivation}

\begin{figure*}[t]
\centering
\includegraphics[width=0.98\textwidth]{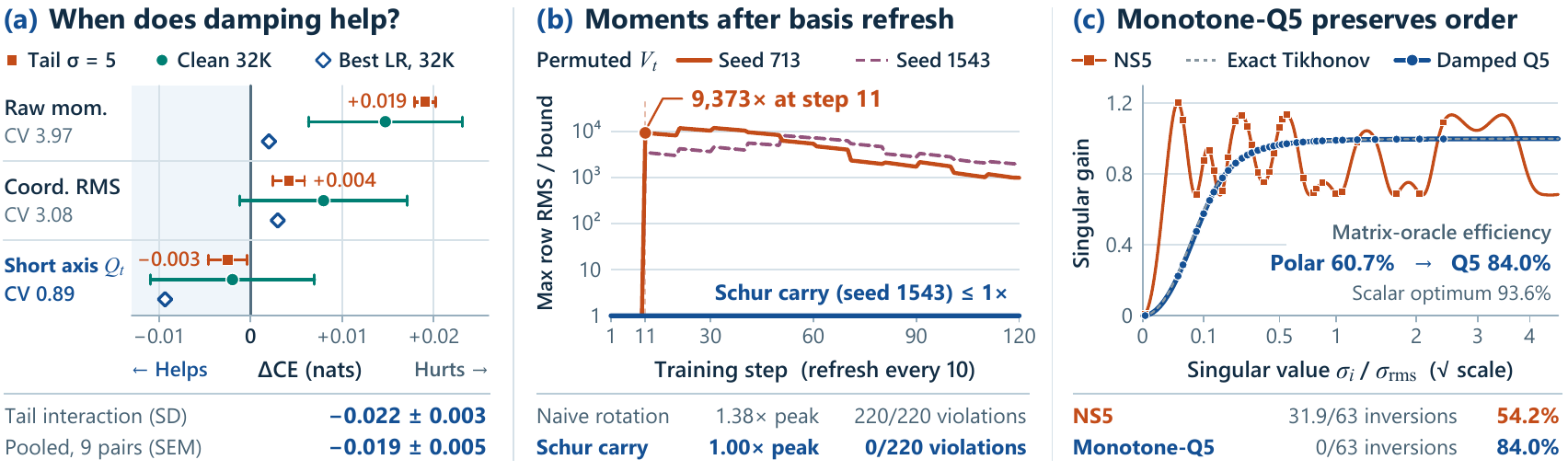}
\vspace{-4pt}
\caption{\textbf{Empirical verification of \adapolar{}'s three spatial mechanisms.} \textbf{(a)} Across $3$-seed \texttt{29M} runs (bars: mean $\pm$ SEM; diamonds: best-LR $32\text{K}$), shrinkage ($+\lambda_t$ vs.\ $\lambda{=}0$) \emph{hurts} raw polar ($\mathrm{CV}{=}3.97$) yet improves short-axis $Q_t$ ($\mathrm{CV}{=}0.89$; tail synergy ${-}0.022{\pm}0.003$ SD, pooled $9$-pair SEM ${-}0.019{\pm}0.005$). \textbf{(b)} Across $F{=}10$ refreshes, permuting $V_t$ triggers a $9{,}373\times$ spike and naive $V_{\mathrm{old}}O^{\odot 2}$ hits $1.38\times$ ($220/220$ violations); Schur \texttt{carry} stays $\le 1.00\times$ ($0/220$). \textbf{(c)} On $27$ matrices ($\sqrt{\cdot}$ scale), $5$-step \texttt{Monotone-Q5} removes \texttt{NS5}'s $31.9/63$ inversions and lifts $\mathcal{E}_{64}$ from $60.7\%$ to $84.0\%$.}
\label{fig:mechanism}
\vspace{-4pt}
\end{figure*}

Consider a tall stochastic gradient matrix $G_t \in \R^{m \times k}$ ($m \ge k$). Why does scalar damping hurt raw momentum $M_t$ yet improve optimization after short-axis whitening?

\textbf{Scale--Persistence Decomposition.} Fix any unit short-axis direction $v \in \mathbb{S}^{k-1}$ and let $Z \in \R^{m \times k}$ denote an independent minibatch gradient with $\E\|Z v\|_2^2 > 0$. Define its \emph{directional persistence} as the fraction of directional energy that repeats consistently across minibatches:
\begin{equation}
\mathcal{R}(v) \coloneqq \frac{\|\E[Z v]\|_2^2}{\E\|Z v\|_2^2} \in [0, 1].
\label{eq:reliability_def}
\end{equation}
In Figure~\ref{fig:hero}, the weak steady mode has $5\times$ smaller raw momentum than the noisy mode yet ${\sim}500\times$ higher persistence ($\mathcal{R}{=}0.64$ vs.\ $0.001$). Aggregating independent copies $Z_j$ with weights $a_j \ge 0$ ($\sum_j a_j = 1$, $c_t = \sum_j a_j^2 < 1$) into momentum $Y = \sum_j a_j Z_j$ gives
\begin{equation}
\E\|Y v\|_2^2 = \underbrace{\big[c_t + (1 - c_t)\mathcal{R}(v)\big]}_{\text{cross-batch persistence}} \, \underbrace{\E\|Z v\|_2^2}_{\text{directional scale}}.
\label{eq:mom_rel_bridge}
\end{equation}
Equation~\eqref{eq:mom_rel_bridge} exposes the root conflict: raw singular energy $\|Y v\|_2^2$ multiplies persistence by directional scale. Across $27$ recorded Transformer matrices, raw gradients exhibit a $27.4\times$ quartile scale ratio ($\mathrm{CV} = 3.97$), burying weak persistent modes alongside noise so a scalar threshold $\lambda$ suppresses genuine signal (Figure~\ref{fig:mechanism}a). Short-axis whitening cuts this skew by $4.5\times$ ($\mathrm{CV} = 0.89$, affine $R^2: 0.32 \to 0.46$; App.~\ref{app:diagnostics}), making singular energy a substantially more informative proxy for $\mathcal{R}(v)$ ($27/27$ causal direction tests in Table~\ref{tab:ablations}C): \emph{whitening makes the singular spectrum informative, and damped polar acts on it}.

\begin{table*}[t]
\centering
\caption{\textbf{Spatial matrix optimizers on an $m \times k$ hidden layer ($m \ge k$, $F{=}10$).} ``LRs'' counts distinct base-LR groups ($1$ shared vs.\ $2$ hidden + I/O). ``Polar GEMMs'' counts $(m \times k)$ large-matrix multiplications in the spectral stage ($10$ in \texttt{NS5}, $24$ in SOAP-Muon vs.\ \textbf{$2$} via $(k \times k)$ Gram fusion; full step latency in Table~\ref{tab:app_systems}). $^\ast$SOAP caps at $2048$ ($\le 700\,\text{ms}$ refresh stalls at $1.2\text{B}$).}
\label{tab:taxonomy}
\vspace{2pt}
\small
\setlength{\tabcolsep}{3.8pt}
\renewcommand{\arraystretch}{1.06}
\begin{tabular*}{\textwidth}{@{\extracolsep{\fill}}llllccc@{}}
\toprule
\textbf{Optimizer} & \textbf{Scale Precond.} & \textbf{Spectral Filter} & \textbf{Basis Transport} & \textbf{LRs} & \textbf{Hidden State} & \textbf{Polar GEMMs} \\
\midrule
AdamW & Coord.\ RMS & None & Fixed basis & $1$ & $2mk$ & $0$ \\
Muon / NorMuon & None / Row RMS & Undamped \texttt{NS5} & Fixed basis & $2$ & $mk$ & $10$ \\
Muon$^2$ & Coord.\ RMS & Undamped \texttt{NS5} & Fixed basis & $2$ & $2mk$ & $10$ \\
Scion & None (LMO) & Undamped \texttt{NS5} & Fixed basis & $1$ & $mk$ & $10$ \\
SOAP ($F{=}10$) & 2-sided eigen$^\ast$ & None ($\lambda{\to}\infty$) & Permuted $V_t$ & $1$ & $2mk{+}2m^2{+}2k^2$ & $0^\ast$ \\
SOAP-Muon & Short-axis eigen & Undamped 12-step + $\sqrt{|\cdot|}$ & Permuted $V_t$ & $2$ & $2mk{+}2k^2$ & $24$ \\
\midrule
\rowcolor{adapolarbg}
\textbf{\adapolar{} (Ours)} & \textbf{Short-axis $Q_t$} & \textbf{\texttt{Monotone-Q5} ($\Phi_{\lambda_t}$)} & \textbf{Schur \texttt{carry}} & $\mathbf{1}$ & $\mathbf{2mk{+}2k^2}$ & $\mathbf{2}$ \\
\bottomrule
\end{tabular*}
\vspace{-4pt}
\end{table*}

\textbf{Selective Spectral Shrinkage Under Finite SNR.} Even after scale equalization, pure zero-mean noise ($\mathcal{R}(v)=0$) exhibits finite-sample singular spread along data-dependent singular vectors $v_i(Y_t)$, so stochastic gradients always operate at finite SNR where undamped polar over-amplifies noisy tails. On scale-equalized $Y_t \in \R^{m \times k}$, selective Tikhonov--polar shrinkage
\begin{equation}
\Phi_\lambda(Y_t) \coloneqq Y_t\big(Y_t^\top Y_t + \lambda^2 I_k\big)^{-1/2}
\label{eq:tikhonov_def}
\end{equation}
maps $\sigma_i \mapsto \sigma_i / \sqrt{\sigma_i^2 + \lambda^2}$, flattening persistent modes ($\sigma_i \gg \lambda \implies 1$) while linearly attenuating noise ($\sigma_i \ll \lambda \implies \sigma_i / \lambda$). Real training lives strictly in the finite-SNR interior ($0 < \lambda < \infty$); existing paradigms emerge as two idealized boundary limits under $\|Y_t\|_F$ norm matching---noiseless polar flattening ($\lambda \to 0^+$, Muon) and unflattened scale preconditioning $Y_t Q_t^\top$ ($\lambda \to \infty$, one-sided SOAP, matching the row-decoupled geometry of I/O layers under one shared LR; \S\ref{sec:monotone_s8}). Left-equivariance $\Phi_\lambda(U_L Y_t) = U_L \Phi_\lambda(Y_t)$ ($U_L \in \mathcal{O}(m)$) and $m$-row Gram concentration (Proposition~\ref{prop:aux_bounds}) avoid $\mathcal{O}(m^2 + m^3/F)$ tall bases, while $F{=}10$ refreshes are $10.8\times$--$20.1\times$ more persistent than step SVD ($60.7/64$ active modes across $27$ layers).

\section{Noise-Aware Polar Optimization}
\label{sec:method}

Given gradient $G_t \in \R^{m \times k}$ ($m \ge k$, transposing non-lookup matrices if $r < c$ so vocabulary rows stay unmixed), each \adapolar{} step runs three stages (Algorithm~\ref{alg:adapolar}; App.~\ref{app:impl}):
{\setlength{\abovedisplayskip}{3.5pt}\setlength{\belowdisplayskip}{3.5pt}
\begin{enumerate}[leftmargin=12pt,itemsep=1pt,topsep=1.5pt]
\item \textbf{Short-axis whitening (\S\ref{sec:stage1_polar}; transport at $F{=}10$, \S\ref{sec:carry}):}
\[
Y_t = (\widehat{M}_t Q_t) \oslash \big(\sqrt{\widehat{V}_t} + \varepsilon\big), \qquad Q_t \in \mathcal{O}(k).
\]
\item \textbf{$(k\times k)$ damped polar (\S\ref{sec:stage1_polar}, \S\ref{sec:monotone_s8}; $2$ tall GEMMs):}
\[
U_{\mathrm{raw}} \approx \Phi_{\lambda_t}(Y_t) Q_t^\top = Y_t \underbrace{\big(Y_t^\top Y_t + \lambda_t^2 I_k\big)^{-1/2} Q_t^\top}_{\text{fused in }(k\times k)\text{ via }\texttt{Monotone-Q5}}
\]
($\lambda_t{\to}\infty$: $Y_t Q_t^\top$ on embed/head; Adam on 1D).
\item \textbf{Norm-matched step under shared $\eta_0$ (\S\ref{sec:monotone_s8}):}
\[
U_t = \frac{\|Y_t\|_F}{\|U_{\mathrm{raw}}\|_F} U_{\mathrm{raw}}, \;\; W_t = (1 - \eta_t \lambda_{\mathrm{wd}})W_{t-1} - \eta_t U_t.
\]
\end{enumerate}}
Sections~\ref{sec:stage1_polar}--\ref{sec:monotone_s8} explain why each stage takes this form and what it guarantees in training.

\subsection{Short-Axis Preconditioning and Scalar Shrinkage}
\label{sec:stage1_polar}

\textbf{Equalizing Short-Axis Scales and Reading Out Noise.} Rather than orthogonalizing raw momentum directly, Stage~1 equalizes directional second moments along the short axis $k$. \adapolar{} tracks the $(k \times k)$ Gram EMA ($\beta_G = 0.95$, $K_0 = 0$)
\begin{equation}
K_t = \beta_G K_{t-1} + (1 - \beta_G) G_t^\top G_t \in \R^{k \times k},
\label{eq:gram_ema}
\end{equation}
refreshing its orthogonal eigenframe $Q_t \in \mathcal{O}(k)$ every $F = 10$ steps via shifted Cholesky-QR2~\citep{fukaya2020shifted}. Nesterov momentum $\widehat{M}_t$ and rotated diagonal second moments
\begin{equation}
V_t = \beta_2 V_{t,\mathrm{trans}} + (1 - \beta_2)(G_t Q_t)^{\odot 2}, \quad \widehat{V}_t = \frac{V_t}{1 - \beta_2^t}
\label{eq:v_rot}
\end{equation}
($V_{t,\mathrm{trans}} = V_{t-1}$ between refreshes,~\eqref{eq:schur_carry} at refreshes) form scale-equalized $Y_t = (\widehat{M}_t Q_t) \oslash (\sqrt{\widehat{V}_t} + \varepsilon)$. Once scale skew is removed, mean entry energy $s_t = \|Y_t\|_F^2/(mk) \approx c_t + (1 - c_t)\overline{\mathcal{R}}_t$ directly tracks cross-batch agreement~\eqref{eq:mom_rel_bridge}---matching pairwise historical batch disagreement within $2.16\%$ mean relative error along moving-basis trajectories (App.~\ref{app:scalar_and_reversal}): when minibatches align, $s_t{\to}1$ and damping vanishes toward full polar flattening; when minibatches cancel, $s_t{\to}c_t$ and
\begin{equation}
\lambda_{\mathrm{snr},t}^2 = \frac{c_t}{1 - c_t}(1 - s_t), \qquad d_{\mathrm{snr},t} = \frac{\lambda_{\mathrm{snr},t}}{\|Y_t\|_F/\sqrt{k}}
\label{eq:lam_snr}
\end{equation}
raises damping toward pure scale preconditioning ($\lambda_t = \delta_{\mathrm{eff},t}\|Y_t\|_F/\sqrt{k}$ floors $d_{\mathrm{snr},t}$ toward $\delta_0{=}0.12$ at peak LR; App.~\ref{app:impl}).

\textbf{Why One Scalar $\lambda_t$ Suffices Without a $k\times k$ Noise Matrix.} Residual noise $N \succeq 0$ across the $k$ axes can still be anisotropic ($N \propto C/m$ averaged over $m$ rows; App.~\ref{app:proofs}), asking how much a single scalar $\lambda_t$ gives up relative to a full $k\times k$ matrix filter $B$. Measuring single-step signal-to-risk progress $J_N(B) = \tr(Y_t^\top Y_t B)/\|(Y_t^\top Y_t + N)^{1/2}B\|_2$ ($Y_t^\top Y_t \succ 0$) against the omniscient matrix oracle $B_\star(N) = \arg\max_B J_N(B)$ that sees $N$:

\begin{theorem}[Scalar vs.\ Full-Matrix Filtering]
\label{thm:affine}
For any $Y_t^\top Y_t \succ 0$ ($\bar{\sigma} = \|Y_t\|_*/k$), noise $N \succeq 0$, and $D_p = (Y_t^\top Y_t + p I_k)^{-1/2}$:
(i)~\textbf{Hidden noise axes:} Without knowing noise eigenvectors $\{O N O^\top : O \in \mathcal{O}(k)\}$, $D_{\|N\|_2}$ \textbf{uniquely maximizes worst-case progress} $\min_O J_{O N O^\top}(B)$ over all $B \in \R^{k\times k}\setminus\{0\}$ up to positive scaling ($D_{\tr(N)/k}$ maximizes mean-squared-response progress). Even for worst-case \emph{relative} efficiency $\min_O [J_{O N O^\top}(B)/J_{O N O^\top}(B_\star(O N O^\top))]$, no $k\times k$ filter knowing $N$'s full spectrum exceeds $D_{\|N\|_2}$ by more than $\frac{k\|N\|_2 - \tr(N)}{2\,\tr(Y_t^\top Y_t D_{\|N\|_2})^2}$ ($\mathcal{O}(\frac{1}{km})$ under $\frac{\|N\|_2}{\bar{\sigma}^2}{=}\mathcal{O}(\frac{1}{m})$, sharp factor $\frac{1}{2km}$).
(ii)~\textbf{Omniscient bound:} Even when $B_\star(N)$ sees the exact noise axes, $J_N(D_{\|N\|_2})/J_N(B_\star(N)) \ge 1 - c_0\frac{\sqrt{\|N\|_2}}{\bar{\sigma}}$ ($c_0{\approx}0.3003$), achieving exact parity ($100\%$) at $\lambda_\star^2 = \frac{\mu r}{1-\mu}$ whenever $N = \mu(r I_k - Y_t^\top Y_t)$ with $0 \le \mu < 1$.
\end{theorem}

\emph{Practical meaning:} Row averaging scales $\|N\|_2 \propto 1/m$ while Stage~1 halves $\sqrt{\|N\|_2}/\bar{\sigma}$ across $27$ Transformer layers, so scalar $D_{\|N\|_2}$ retains \textbf{$\ge 99.86\%$} of the best unknown-axis matrix guarantee and \textbf{$92.5\%$} of $B_\star(N)$---explaining why $\mathcal{O}(1)$ online $\lambda_t$ reaches \textbf{$84.0\%$} ($94.1\%$ full-run) and outperforms a noisy $48$-batch $k\times k$ estimate ($81.3\%$; App.~\ref{app:diagnostics}, \ref{app:scalar_and_reversal}).

\textbf{Why Schedule Tuning or Entrywise RMS Cannot Replace $Q_t$.} Could damping raw momentum---or Adam-style entrywise RMS without rotating $Q_t$---achieve the same benefit if each method tuned its own learning-rate schedule? Exact trajectory analysis in a solvable multi-column stochastic quadratic model (Theorem~\ref{thm:app_reversal} and Figure~\ref{fig:app_thresholds}, App.~\ref{app:scalar_and_reversal}) proves why not: \emph{the learning-rate schedule only controls how fast an optimizer moves along its multi-dimensional error-decay curve, whereas the coordinate frame and spectral filter control how curved that trajectory is}. Even when every method optimizes its per-step learning rates in hindsight, across a broad interval of curvature-to-noise ratios $(q_Y, q_M)$ damping bends the raw-momentum path (strictly \emph{raising} terminal loss) while straightening the Stage-1 normalized path (strictly \emph{lowering} terminal loss; all $28/28$ paired contrasts across $q$ match predicted signs). Moreover, when a quiet common signal spans columns equally, every physical column shares identical variance so entrywise RMS cannot separate quiet from noisy directions---causing damping to \emph{hurt} both raw momentum and entrywise RMS while \emph{improving} online short-axis $Q_t$, matching the three signs ($+0.019, +0.004, -0.003$) observed on \texttt{29M} Transformers (Figure~\ref{fig:mechanism}a, Table~\ref{tab:ablations}D).

\subsection{Moving-Basis Moment Compatibility}
\label{sec:carry}

\textbf{Why Trace Conservation Is Not Enough.} Rotating $Q_t$ every $F{=}10$ steps ($O = Q_{\mathrm{old}}^\top Q_t \in \mathcal{O}(k)$) keeps Stage~1's SNR estimates meaningful only if $(\widehat{M}_t, \widehat{V}_t)$ remain jointly realizable by some gradient history. Because diagonal $V_{t-1}$ discards off-diagonal entries of the true row second moment $R_{t-1,i}$, existing rules fail in opposite ways:
\begin{itemize}[leftmargin=12pt,itemsep=1pt,topsep=1pt]
\item \emph{Permuting $V_{t-1}$} (SOAP): on a single-hit row $g = (1, \epsilon)$ in $Q_{\mathrm{old}}$, a $45^\circ$ rotation places $\mathcal{O}(1)$ mean onto both new axes while leaving $\mathcal{O}(\epsilon^2)$ in permuted $V$, blowing up $m_{\mathrm{new}}/\sqrt{V}$ as $\mathcal{O}(1/\epsilon)$ ($9{,}373\times$ step-$11$ spike despite $\tr(V)$ ratio $0.9999999$; Figure~\ref{fig:mechanism}b).
\item \emph{Naive diagonal rotation $V_{t-1} O^{\odot 2}$}: if coherent $g = (1,\dots,1)/\sqrt{k}$ rotates onto $e_1$, the mean concentrates to $1$ while doubly stochastic $O^{\odot 2}$ smears $V_{t-1}$ to $1/k$---incurring $52.3\%$ error and violating historical support bounds on $220/220$ post-refresh steps (Table~\ref{tab:ablations}A).
\end{itemize}

\textbf{Exact Mean Rotation + Residual Diffusion.} Although off-diagonal entries of $R_{t-1,i}$ are unstored, its rank-$1$ coherent outer product is preserved \emph{exactly} inside $M_{t-1,i}$. \adapolar{} therefore rotates this known mean as a vector and diffuses \emph{only} the remaining Schur-complement variance via $O^{\odot 2}$ (\texttt{carry}). Tracking one scalar $C_{t,i}$ per row ($C_{0,i}=0$, $I_{t,i} \in \{0,1\}$, $I_{t,i} \equiv 1$ on dense layers),
\begin{equation}
C_{t,i} = \frac{\beta_1^2}{\beta_2} C_{t-1,i} + \frac{(1 - \beta_1)^2}{1 - \beta_2} I_{t,i},
\label{eq:cov_rec}
\end{equation}
we transport $V_{t,\mathrm{trans},i}$ across $Q_{\mathrm{old}} \to Q_t$ via ($V_{t,\mathrm{trans},i} = V_{t-1,i}O^{\odot 2}$ when $C_{t-1,i}=0$):
\begin{equation}
\begin{aligned}
V_{t,\mathrm{trans},i} &= \frac{(M_{t-1,i} Q_t)^{\odot 2}}{C_{t-1,i}} \\
&\quad + \left(V_{t-1,i} - \frac{(M_{t-1,i} Q_{\mathrm{old}})^{\odot 2}}{C_{t-1,i}}\right)_{\!+} O^{\odot 2}.
\end{aligned}
\label{eq:schur_carry}
\end{equation}

\begin{theorem}[Moment Realizability and Single-Hit Exactness]
\label{thm:schur}
Any moments $(m, R)$ generated by an active history $\Omega$ with coverage scalar $C = \sum_{j \in \Omega} a_j^2/p_j > 0$ dominate the coherent mean in every frame $T$:
\[
T^\top R T \succeq \frac{(m T)^\top (m T)}{C}.
\]
In exact arithmetic ($0 < \beta_1,\beta_2 < 1$), Schur \texttt{carry}~\eqref{eq:schur_carry} guarantees: (i)~\textbf{exact trace conservation} $\sum_j V_{t,\mathrm{trans},ij} = \sum_j V_{t-1,ij}$; (ii)~\textbf{valid rotated moments} $(M_{t,i}Q_t)^{\odot 2} \le C_{t,i}V_{t,i}$ (bounding Nesterov RMS across refreshes; App.~\ref{app:proofs}); and (iii)~\textbf{exact history replay} on single-hit rows ($|\Omega|{=}1$).
\end{theorem}

\emph{Practical meaning:} One scalar per row prevents rare-token refresh spikes without smearing coherent hidden momentum.

\begin{figure*}[t]
\centering
\includegraphics[width=0.98\textwidth]{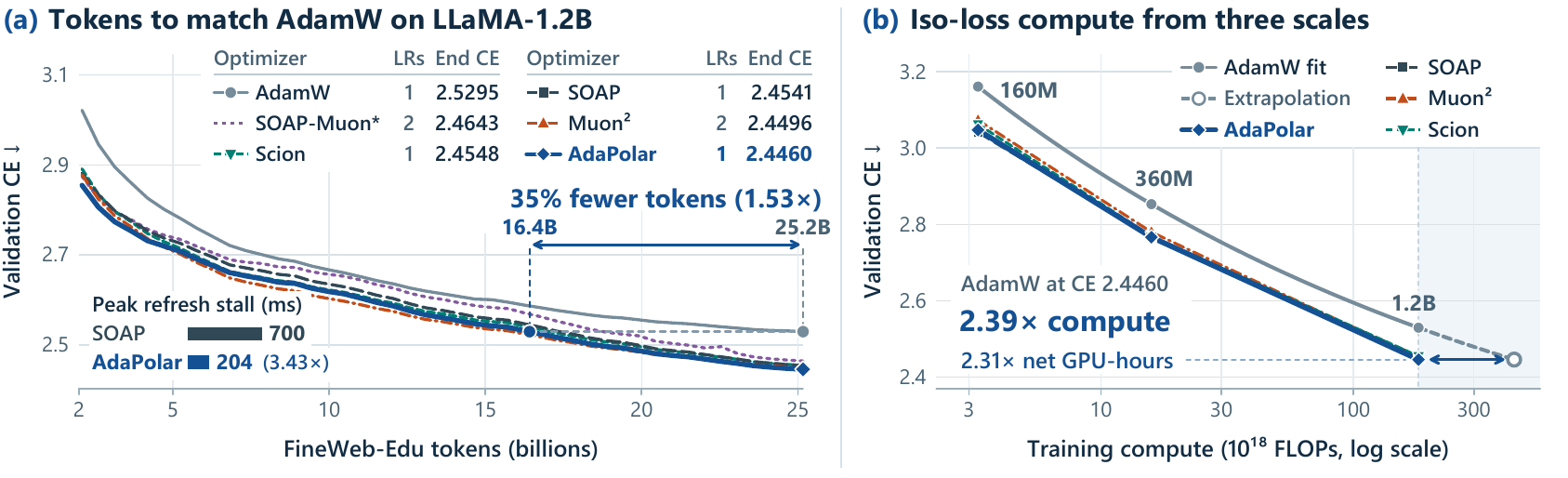}
\vspace{-4pt}
\caption{\textbf{\texttt{LLaMA-1.2B} convergence and Chinchilla compute scaling under one shared base learning rate.} \textbf{(a)} On $25.2\text{B}$-token \texttt{LLaMA-1.2B} ($4\times\text{H100}$, shared \texttt{PowerDualEMA}), \adapolar{} leads all single-LR baselines at $48/48$ checkpoints and overtakes two-LR Muon$^2$ to reach $\mathbf{2.4460}$ CE ($2.4562$ raw), matching AdamW using \textbf{$35\%$ fewer tokens} ($16.4\text{B}$, $1.53\times$) and \textbf{$32\%$ less time} ($20.2$ vs.\ $29.9\,\text{h}$, $1.48\times$) while cutting SOAP's $700\,\text{ms}$ stall to $204\,\text{ms}$. \textbf{(b)} Three-scale extrapolation estimates $\mathbf{2.39\times}$ compute ($\mathbf{2.31\times}$ GPU-hours).}
\label{fig:llm_scaling}
\end{figure*}

\begin{table*}[t]
\centering
\caption{\textbf{Language model pretraining across five scales ($77\text{M}$--$1.2\text{B}$) on FineWeb and FineWeb-Edu} (val CE $\downarrow$; all $10$ methods share \texttt{PowerDualEMA}, while ``1.2B Raw'' evaluates unaveraged weights; full Raw/EMA audit in Table~\ref{tab:app_ema}, $3$-seed \texttt{77M} matrix-opt std $\le 0.006$, $3$-seed \texttt{309M} in App.~\ref{app:extended_tables}). $^\ast$Official stabilized SOAP-Muon (post-NS12 $\operatorname{sign}(X)\sqrt{|X|}$ + I/O AdamW; unpatched diverges, App.~\ref{app:protocols}). ``Compute'' and ``GPU-Hr'' give $3$-scale Chinchilla extrapolations ($1.2\text{B}$ crossing: $35\%$ fewer tokens, $32\%$ less time).}
\label{tab:llm_scaling}
\vspace{2pt}
\small
\setlength{\tabcolsep}{1.85pt}
\renewcommand{\arraystretch}{1.05}
\begin{tabular*}{\textwidth}{@{\extracolsep{\fill}}lc cc cc ccccc@{}}
\toprule
 & & \multicolumn{2}{c}{\textbf{FineWeb (WSD)}} & \multicolumn{2}{c}{\textbf{FineWeb-Edu (Cos)}} & \multicolumn{5}{c}{\textbf{LLaMA-1.2B ($25.2\text{B}$ Tokens, $4\times\text{H100}$)}} \\
\cmidrule(lr){3-4} \cmidrule(lr){5-6} \cmidrule(lr){7-11}
\textbf{Optimizer} & \textbf{LRs} & \textbf{77M $\downarrow$} & \textbf{309M $\downarrow$} & \textbf{160M $\downarrow$} & \textbf{360M $\downarrow$} & \textbf{1.2B Raw $\downarrow$} & \textbf{1.2B EMA $\downarrow$} & \textbf{Compute $\uparrow$} & \textbf{GPU-Hr $\uparrow$} & \textbf{Wall Time} \\
\midrule
AdamW & $1$ & 4.1189 & 3.4490 & 3.1614 & 2.8533 & 2.5362 & 2.5295 & 1.00$\times$ & 1.00$\times$ & 29.9h (base) \\
SF-NorMuon & $2$ & 3.9219 & 3.4302 & 3.1559 & 2.8439 & 2.5440 & 2.5047 & 1.28$\times$ & 1.25$\times$ & 30.4h (+1.7\%) \\
AdaMuon & $2$ & 3.8455 & \underline{3.3784} & 3.0861 & 2.7814 & 2.4737 & 2.4610 & 2.02$\times$ & 1.99$\times$ & 30.3h (+1.3\%) \\
NorMuon & $2$ & 3.8245 & 3.3972 & 3.0767 & 2.7810 & 2.4643 & 2.4547 & 2.17$\times$ & 2.14$\times$ & 30.2h (+1.1\%) \\
Muon & $2$ & 3.8154 & 3.3825 & 3.0763 & 2.7815 & 2.4630 & 2.4550 & 2.16$\times$ & 2.14$\times$ & 30.2h (+1.0\%) \\
Muon$^2$ & $2$ & 3.8108 & 3.3954 & 3.0735 & 2.7801 & \underline{2.4568} & \underline{2.4496} & \underline{2.30$\times$} & \underline{2.27$\times$} & 30.2h (+1.1\%) \\
Scion & $1$ & 3.8530 & 3.3912 & 3.0627 & 2.7691 & 2.4691 & 2.4548 & 2.17$\times$ & 2.13$\times$ & 30.4h (+1.6\%) \\
SOAP ($F{=}10$) & $1$ & 3.8139 & 3.3820 & \textbf{3.0416} & 2.7680 & 2.4680 & 2.4541 & 2.18$\times$ & 2.13$\times$ & 30.6h (+2.3\%) \\
SOAP-Muon$^\ast$ & $2$ & \textbf{3.7987} & 3.4126 & \underline{3.0473} & \textbf{2.7481} & 2.4865 & 2.4643 & 1.95$\times$ & 1.86$\times$ & 31.4h (+5.0\%) \\
\midrule
\rowcolor{adapolarbg}
\textbf{\adapolar{} (Ours)} & $\mathbf{1}$ & \underline{3.8047} & \textbf{3.3688} & 3.0476 & \underline{2.7667} & \textbf{2.4562} & \textbf{2.4460} & \textbf{2.39$\times$} & \textbf{2.31$\times$} & \textbf{31.0h (+3.7\%)} \\
\bottomrule
\end{tabular*}
\vspace{-4pt}
\end{table*}

\subsection{Role Coupling and Two-GEMM Monotone-Q5}
\label{sec:monotone_s8}

\begin{algorithm}[!t]
\caption{\adapolar{} Step ($\eta_t = \eta_0 \gamma_t$; details in App.~\ref{app:impl})}
\label{alg:adapolar}
\footnotesize
\begin{algorithmic}[1]
\FOR{each parameter $W_{t-1}$ with gradient $G_t$ ($\beta_1{=}\beta_2{=}0.95$)}
  \STATE \textbf{if} 1D \textbf{then} Adam step at $\eta_t$ ($\lambda_{\mathrm{wd}}{=}0$); \textbf{continue}
  \STATE Orient $G_t \in \R^{m \times k}$ ($m{\ge}k$, $Q_0{=}I_k$); update $K_t$~\eqref{eq:gram_ema}.
  \IF{$t = 1$ or $(t - 1) \equiv 0 \pmod{10}$}
    \STATE $Q_t \leftarrow \texttt{sCholQR2}(K_t, Q_{t-1})$; transport $V_{t,\mathrm{trans}}$~\eqref{eq:schur_carry}.
  \ENDIF
  \STATE Update $\widehat{M}_t, \widehat{V}_t$~\eqref{eq:v_rot}, $C_t$~\eqref{eq:cov_rec}, and scale-equalized $Y_t$.
  \IF{embedding or readout head ($\lambda_t \to \infty$)}
    \STATE $U_t \leftarrow Y_t Q_t^\top$.
  \ELSE
    \STATE Estimate damping $\lambda_t$~\eqref{eq:lam_snr} and form $G = Y_t^\top Y_t + \lambda_t^2 I_k$.
    \STATE Run $5$-step $(k\times k)$ \texttt{Monotone-Q5} to fuse $F_5$~\eqref{eq:two_gemm}.
    \STATE Project $U_{\mathrm{raw}} = Y_t F_5$ and rescale $\|U_t\|_F = \|Y_t\|_F$.
  \ENDIF
  \STATE Un-orient $U_t$; $W_t \leftarrow (1 - \eta_t \lambda_{\mathrm{wd}})W_{t-1} - \eta_t U_t$.
\ENDFOR
\end{algorithmic}
\end{algorithm}

\textbf{Why All Layers Share One Base Learning Rate $\eta_0$.} Muon-family hybrids require separate hidden and I/O learning rates because polar orthogonalization alters layerwise update scales. Matching each parameter's natural operator geometry~\citep{bernstein2024old,bernstein2024modular,pethick2025scion} (formalized via induced operator-norm steepest descent in Proposition~\ref{prop:duality}, App.~\ref{app:proofs}) removes this split: hidden matrices map dense feature vectors to feature vectors and benefit from full-matrix spectral coupling $\Phi_{\lambda_t}(Y_t)$, whereas vocabulary embeddings and readout heads operate token-by-token across rows and should not mix distinct tokens through a cross-row Gram matrix---naturally taking the row-decoupled $\lambda_t{\to}\infty$ limit $U_t = Y_t Q_t^\top$, with coordinate Adam ($\lambda_{\mathrm{wd}}{=}0$) on 1D gain/bias vectors. Preserving Stage-1 RMS magnitudes across all three roles keeps every layer at $\|U_t\|_F = \Theta(\sqrt{mk})$ under \textbf{one shared base LR $\eta_0$}.

\textbf{Statistical Damping Unlocks Two-GEMM Gram Fusion.} On rectangular hidden layers ($m > k$, e.g., SwiGLU), $(m \times k)$ polynomial iterations cost $10$ tall GEMMs in \texttt{NS5} ($24$ in SOAP-Muon) while reversing gain order on half of adjacent mode pairs (Figure~\ref{fig:mechanism}c), yet moving undamped iterations into $(k \times k)$ Gram space squares conditioning ($\kappa(Y_t^\top Y_t) = \kappa(Y_t)^2$). \emph{Crucially, the same statistical floor $\lambda_t^2 I_k > 0$ that suppresses noisy singular tails also bounds $(k \times k)$ Gram conditioning} ($\kappa(Y_t^\top Y_t + \lambda_t^2 I_k) \le 1 + k/\delta_{\mathrm{eff},t}^2$), cutting $(m\times k)$ polar GEMMs to \textbf{$2$} when $m > k$:
\begin{equation}
\begin{aligned}
G &= Y_t^\top Y_t + \lambda_t^2 I_k \;\;\text{(\textbf{tall GEMM \#1})}, \\
F_5 &= \frac{1}{D} T_5^\top Q_t^\top \in \R^{k\times k} \;\;\text{($5$-step \texttt{Monotone-Q5})}, \\
U_{\mathrm{raw}} &= Y_t F_5 \;\;\text{(\textbf{tall GEMM \#2})},
\end{aligned}
\label{eq:two_gemm}
\end{equation}
where $D^2 = \min(\|G\|_{S_4}, \|G\|_\infty) \ge \lambda_{\max}(G)$ normalizes $G/D^2$ for five tiny FP32 $(k\times k)$ steps (explicit coefficients in App.~\ref{app:proofs}) and $U_t$ restores $\|U_t\|_F = \|Y_t\|_F$.

\begin{theorem}[Order Preservation, Safe Truncation, and $5$-Step Efficiency]
\label{thm:s8}
Because Stage~1 aligns singular values with persistence, Stage~2 must preserve their order without losing progress. The unique steepest monotone odd quintic ($P'(0){=}9/4$; four boost steps plus polish, App.~\ref{app:proofs}) yields $B_5 = T_5/D$ ($G \succ 0$) satisfying:
(i)~\textbf{Zero inversions:} Singular gains increase strictly with whitened singular value (\textbf{$0$} inversions vs.\ $31.9/63$ in \texttt{NS5});
(ii)~\textbf{Safe PSD truncation:} $Y_t B_5 = Y_t(Y_t^\top Y_t + \lambda_t^2 I_k + \Lambda_5)^{-1/2}$ with $\Lambda_5 \succeq 0$ ($\kappa(B_5^{-2}) \le 2309.21$), acting purely as extra PSD damping without under-damping;
(iii)~\textbf{Universal $\ge 98.38\%$ efficiency:} For \emph{every} $Y_t \ne 0$, \emph{every} $\lambda_t \ge 0$, and any $C \in \R^{k\times k}$ within $\|Y_t C\|_F \le \|Y_t B_5\|_F$ and $\|G^{1/2}C\|_2 \le \|G^{1/2}B_5\|_2$,
\begin{equation}
\tr(Y_t^\top Y_t B_5) \ge 0.983824\,\tr(Y_t^\top Y_t C)
\label{eq:s8_implicit}
\end{equation}
(sharp to six decimals; $92.95\%$ under measured noise, App.~\ref{app:scalar_and_reversal}).
\end{theorem}

\emph{Unified noise-aware spectral shaping:} Rather than relying on explicit $\lambda_t$ alone, \adapolar{} pairs \texttt{Monotone-Q5}'s order-preserving implicit regularization $\Lambda_5 \succeq 0$ (lifting exact polar from $60.7\%$ to $78.5\%$ in Table~\ref{tab:ablations}B) with explicit $\lambda_t^2 I_k > 0$, which guards BF16 $(k\times k)$ Gram rounding and adapts extra shrinkage to batch cancellation (reaching $84.0\%$, within $1.62\%$ of budget-matched optimal alignment).

\begin{figure*}[t]
\centering
\includegraphics[width=0.98\textwidth]{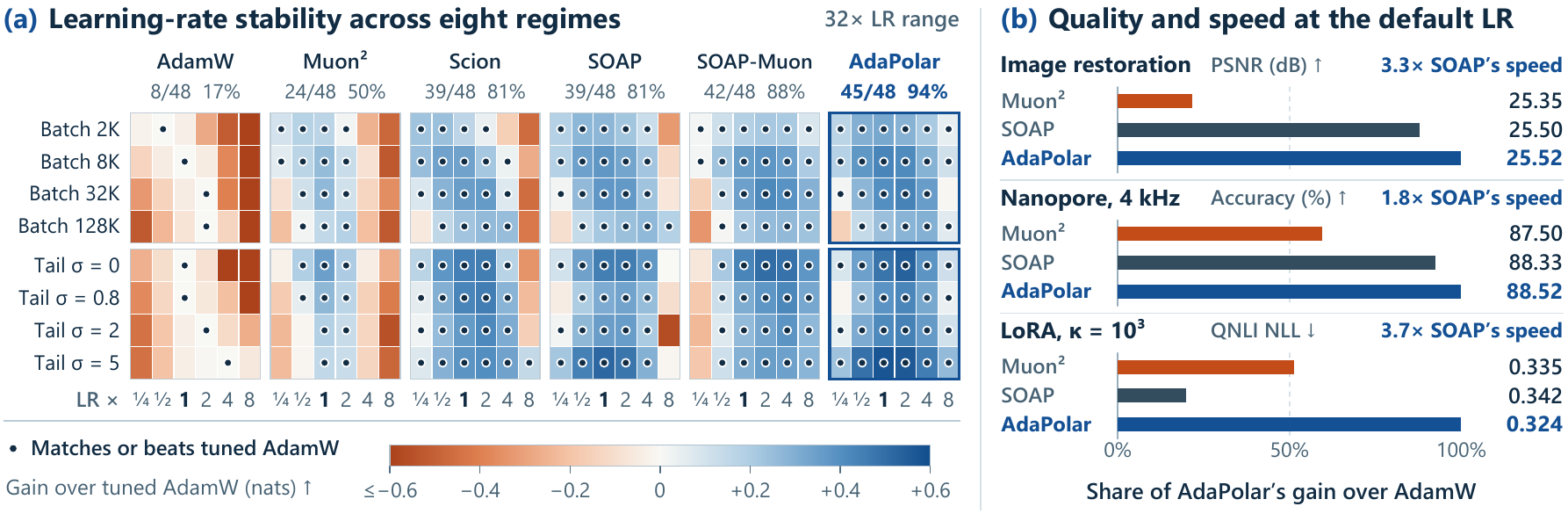}
\vspace{-4pt}
\caption{\textbf{Stability across batch/noise regimes and out-of-the-box generality across modalities.} \textbf{(a)} Sweeping $6$ LRs ($32\times$) across $8$ batch-size and unclipped Student-$t_3$ regimes ($336$ runs on \texttt{ModernLLaMA-29M}; dots $\le$ tuned AdamW), \adapolar{} matches or beats tuned AdamW in \textbf{$45/48$ ($94\%$) cells}. \textbf{(b)} Relative to AdamW, unchanged single-LR \adapolar{} beats polar (Muon$^2$) and Kronecker (SOAP) defaults across vision, $4\,\text{kHz}$ nanopore, and $\kappa{=}10^3$ LoRA at $1.8\times$--$3.7\times$ SOAP's speed (Table~\ref{tab:domains}).}
\label{fig:phasemap_domains}
\end{figure*}

\begin{table*}[t]
\centering
\caption{\textbf{Robustness across $64\times$ batch sizes and unclipped Student-$t_3$ noise on ModernLLaMA-29M} ($8$ regimes $\times$ $6$ LRs spanning $32\times$, $336$ runs; $\mathrm{cond}(R){=}10^4$). Suites A--B report best (tuned) CE per regime; ``$1\times$ CE'' averages untuned default-LR ($\eta_0{=}3{\times}10^{-3}$) loss; ``Near'' counts cells within $+0.10\,\text{nats}$ of the regime best; ``$\le\text{AdamW}^\star$'' counts cells beating or matching tuned AdamW.}
\label{tab:noise_sweeps}
\vspace{2pt}
\small
\setlength{\tabcolsep}{1.7pt}
\renewcommand{\arraystretch}{1.05}
\begin{tabular*}{\textwidth}{@{\extracolsep{\fill}}lc cccc cccc ccc@{}}
\toprule
 & & \multicolumn{4}{c}{\textbf{Suite A: Batch Tokens / Step (CE $\downarrow$)}} & \multicolumn{4}{c}{\textbf{Suite B: Heavy-Tail $t_3$ Noise (CE $\downarrow$)}} & \multicolumn{3}{c}{\textbf{Default \& Basin ($48$)}} \\
\cmidrule(lr){3-6} \cmidrule(lr){7-10} \cmidrule(lr){11-13}
\textbf{Optimizer} & \textbf{LRs} & \textbf{2K} & \textbf{8K} & \textbf{32K} & \textbf{128K} & $\sigma{=}0.0$ & $\sigma{=}0.8$ & $\sigma{=}2.0$ & $\sigma{=}5.0$ & \textbf{$1\times$ CE$\downarrow$} & \textbf{Near$\uparrow$} & \textbf{$\le\text{AdamW}^\star$} \\
\midrule
AdamW & $1$ & 6.379 & 5.765 & 5.043 & 4.444 & 5.131 & 5.240 & 5.418 & 5.765 & 5.428 & 0/48 & 8/48 (17\%) \\
Muon$^2$ & $2$ & 6.201 & 5.509 & 4.776 & 4.262 & 4.786 & 4.972 & 5.231 & 5.616 & 5.175 & 0/48 & 24/48 (50\%) \\
Scion & $1$ & 6.137 & 5.427 & 4.681 & 4.185 & 4.680 & \textbf{4.786} & \underline{5.002} & 5.361 & 5.061 & 15/48 & 39/48 (81\%) \\
SOAP ($F{=}10$) & $1$ & \underline{6.106} & 5.392 & 4.669 & \underline{4.177} & 4.680 & 4.904 & 5.064 & \underline{5.245} & \underline{5.040} & \underline{16/48} & 39/48 (81\%) \\
SOAP-Muon & $2$ & 6.163 & \underline{5.388} & \underline{4.625} & 4.181 & \underline{4.630} & 4.818 & 5.037 & 5.412 & 5.101 & 15/48 & \underline{42/48 (88\%)} \\
\midrule
\rowcolor{adapolarbg}
\textbf{\adapolar{} (Ours)} & $\mathbf{1}$ & \textbf{6.061} & \textbf{5.335} & \textbf{4.608} & \textbf{4.150} & \textbf{4.597} & \underline{4.815} & \textbf{4.981} & \textbf{5.191} & \textbf{4.993} & \textbf{22/48} & \textbf{45/48 (94\%)} \\
\bottomrule
\end{tabular*}
\vspace{-4pt}
\end{table*}

\section{Experiments}
\label{sec:experiments}

We evaluate LLM scaling to $1.2\text{B}$ (\S\ref{sec:exp_llm}), batch/noise stability (\S\ref{sec:exp_snr}), cross-domain transfer (\S\ref{sec:exp_domains}), and ablations (\S\ref{sec:exp_ablation}); protocols and full tables are in App.~\ref{app:diagnostics}--\ref{app:protocols}.

\subsection{Language Model Scaling ($77\text{M} \to 1.2\text{B}$)}
\label{sec:exp_llm}

\textbf{Setup.} We pretrain Pre-RMSNorm SwiGLU RoPE LLaMA models at five scales: \texttt{77M} ($0.51\text{B}$ tokens, $3$ seeds) and \texttt{309M} ($1.05\text{B}$; $3$-seed $2.10\text{B}$ in App.~\ref{app:extended_tables}) on FineWeb~\citep{penedo2024fineweb} under WSD~\citep{hu2024minicpm}, plus Chinchilla-scaled \texttt{160M} ($3.36\text{B}$), \texttt{360M} ($7.34\text{B}$), and \texttt{1.2B} ($25.2\text{B}$ tokens, $24{,}000$ steps at $1\text{M}$ tok/step) on FineWeb-Edu ($4\times\text{H100}$) under cosine decay vs.\ nine baselines~\citep{defazio2024road} with shared \texttt{PowerDualEMA}. Two-LR hybrids tune I/O LRs (App.~\ref{app:protocols}); \adapolar{} uses \textbf{one shared LR $\eta_0$}.

\begin{table*}[t]
\centering
\caption{\textbf{Cross-domain generality under one shared LR} (\adapolar{}: $3{\times}10^{-3}$ vision/nanopore, $10^{-3}$ LoRA). \textbf{Left:} $60$-epoch ConvNeXt-UNet with Epoch-$31$ shift ($3$-seed PSNR dB $\uparrow$). \textbf{Middle:} $4\,\text{kHz}$ ONT Bonito Conformer-CTC ($3$-seed CTC $\downarrow$, Acc $\%$ $\uparrow$ at $1\times$/$2\times$ LR). \textbf{Right:} LoRA on RoBERTa-QNLI ($r{=}16$, val NLL $\downarrow$) and Qwen2.5-0.5B GSM8K ($r{=}32$, tok acc $\%$ $\uparrow$; Table~\ref{tab:app_lora}).}
\label{tab:domains}
\vspace{2pt}
\small
\setlength{\tabcolsep}{2.2pt}
\renewcommand{\arraystretch}{1.03}
\begin{tabular*}{\textwidth}{@{\extracolsep{\fill}}l cccc cccc cccc@{}}
\toprule
 & \multicolumn{4}{c}{\textbf{Vision Restoration (PSNR dB $\uparrow$)}} & \multicolumn{4}{c}{\textbf{$4\,\text{kHz}$ Nanopore (CTC $\downarrow$, Acc \% $\uparrow$)}} & \multicolumn{4}{c}{\textbf{LoRA (NLL $\downarrow$, GSM8K Tok\% $\uparrow$)}} \\
\cmidrule(lr){2-5} \cmidrule(lr){6-9} \cmidrule(lr){10-13}
\textbf{Optimizer} & \textbf{Mild} & \textbf{Hard} & \textbf{Mean} & \textbf{Time} & \textbf{CTC} & \textbf{$1\times$ Acc} & \textbf{$2\times$ Acc} & \textbf{Time} & \textbf{Std} & \textbf{$\kappa{=}10^3$} & \textbf{Tok \%} & \textbf{Time} \\
\midrule
AdamW & 28.16 & 22.45 & 25.30 & 2.64\,ks & 0.456 & 85.99 & 86.68 & 469\,s & 0.342 & 0.346 & 87.06 & 149\,s \\
LoRA+ (2 LRs) & N/A & N/A & N/A & N/A & N/A & N/A & N/A & N/A & \underline{0.332} & \underline{0.328} & 87.12 & 149\,s \\
Muon$^2$ & 28.25 & 22.45 & 25.35 & 2.70\,ks & 0.413 & 87.50 & 86.02 & 562\,s & 0.345 & 0.335 & \underline{87.14} & 217\,s \\
Scion & 27.96 & \underline{22.50} & 25.23 & 2.91\,ks & 0.392 & 88.23 & 88.40 & 574\,s & 0.341 & 0.482 & 87.03 & 307\,s \\
SOAP ($F{=}10$) & \underline{28.48} & \textbf{22.51} & \underline{25.50} & 16.39\,ks & 0.390 & 88.33 & 88.39 & 994\,s & 0.348 & 0.342 & 87.07 & 695\,s \\
SOAP-Muon & 28.42 & 22.49 & 25.46 & 4.85\,ks & \underline{0.385} & \underline{88.42} & \underline{88.46} & 839\,s & 0.347 & 0.360 & 87.07 & 595\,s \\
\midrule
\rowcolor{adapolarbg}
\textbf{\adapolar{} (Ours)} & \textbf{28.54} & \textbf{22.51} & \textbf{25.52} & 4.96\,ks & \textbf{0.383} & \textbf{88.52} & \textbf{88.66} & 554\,s & \textbf{0.328} & \textbf{0.324} & \textbf{87.15} & 185\,s \\
\bottomrule
\end{tabular*}
\vspace{-4pt}
\end{table*}

\begin{table*}[t]
\centering
\caption{\textbf{Mechanism, Oracle, iso-spectrum, and Stage-1 $\times$ Stage-2 ablations.} \textbf{A:} Basis transport ($t{=}11$ error, $120$-step paired runs, $29\text{M}$ CE). \textbf{B:} Filters on $Y_t$ ($27$ matrices, $64$ batches; $\mathcal{E}_{64}$ vs.\ $\|H_{64}^{-1/2}A\|_*{=}1$). \textbf{C:} Permuting directions of fixed gains $\{g_i\}$ ($60.7$ modes). \textbf{D:} $3$-seed polar ($\delta{=}0{\to}{+}\lambda_t$, mean $\Delta{\pm}\text{paired SD}$; synergy $-0.022{\pm}0.003$ SD on $\sigma{=}5$, $-0.019{\pm}0.002$ on $2\text{K}$; $\lambda_t$ vs.\ $\delta_0$: $\mathbf{4.593}$ vs.\ $4.604$).}
\label{tab:ablations}
\vspace{2pt}
\small
\setlength{\tabcolsep}{2.3pt}
\renewcommand{\arraystretch}{1.02}
\begin{tabular*}{\textwidth}{@{\extracolsep{\fill}}l cccc @{\hspace{7pt}} l cccc@{}}
\toprule
\multicolumn{5}{@{}l}{\textbf{A. Moving-Basis Transport (Same Batches)}} & \multicolumn{5}{l@{}}{\textbf{B. Spectral Filter \& Oracle Ladder (Fixed $Y_t$)}} \\
\cmidrule(r){1-5} \cmidrule(l){6-10}
\textbf{Transport} & \textbf{Err $\downarrow$} & \textbf{Viol.} & \textbf{Pair CE} & \textbf{29M CE} & \textbf{Spectral Filter} & \textbf{Invers.} & \textbf{Modes} & \textbf{Cos $\uparrow$} & \textbf{$\mathcal{E}_{64}$ $\uparrow$} \\
\midrule
Permuted $V_t$ & $313\%$ & \textcolor{brickred}{$220/220$} & $8.598$ & $4.436$ & Undamped \texttt{NS5} ($\lambda{=}0$) & \textcolor{brickred}{$31.9/63$} & $56.9$ & $0.0911$ & $0.542$ \\
Naive $V_{\mathrm{old}}O^{\odot 2}$ & $52.3\%$ & \textcolor{brickred}{$220/220$} & $8.561$ & $4.423$ & Exact Polar ($\lambda{\to}0^+$) & $\mathbf{0.0/63}$ & $64.0$ & $0.0919$ & $0.607$ \\
\cellcolor{adapolarbg}\textbf{Schur \texttt{carry}} & \cellcolor{adapolarbg}$\mathbf{0.002\%}$ & \cellcolor{adapolarbg}$\mathbf{0/220}$ & \cellcolor{adapolarbg}$\mathbf{8.558}$ & \cellcolor{adapolarbg}$\mathbf{4.422}$ & Undamped \texttt{Q5} ($\lambda{=}0$) & $\mathbf{0.0/63}$ & $61.9$ & $0.0945$ & $0.785$ \\
\cmidrule(r){1-5}
\multicolumn{2}{@{}l}{\textbf{C. Iso-Spectrum ($\{g_i\}$)}} & \textbf{Wins} & \textbf{Cos $\uparrow$} & \textbf{$\mathcal{E}_{64}$ $\uparrow$} & Exact Damped ($\Phi_{\lambda_t}$) & $\mathbf{0.0/63}$ & $61.3$ & $0.0969$ & $0.822$ \\
\cmidrule(r){1-5}
\multicolumn{2}{@{}l}{Reversed $\{g_i\}$ ($60.7$ modes)} & \textcolor{brickred}{$0/27$} & \textcolor{brickred}{$0.0639$} & \textcolor{brickred}{$0.557$} & Thm.~\ref{thm:affine} Scalar ($\Phi_{\lambda_\star}$) & $\mathbf{0.0/63}$ & $60.9$ & $\mathbf{0.0975}$ & \underline{$0.838$} \\
\multicolumn{2}{@{}l}{Shuffled $\{g_i\}$ ($60.7$ modes)} & \textcolor{brickred}{$0/27$} & \textcolor{brickred}{$0.0906$} & \textcolor{brickred}{$0.599$} & \cellcolor{adapolarbg}\textbf{Damped \texttt{Q5} (Ours)} & \cellcolor{adapolarbg}$\mathbf{0.0/63}$ & \cellcolor{adapolarbg}$\mathbf{60.7}$ & \cellcolor{adapolarbg}\underline{$0.0973$} & \cellcolor{adapolarbg}$\mathbf{0.840}$ \\
\multicolumn{2}{@{}l}{\cellcolor{adapolarbg}\textbf{Ordered by $Y_t$ (Ours)}} & \cellcolor{adapolarbg}$\mathbf{27/27}$ & \cellcolor{adapolarbg}$\mathbf{0.0973}$ & \cellcolor{adapolarbg}$\mathbf{0.840}$ & \emph{Clairvoyant Scalar ($\lambda_{\mathrm{opt}}$)} & \emph{0.0/63} & \emph{56.2} & \emph{0.1060} & \emph{0.936} \\
\bottomrule
\end{tabular*}\\[2pt]
{\setlength{\tabcolsep}{1.0pt}
\begin{tabular*}{\textwidth}{@{\extracolsep{\fill}}l c ccc@{}}
\textbf{D. Stage-1 $\times$ Stage-2 ($0{\to}+\lambda_t$)} & \textbf{$\mathrm{CV}\downarrow$} & \textbf{29M Clean ($32\text{K}$)} & \textbf{29M Tail ($\sigma{=}5$)} & \textbf{Best-LR Env.} \\
\midrule
Raw Mom.\ ($Q_t{=}I$) & $3.97$ & $4.669{\to}4.683$ (\textcolor{brickred}{$+0.015${\scriptsize${\pm}0.015$}}) & $5.215{\to}5.234$ (\textcolor{brickred}{$+0.019${\scriptsize${\pm}0.002$}}) & $4.692{\to}4.694$ (\textcolor{brickred}{$+0.002$}) \\
Coord.\ RMS ($Q_t{=}I$) & $3.08$ & $4.658{\to}4.666$ (\textcolor{brickred}{$+0.008${\scriptsize${\pm}0.016$}}) & $5.273{\to}5.277$ (\textcolor{brickred}{$+0.004${\scriptsize${\pm}0.003$}}) & $4.630{\to}4.633$ (\textcolor{brickred}{$+0.003$}) \\
\rowcolor{adapolarbg}
\textbf{Short-Axis $Q_t$ (Ours)} & $\mathbf{0.89}$ & $4.635{\to}\mathbf{4.633}$ ($\mathbf{-0.002}${\scriptsize${\pm}0.016$}) & $5.187{\to}\mathbf{5.185}$ ($\mathbf{-0.003}${\scriptsize${\pm}0.004$}) & $4.602{\to}\mathbf{4.593}$ ($\mathbf{-0.009}$) \\
\bottomrule
\end{tabular*}}
\vspace{-4pt}
\end{table*}

\textbf{Training Efficiency \& Scaling (Figure~\ref{fig:llm_scaling}, Table~\ref{tab:llm_scaling}).} On $25.2\text{B}$-token \texttt{LLaMA-1.2B}, single-LR \adapolar{} leads all single-LR baselines and SOAP-Muon across all $48$ checkpoints and overtakes two-LR Muon$^2$ in late decay to finish first in both EMA (\textbf{$2.4460$} vs.\ $2.4496$) and Raw (\textbf{$2.4562$} vs.\ $2.4568$; Table~\ref{tab:app_ema}). It reaches AdamW's final loss in \textbf{$35\%$ fewer tokens} ($1.53\times$) and \textbf{$32\%$ less wall time} ($20.2$ vs.\ $29.9\,\text{h}$, $1.48\times$), crossing SOAP's endpoint at $\mathbf{29.0\,\text{h}}$ (vs.\ $30.6\,\text{h}$) and Muon$^2$'s at $\mathbf{29.9\,\text{h}}$ (vs.\ $30.2\,\text{h}$). Without I/O tuning, \adapolar{} also leads at \texttt{309M} and \texttt{360M} while curbing $1.2\text{B}$ refresh spikes ($6.13{\to}\mathbf{0.71}$, rare-token CE $\mathbf{3.8890}$; supplementary $3$-scale fit: $2.39\times$ compute, Figure~\ref{fig:llm_scaling}b).

\textbf{Practical Wall-Time Overhead.} Of \adapolar{}'s $188.7\,\text{ms}$ step, Stage-2 $2$-GEMM \texttt{Monotone-Q5} takes only $53.6\,\text{ms}$ (vs.\ $69.0\,\text{ms}$ Stage-1 and $45.0\,\text{ms}$ IEEE-FP32 I/O; Table~\ref{tab:app_systems}); forward/backward ($>95\%$, $\sim 4.4\,\text{s}$) amortizes full-run overhead to \textbf{$+3.7\%$} while cutting SOAP's $700\,\text{ms}$ stall to $204\,\text{ms}$ ($58.61\%$ 0-shot; Table~\ref{tab:app_0shot}).

\subsection{Robustness Across Batch Sizes and Heavy-Tail Noise}
\label{sec:exp_snr}

Figure~\ref{fig:phasemap_domains}(a) and Table~\ref{tab:noise_sweeps} sweep $6$ LRs spanning $32\times$ ($[0.25\times, 8.0\times]$) on \texttt{ModernLLaMA-29M} across $8$ regimes ($336$ runs): Suite~A varies batch size over $64\times$ ($2\text{K}$--$128\text{K}$ tok/step); Suite~B injects unclipped Student-$t_3$ short-axis noise ($\mathrm{cond}(R)=10^4$, $\sigma_{\mathrm{ht}} \in \{0, 0.8, 2.0, 5.0\}$). \adapolar{} ranks first in \textbf{$7/8$ regimes} both when tuned and at its default $1\times$ LR ($\eta_0 = 3\times 10^{-3}$, mean CE \textbf{$4.993$}), beating tuned AdamW across \textbf{$45/48$ ($94\%$) cells} ($22/48$ within $0.10\,\text{nats}$ of the regime best vs.\ $15$--$16/48$ for Scion/SOAP/SOAP-Muon and $0/48$ for Muon$^2$). Under severe $\sigma_{\mathrm{ht}} = 5.0$ noise, undamped polar hybrids degrade (Muon$^2$ $5.616$, SOAP-Muon $5.412$), whereas \adapolar{} reaches \textbf{$5.191$} with all $6/6$ LRs beating tuned AdamW.

\subsection{Out-of-the-Box Generality Across Domains}
\label{sec:exp_domains}

To test whether decoupling scale from persistence transfers beyond text, Figure~\ref{fig:phasemap_domains}(b) and Table~\ref{tab:domains} run single-LR \adapolar{} ($3{\times}10^{-3}$; $10^{-3}$ LoRA) across three regimes:
\begin{enumerate}[leftmargin=12pt,itemsep=0.5pt,topsep=1pt]
\item \textbf{Non-Stationary Vision Restoration:} On $60$-epoch ConvNeXt-UNet~\citep{liu2022convnext} ($35$ runs) with an Epoch-$31$ corruption shift, \adapolar{} leads Mild, Hard, and Mean PSNR (\textbf{$25.52{\pm}0.02\,\text{dB}$}) at \textbf{$3.3\times$ SOAP's speed}.
\item \textbf{Low-SNR Bio-Electrical Decoding:} On $4\,\text{kHz}$ ONT Bonito traces ($56$ Conformer-CTC runs~\citep{gulati2020conformer,graves2006ctc,wick2019performance}) where Muon$^2$ drops at $2\times$ LR ($87.50\%{\to}86.02\%$), \adapolar{} leads CTC (\textbf{$0.383$}) and accuracy (\textbf{$88.52\%$}/\textbf{$88.66\%$}) at \textbf{$1.8\times$ SOAP's speed}.
\item \textbf{Gauge-Skewed LoRA:} Factoring $(B_0 \cdot 10^{3/2})(10^{-3/2}A_0) = B_0 A_0$ induces a $10^3\times$ $(A,B)$ skew that degrades Scion ($0.341{\to}0.482$), leaves AdamW lagging ($0.346$), and motivates two-LR LoRA+~\citep{hu2022lora,hayou2024loraplus,anson2026smuon}. Single-LR \adapolar{} beats AdamW and LoRA+ on \texttt{RoBERTa-QNLI}~\citep{wang2019glue} (\textbf{$0.324$} vs.\ $0.346$/$0.328$) and leads \texttt{Qwen2.5-0.5B GSM8K}~\citep{cobbe2021gsm8k} (\textbf{$87.15\%$} tok acc, $0.282$) at \textbf{$3.7\times$ SOAP's speed}.
\end{enumerate}

\subsection{Controlled Component Ablations}
\label{sec:exp_ablation}

Table~\ref{tab:ablations} and Figure~\ref{fig:mechanism} isolate each mechanism causally:
\begin{itemize}[leftmargin=11pt,itemsep=0.5pt,topsep=1pt]
\item \textbf{Schur \texttt{carry} (Table~\ref{tab:ablations}A, Figure~\ref{fig:mechanism}b):} Eliminates $220/220$ violations (Table~\ref{tab:app_seed713}; $29\text{M}$ peak refresh RMS $40.5{\to}\mathbf{0.64}$, App.~\ref{app:diagnostics}), cuts $t{=}11$ error to \textbf{$0.002\%$}, and lowers $1.2\text{B}$ CE ($2.4486{\to}\mathbf{2.4463}$).
\item \textbf{Direction Allocation \& $\lambda_t + \texttt{Q5}$ Division of Labor (Table~\ref{tab:ablations}B--C, Figure~\ref{fig:mechanism}c):} Fixing gains $\{g_i\}$, $\|U_t\|_F$, and $60.7$ modes while shuffling or reversing directions hurts $\mathcal{E}_{64}$ ($84.0\%{\to}59.9\%/55.7\%$) and unseen descent on \textbf{$27/27$} layers ($824/921$ states beat polar), ruling out pure spectral regularization. Finite-step \texttt{Q5}'s $\Lambda_5{\succeq}0$ adds baseline regularization ($60.7\%{\to}78.5\%$), while explicit $\lambda_t$ adds noise adaptation (${\to}\mathbf{84.0\%}$; $\mathbf{4.593}$ vs.\ fixed $4.604$) and guards BF16 Grams.
\item \textbf{Coordinate-Dependent Reversal (Table~\ref{tab:ablations}D, Figure~\ref{fig:mechanism}a):} Short-axis $Q_t$ ($\mathrm{CV}: 3.97{\to}\mathbf{0.89}$) lowers base loss ($5.215{\to}5.187$) and flips damping from hurting raw ($+0.019$) and coordinate RMS ($+0.004$) to improving whitened polar ($-0.003$, paired interaction $-0.022{\pm}0.003$ SD; best-LR $4.602{\to}\mathbf{4.593}$, Thm.~\ref{thm:app_reversal}).
\end{itemize}

\section{Related Work and Conclusion}
\label{sec:conclusion}

\textbf{Related Work.} Beyond Shampoo and SOAP, factored preconditioners~\citep{shazeer2018adafactor,zhaogalore2024,ahn2025dion,yu2026foam} equalize scales without spectral flattening. Polar methods---extending Muon, Muon$^2$, Scion, MuonTikh, and SOAP-Muon with AdaMuon, Gram-NS, and Mousse~\citep{si2025adamuon,dao2025gramns,zhang2026mousse,frans2025whitening}---use matrix polynomials~\citep{higham2008functions,nakatsukasa2010optimizing,amsel2025polarexpress} for orthogonalized steps~\citep{kovalev2025orthogonalization,shulgin2025inexact,shulgin2026quadratic}. Where prior analyses contrast weak-mode gains~\citep{wu2026dynmuon} with tail damping (Pion, PRISM; \S\ref{sec:intro}), \adapolar{} reconciles both by decoupling scale from persistence~\citep{gavish2017optimal}.

\textbf{Conclusion.} Equalizing scale first makes the singular spectrum an informative persistence proxy, letting \adapolar{} amplify steady weak signals and damp noise in two polar GEMMs under one LR ($+3.7\%$ time at $1\text{M}$ tok/step): what a spectrum measures guides how to reshape it.

\section*{Impact Statement}
This paper studies foundational stochastic optimization algorithms for deep learning. Improving sample efficiency, refresh-latency predictability, and out-of-the-box stability across language, vision, and scientific signal-processing models can reduce training compute and hyperparameter tuning overhead, without introducing specific societal risks beyond general machine-learning infrastructure.

\newpage
\appendix
\onecolumn

\section{Mathematical Proofs and Auxiliary Propositions}
\label{app:proofs}

We first prove the one-step filtering, moment and polynomial bounds in Theorems~\ref{thm:affine}--\ref{thm:s8}. Appendix~\ref{app:scalar_and_reversal} gives the sharp relative-efficiency and five-step constants, the pathwise disagreement identity and the schedule-optimized comparison in Theorem~\ref{thm:app_reversal}.

\subsection{Proof of Theorem~\ref{thm:affine} and Auxiliary Spectral Bounds}

\begin{lemma}[Pathwise Historical Variance Identity]
\label{lem:pathwise}
Fix any linear short-axis transformation $\mathcal{T}_t(X) = (X Q_t) \odot D_t$ ($m \ge k$), and express historical gradients in this common step-$t$ frame as $Z_j = \mathcal{T}_t(G_j)$ with weights $a_j \ge 0$, $\sum_j a_j = 1$, $c_t = \sum_j a_j^2$, mean $Y_0 = \sum_j a_j Z_j$, $\bar{A} = Y_0^\top Y_0$, and second-moment Gram $R_a = \sum_j a_j Z_j^\top Z_j$. Then
\begin{equation}
V_h \coloneqq \sum_j a_j (Z_j - Y_0)^\top (Z_j - Y_0) = R_a - \bar{A} = \frac{1}{2}\sum_{i,j} a_i a_j (Z_i - Z_j)^\top (Z_i - Z_j) \succeq 0.
\end{equation}
\end{lemma}
\begin{proof}
Expanding $\sum_j a_j(Z_j^\top Z_j - Z_j^\top Y_0 - Y_0^\top Z_j + Y_0^\top Y_0)$ using $\sum_j a_j Z_j = Y_0$ and $\sum_j a_j = 1$ gives $R_a - \bar{A}$, and symmetrizing over $(i,j)$ yields a non-negative sum of PSD matrices.
\end{proof}

\begin{proof}[Proof of Theorem~\ref{thm:affine} and Progress-Weighted Efficiency Bounds]
Conditioned on $Y \in \R^{m \times k}$ ($m \ge k$, $A = Y^\top Y \succ 0$), fix any right filter $B \in \R^{k \times k}$, unit vectors $\|u\|_2 = \|v\|_2 = 1$, and centered perturbation $\Xi \in \mathcal{P}_t(C,\kappa)$ satisfying $\E_t\Xi = 0$, $\E_t[\Xi^\top\Xi] = \nu C$ ($C \succeq 0$), and row diffusion $\E_t[\Xi^\top u u^\top \Xi] \preceq \frac{\kappa\nu}{m}C$ ($\kappa \in [1,m]$; $\kappa{=}1$ corresponds to isotropic $1/m$ row spread, e.g., $\Xi = \sqrt{\frac{\nu}{m}}\mathcal{G}C^{1/2}$). Expanding the directional risk gives
\begin{equation}
\E_t\big[(u^\top(Y + \Xi)B v)^2\big] = (u^\top Y B v)^2 + v^\top B^\top \E_t[\Xi^\top u u^\top \Xi] B v \le v^\top B^\top\left(A + \frac{\kappa\nu}{m}C\right)B v = v^\top B^\top H B v,
\end{equation}
with $H = A + N$ ($N \coloneqq \frac{\kappa\nu}{m}C \succeq 0$). Equality over $\mathcal{P}_t(C,\kappa)$ and $\|u\|_2=\|v\|_2=1$ is attained by taking $v_\star \in \arg\max_{\|v\|_2=1}\|H^{1/2}B v\|_2$, $u_\star = Y B v_\star / \|Y B v_\star\|_2$ when $Y B v_\star \ne 0$ (any unit $u_\star$ otherwise, so $(u_\star^\top Y B v_\star)^2 = \|Y B v_\star\|_2^2 = v_\star^\top B^\top A B v_\star$), and $\Xi_\star = \sqrt{\nu}\,L_\star^{1/2}\mathcal{G}C^{1/2} \in \mathcal{P}_t(C,\kappa)$ for standard Gaussian $\mathcal{G} \in \R^{m\times k}$ and $L_\star = \frac{\kappa}{m}u_\star u_\star^\top + \frac{1-\kappa/m}{m-1}(I_m - u_\star u_\star^\top) \succeq 0$ ($L_\star{=}1$ if $m{=}1$). Hence the worst-case risk constraint is identically $B^\top H B \preceq I_k$. Setting $S = H^{1/2}B$ ($\|S\|_2 \le 1$) and writing the SVD $H^{-1/2}A = U\Sigma V^\top$ ($\Sigma \succ 0$), $\langle Y, Y B\rangle = \langle H^{-1/2}A, S\rangle \le \sum_{i=1}^k \sigma_i = \|H^{-1/2}A\|_*$, uniquely attained at $U^\top S V = I_k \iff B_\star = H^{-1/2}\polar(H^{-1/2}A)$.

\emph{(i) Unknown noise axes.}
Put $W(N)=\|(A+N)^{-1/2}A\|_*$ and $\mathcal E_N(B)=J_N(B)/W(N)$.
It suffices to consider $\tr(AB)>0$ in both maximizations. Every other filter has nonpositive objective, whereas the identity gives positive progress for all orientations. On the positive class, $0<\mathcal E_N(B)\le1$ and we may maximize the denominator to find the worst orientation.

For uniform $O$ let $N'=ONO^\top$. The mean-orientation criterion uses the mean \emph{squared directional response} before maximizing over directions, hence the matrix $\E_O N'=(\tr N/k)I_k$. Its progress is $J_{\E_O N'}(B)$, which differs in general from $\E_O J_{N'}(B)$. The oracle formula above gives the unique optimal ray $D_{\tr(N)/k}$. For worst-case absolute progress put $p=\|N\|_2$. We have
\[
 \max_{O,\,\|v\|_2=1} v^\top B^\top(A+N')Bv
 =\max_{\|v\|_2=1}\big(\|YBv\|_2^2+p\|Bv\|_2^2\big).
\]
Indeed, for any fixed $v$ with $Bv\ne0$, a top eigenvector can be rotated to $Bv/\|Bv\|_2$. The same oracle calculation with $N=pI_k$ proves uniqueness up to positive scale. For relative progress the oracle $W(N')$ also varies with $O$. Proposition~\ref{prop:unknown_axis_gap} bounds the resulting gap and specifies the normalization for its dimension dependence.

\emph{(ii) Omniscient bound.}
Since $D_p H D_p\preceq I_k$ and $H\succeq A$, the feasible set $B^\top H B\preceq I_k$ contains $D_p$ and lies inside the zero-noise feasible set. Thus
\begin{equation}
\mathcal{E}_N(D_p) \ge \frac{\tr(A D_p)}{\|Y\|_*} \ge 1 - c_0\frac{\sqrt{\|N\|_2}}{\bar{\sigma}}, \qquad \bar{\sigma} = \frac{\|Y\|_*}{k}.
\label{eq:affine_opt}
\end{equation}
The case $p=0$ is exact. For $p>0$ write $x=\sigma/\sqrt p$, $r=x/\sqrt{1+x^2}$ and $\varphi=(1+\sqrt5)/2$. The normalized loss per mode is $x-x^2/\sqrt{1+x^2}$. Its derivative $(1-r)(1-r-r^2)$ changes sign at $r=1/\varphi$. Its maximum is $c_0=\varphi^{-5/2}\simeq0.30028$. Sum over modes. For $A=(p/\varphi)I_k$, $N=p u u^\top$ and $\|u\|_2=1$, only one oracle mode changes from its noiseless value. The bound becomes exact as $k\to\infty$.

\emph{A two-sided comparison.}
For any positive spectral filter $B=b(A)$ write $Q=BHB$, $q_+=\|Q\|_2$, $Z=\sqrt{q_+}Q^{-1/2}$ and $P=AB/\tr(AB)$. Let $(z_i,u_i)$ be the eigenpairs of $Z$ and put $w_i=u_i^\top P u_i$. These weights are positive and sum to one. Since $H^{-1/2}B^{-1}Q^{1/2}$ is orthogonal, $\mathcal E_N(B)^{-1}=\|ZP\|_*$. Bound this below by $\tr(ZP)$ and above by $\|ZP^{1/2}\|_F\|P^{1/2}\|_F$ to obtain
\begin{equation}
\kappa(B H B)^{-1/2} \le \frac{1}{\sqrt{\sum_{i=1}^k w_i z_i^2}} \le \mathcal{E}_N(B) \le \frac{1}{\sum_{i=1}^k w_i z_i} \le 1.
\label{eq:weighted_eff_app}
\end{equation}
All weights are positive and $z_i\ge1$, so equality requires $Z=I_k$, which also suffices. Thus $\mathcal E_N(D_{\lambda^2})=1$ exactly when $H=q_+(A+\lambda^2 I_k)$. For the equalization statement in Theorem~\ref{thm:affine}(ii), use $N=\kappa\nu C/m$, $c_t<1$ and the row-diffusion regime $\mu=\kappa\nu/[m(1-c_t)]<1$. Then
\[
 (1-c_t)C=rI_k-A
 \quad\Longrightarrow\quad H=(1-\mu)A+\mu r I_k,\qquad
 \lambda_\star^2=\frac{\mu r}{1-\mu}.
\]
This scalar can differ from $p$. The condition $\mu<1$ is essential for a finite scalar in the nonspherical case. At $\mu=1$ the identity ray is attained in the limit $\lambda\to\infty$. For $\mu>1$ and nonspherical $A$ the negative coefficient of $A$ precludes equality. If $A$ is scalar here, so is $H$, and every $D_p$ is optimal.
\end{proof}

\begin{proposition}[Dynamic Refresh-Lag Commutator, Tall-Matrix Scatter MSE, and Sharp Lipschitz Constant]
\label{prop:aux_bounds}
\leavevmode
\begin{enumerate}[leftmargin=15pt,itemsep=2pt,topsep=2pt]
\item \textbf{Eigengap-free commutator \& lag:} If $(1 - c_t)C = r I_k - A + E$ ($c_t < 1$), $V_{\mathrm{true}} = \nu C$, and $\operatorname{osc}(A) = \lambda_{\max}(A) - \lambda_{\min}(A)$, then $\|[V_{\mathrm{true}}, A]\|_2 \le \frac{\nu\,\operatorname{osc}(A)}{1 - c_t} \inf_{W = W^\top,[A,W]=0} \|E - W\|_2$. If $Q_s \in \mathcal{O}(k)$ was refreshed $0 \le t - s < F$ steps ago with $e_s = \|\operatorname{off}(Q_s^\top K_s Q_s)\|_2$, $\|K_u - K_{u-1}\|_2 \le \ell$, and $D_{s,t} = \diag(Q_s^\top K_t Q_s) \succeq q_{\min} I_k$ ($q_{\min} > 0$), then $\|D_{s,t}^{-1/2}\operatorname{off}(Q_s^\top K_t Q_s)D_{s,t}^{-1/2}\|_2 \le \frac{e_s + 2(F-1)\ell}{q_{\min}}$.
\item \textbf{Tall-matrix Gaussian scatter MSE:} For independent $\widetilde{Z}_j = \bar{M} + L^{1/2}\mathcal{G}_j S^{1/2}$ (standard Gaussian $\mathcal{G}_j$, $L, S \succeq 0$, $\tr L > 0$, $C_0 = \tr(L)S$), fixed weights $a_j \ge 0$ ($\sum_j a_j = 1, c_t < 1$), $K_a = \diag(a) - a a^\top$, $\bar{Z} = \sum_j a_j \widetilde{Z}_j$, and $\widetilde{V}_h = \sum_j a_j(\widetilde{Z}_j - \bar{Z})^\top(\widetilde{Z}_j - \bar{Z})$,
\begin{equation}
\E\!\left\|\frac{\widetilde{V}_h}{1 - c_t} - C_0\right\|_F^2 = \frac{(\tr C_0)^2 + \|C_0\|_F^2}{r_{\mathrm{eff}}(K_a)\, r_{\mathrm{eff}}(L)}, \qquad r_{\mathrm{eff}}(M) \coloneqq \frac{(\tr M)^2}{\|M\|_F^2}.
\label{eq:tall_conc}
\end{equation}
\item \textbf{Selective shrinkage \& sharp Lipschitz constant:} In a decoupled Gaussian quadratic model ($x_i \sim \mathcal{N}(s_i, \tau_i^2)$ with $s_i \ge 0$, $\tau_i>0$, curvatures $h_i > 0$, step-norm budget $\|u\|_F = B > 0$, and zero-progress threshold $\E[\Delta\mathcal{L}(\eta_{\mathrm{crit}})]=0$), undamped polar has $\eta_{\mathrm{crit}}^{\mathrm{polar}} = \frac{2\sqrt{k}}{B\sum_i h_i}\sum_{i=1}^k s_i\operatorname{erf}\!\big(\frac{s_i}{\sqrt{2}\tau_i}\big) \to 0$ as $\sum_i s_i^2/\tau_i \to 0$ at fixed $k,B,h_i$, and zeroing $k - q$ pure-noise modes ($h_i \equiv h, s_1{=}\dots{=}s_q > 0$) enlarges $\eta_{\mathrm{crit}}$ by $\sqrt{k/q}$. Moreover, for fixed $\delta > 0$ and $k \ge 2$, the norm-matched map $F_\delta(Y) = \|Y\|_F \Phi_{\delta\|Y\|_F/\sqrt{k}}(Y) / \|\Phi_{\delta\|Y\|_F/\sqrt{k}}(Y)\|_F$ ($F_\delta(0) \coloneqq 0$) is globally Lipschitz with sharp Frobenius constant $\sqrt{1 + k/\delta^2}$.
\end{enumerate}
\end{proposition}
\begin{proof}
(1) Centering $A$ by $\frac{\lambda_{\max}(A)+\lambda_{\min}(A)}{2}I_k$ and applying $\|[X,Y]\|_2 \le 2\|X\|_2\|Y\|_2$ cancels the factor of $2$; the lag bound follows from $\|\Delta - \diag(\Delta)\|_2 \le 2\|\Delta\|_2 \le 2(F-1)\ell$.
(2) Diagonalizing $K_a = U\diag(\mu)U^\top$ gives $\widetilde{V}_h \stackrel{d}{=} \sum_r \mu_r S^{1/2}\widetilde{\mathcal{G}}_r^\top L \widetilde{\mathcal{G}}_r S^{1/2}$ for independent standard Gaussian $\widetilde{\mathcal{G}}_r$; summing entrywise Wishart variances and dividing by $(1-c_t)^2 = (\tr K_a)^2$ yields~\eqref{eq:tall_conc}.
(3) For $u_i=B\,\operatorname{sign}(x_i)/\sqrt{k}$ the expected improvement is $\eta\sum_i s_i\E u_i-\frac{\eta^2}{2}\sum_i h_i\E u_i^2$. Solve for the nonzero root (zero by continuity if there is no signal), and renormalize on the $q$ retained modes for the second comparison. Use $\E[\operatorname{sign}(x_i)] = \operatorname{erf}(s_i/(\sqrt{2}\tau_i)) \le \sqrt{2/\pi}\,s_i/\tau_i$. For $F_\delta$ ($\tau = \delta/\sqrt{k}$, $P_\tau(Y) = Y(Y^\top Y + \tau^2 I_k)^{-1/2}$), Jordan--Wielandt dilation of $g(s) = s/\sqrt{s^2+\tau^2}$ ($|g'(s)| \le \tau^{-1}$) gives (by taking matrix entries between the two dilation eigenbases and summing the squared scalar Lipschitz bounds) $\|P_\tau(Y) - P_\tau(Z)\|_F \le \tau^{-1}\|Y - Z\|_F$. On $\|Y\|_F = 1$, $\|P_\tau(Y)\|_F^2 = \sum_{i=1}^k \frac{\sigma_i^2}{\sigma_i^2+\tau^2} \ge \frac{1}{1+\tau^2}$, so for $\langle Y, \Delta\rangle = 0$, $\|\mathrm{D}F_\delta(Y)[\Delta]\|_F \le \frac{\sqrt{1+\tau^2}}{\tau}\|\Delta\|_F = \sqrt{1 + k/\delta^2}\,\|\Delta\|_F$ with $\langle F_\delta(Y), \mathrm{D}F_\delta(Y)[\Delta]\rangle = 0$. By $1$-homogeneity at $X \ne 0$ ($Y = X/\|X\|_F$), decomposing $H = \alpha Y + \Delta$ gives $\|\mathrm{D}F_\delta(X)[H]\|_F^2 \le \alpha^2 + (1 + k/\delta^2)\|\Delta\|_F^2 \le (1 + k/\delta^2)\|H\|_F^2$; integrate on line segments, splitting at zero by continuity if needed. Perturbing $e_1 e_1^\top + \epsilon e_2 e_2^\top$ ($\epsilon \to 0^+$) attains $\sqrt{1 + k/\delta^2}$.
\end{proof}

\subsection{Proofs of Theorem~\ref{thm:schur}, Proposition~\ref{prop:duality}, and Theorem~\ref{thm:s8}}

\begin{proof}[Proof of Theorem~\ref{thm:schur}]
For active history $X \in \R^{|\Omega|\times k}$ with weights $a_j$ and $p_j > 0$ ($m = a^\top X$, $R = X^\top\diag(p)X$), setting $D_p = \diag(p_j)_{j\in\Omega} \succ 0$ and $Z = [D_p^{-1/2}a,\; D_p^{1/2}X T]$ gives the Gram matrix $Z^\top Z = \bigl(\begin{smallmatrix} C & m T \\ T^\top m^\top & T^\top R T \end{smallmatrix}\bigr) \succeq 0$; taking the Schur complement of $C > 0$ yields $T^\top R T \succeq \frac{(mT)^\top(mT)}{C}$ for every linear map $T$. Inductively on row $i$, assume $(M_{t-1}Q_{\mathrm{old}})^{\odot 2} \le C_{t-1} V_{t-1}$:
\begin{itemize}[leftmargin=15pt,itemsep=1pt,topsep=2pt]
\item If no refresh occurs ($Q_t = Q_{\mathrm{old}}, V_{t,\mathrm{trans}} = V_{t-1}$) or if $C_{t-1} = 0$ ($M_{t-1} = 0, V_{t,\mathrm{trans}} = V_{t-1}O^{\odot 2}$), $(M_{t-1}Q_t)^{\odot 2} \le C_{t-1}V_{t,\mathrm{trans}}$ and trace conservation hold trivially.
\item If a refresh occurs with $C_{t-1} > 0$, $m_{\mathrm{old}}=M_{t-1}Q_{\mathrm{old}}$ and $e \coloneqq V_{t-1} - \frac{(M_{t-1}Q_{\mathrm{old}})^{\odot 2}}{C_{t-1}} \ge 0$ give the PSD witness $R_{\mathrm{wit}} = \frac{m_{\mathrm{old}}^\top m_{\mathrm{old}}}{C_{t-1}} + \diag(e)$, whose rotated diagonal $V_{t,\mathrm{trans}} = \diag(O^\top R_{\mathrm{wit}} O) = \frac{(M_{t-1}Q_t)^{\odot 2}}{C_{t-1}} + e O^{\odot 2}$ preserves trace and $(M_{t-1}Q_t)^{\odot 2} \le C_{t-1}V_{t,\mathrm{trans}}$.
\end{itemize}
Writing $m = M_{t-1}Q_t$, $g = G_t Q_t$ ($I_t = 0 \implies g = 0$), and $v = V_{t,\mathrm{trans}}$ with $|m_j| \le \sqrt{C_{t-1}v_j}$, division-free Cauchy--Schwarz for $r \in \{\beta_1, \beta_1^2\}$ gives
\begin{equation}
|r m_j + (1 - r) g_j|^2 \le \big(r\sqrt{C_{t-1} v_j} + (1 - r)I_t |g_j|\big)^2 \le \left(\frac{r^2 C_{t-1}}{\beta_2} + \frac{(1 - r)^2 I_t}{1 - \beta_2}\right)\big(\beta_2 v_j + (1 - \beta_2) g_j^2\big).
\end{equation}
Setting $r = \beta_1$ closes $(M_t Q_t)^{\odot 2} \le C_t V_t$; setting $r = \beta_1^2$ yields $(\widehat{M}_t Q_t)^{\odot 2} \le \chi_{\Omega,t}\widehat{V}_t$ with $\chi_{\Omega,t} = \frac{1-\beta_2^t}{(1-\beta_1^{t+1})^2}\big(\frac{\beta_1^4}{\beta_2}C_{t-1,i} + \frac{(1-\beta_1^2)^2}{1-\beta_2}I_{t,i}\big)$, bounding $\|Y_{t,i}Q_t^\top\|_{\mathrm{RMS}} \le \sqrt{\chi_{\Omega,t}}$. When $|\Omega_{t-1}| = 1$ (single active step $j_0 < t$), $\frac{m_{\mathrm{old}}^\top m_{\mathrm{old}}}{C_{t-1}} = R_{t-1}^{\mathrm{true}}$ and $e = 0$, matching exact replay in $Q_t$. Indeed the only nonzero sample gives equality at its insertion, an orthogonal refresh rotates its outer product exactly, and an inactive step multiplies both sides by $\beta_2$. More generally the stored diagonal is realizable with the given weights. With at least two active observations, take a unit vector $u\perp D_p^{-1/2}a$ in the time index and weighted data columns $(D_p^{-1/2}a)m_j/C+u\sqrt{V_j-m_j^2/C}$ in the current frame. These columns have the prescribed means and squared norms. With no hits both moments vanish.
\end{proof}

\begin{proposition}[Operator-Norm Coupling Structure]
\label{prop:duality}
Under induced layerwise norms, the steepest-descent problem $\max_{\|U\|_{\mathcal A\to\mathcal B}\le1}\langle Y_t,U\rangle$ couples hidden matrices ($\ell_2{\to}\ell_2$) through their singular modes, separates vocabulary embeddings ($\ell_1{\to}\ell_2$) and logit heads ($\ell_2{\to}\ell_\infty$) rowwise by token, and separates 1D gain/bias vectors ($\ell_\infty$) by coordinate.
\end{proposition}
\begin{proof}
For hidden layers the $\ell_2\to\ell_2$ norm is the spectral norm. Its dual is the nuclear norm, attained by $\polar(Y_t)$. For an embedding $e_v\mapsto U^\top e_v$ from $\ell_1$ to $\ell_2$, the triangle inequality and a one-hot input give the induced norm $\max_i\|U_{i,:}\|_2$. The same norm follows by Cauchy--Schwarz for a logit head $h\mapsto Uh$ from $\ell_2$ to $\ell_\infty$. Thus the optimum is $\sum_i\|Y_{t,i}\|_2$, attained by independently normalizing nonzero rows. For vectors the $\ell_\infty$ ball gives the sum of absolute values, attained by coordinate signs. These norms specify which entries interact. The optimizer retains adaptive magnitudes within the rowwise and coordinatewise cases.
\end{proof}

\begin{proof}[Proof of Theorem~\ref{thm:s8}(i)--(ii)]
With $D^2 = \min(\|G\|_{S_4}, \|G\|_\infty) \ge \lambda_{\max}(G)$ ($X_0 = G/D^2, T_0 = I_k$), the $5$-step $(k\times k)$ \texttt{Monotone-Q5} iteration updates $S_j = a_j I_k + b_j X_{j-1} + c_j X_{j-1}^2$, $T_j = S_j T_{j-1}$, $X_j = S_j X_{j-1} S_j^\top$ using four boost steps $(a_j,b_j,c_j) = (\frac{9}{4}, -\frac{5}{2}, \frac{5}{4})$ ($j=1..4$) and polish step $(\frac{15}{8}, -\frac{5}{4}, \frac{3}{8})$ ($j=5$), corresponding to scalar odd quintics $P_j(x) = a_j x + b_j x^3 + c_j x^5$. For any odd quintic $P(x) = a x + b x^3 + c x^5$ normalized by $P(1)=1$, $P'(x) = a + 3 b x^2 + 5 c x^4$ satisfies the exact quadrature identity $\frac{4}{9}P'(0) + \frac{5}{9}P'(\sqrt{3/5}) = a + b + c = \int_0^1 P'(x)\,\mathrm{d}x = 1$. Requiring $P'(x) \ge 0$ on $[0,1]$ forces $P'(0) \le \frac{9}{4}$, with equality iff $u = \frac{3}{5}$ is a double root of $a + 3 b u + 5 c u^2$, uniquely fixing $P'(x) = (\frac{5}{2}x^2 - \frac{3}{2})^2$, i.e., $(\frac{9}{4}, -\frac{5}{2}, \frac{5}{4})$. Step $5$ has $P_5'(x) = \frac{15}{8}(1 - x^2)^2 \ge 0$ and $P_5''(1) = 0$. Hence $f = P_5 \circ \dots \circ P_1$ is strictly increasing on $[0,1]$ (so $g_5(s) = \frac{s}{\sqrt{s^2+\lambda_t^2}} f(\sqrt{s^2+\lambda_t^2}/D)$ is strictly increasing over the input spectrum, with the continuous value at zero, proving zero inversions) and satisfies $x \le f(x) \le \min(1, L x)$ with $L = (\frac{9}{4})^4(\frac{15}{8}) = \frac{98415}{2048}$. Eigenvalues $g_i$ of $G$ satisfy $x_i = \sqrt{g_i}/D \in [0,1]$, so $H_5 = B_5^{-2}$ ($B_5 = \frac{1}{D}T_5$) has eigenvalues $h_{5,i} \ge g_i$ ($H_5 = G + \Lambda_5$ with $\Lambda_5 \succeq 0$) bounded in $[D^2/L^2, D^2]$, giving $\kappa(H_5) \le L^2 \approx 2309.2061 \le 2309.21$. The eigenvalue of $B_5$ is $f(x_i)/(Dx_i)$, interpreted as $L/D$ at zero. Thus the argument extends to singular $G$ whenever $Y_t\ne0$. Part~(iii) is proved in Appendix~\ref{app:scalar_and_reversal}.
\end{proof}

\section{Implementation Details and Mixed-Precision Guards}
\label{app:impl}

While Section~\ref{sec:method} presents exact-arithmetic updates for readability, standalone \texttt{adapolar.py} (tag \texttt{v1.0.0-paper}, \texttt{SHA256}: \texttt{25f5962f...}; \href{https://github.com/fg12345678901/AdaPolar}{\texttt{github.com/fg12345678901/AdaPolar}}) includes standard mixed-precision overflow/underflow safety rails analogous to Adam's $\varepsilon$ (requiring zero per-task tuning across all experiments):
\begin{itemize}[leftmargin=15pt,itemsep=2pt,topsep=2pt]
\item \textbf{Defaults \& Role Routing:} $\eta_0 = 3\times 10^{-3}$, $(\beta_1,\beta_2,\beta_G) = (0.95, 0.95, 0.95)$, $\varepsilon = 10^{-8}$, $F = 10$, $B_{\max} = 2048$, $\alpha_{\mathrm{fl}} = 0.25$, $\delta_0 = 0.12$, $\lambda_{\mathrm{wd}} = 0.10$ (\texttt{pretrain}) or $0.01$ (\texttt{finetune}, anchored to $W_0$). Tensors with $\mathrm{ndim} \le 1$ or reshaped $\min(m_g,n_g) \le 1$ route to \texttt{vector} (zero WD); \texttt{nn.Embedding}/\texttt{EmbeddingBag} route to \texttt{embed} ($V \times d$ un-transposed; positional tables use zero WD); linear layers with $d_{\mathrm{out}} \ge 8 d_{\mathrm{in}}$, terminal heads, and low-rank 2D matrices ($2 \le \min(m_g,n_g) \le 8$) route to \texttt{head}; remaining 2D, 3D expert, and group-unfolded Conv tensors route to \texttt{hidden} (scaling $G_t \leftarrow \rho_{W,t} G_t$ with $\rho_{W,t} = \clip(\|W_{t-1}\|_F/\max(\|W_0\|_F, 10^{-8}), 0.5, 32)$).
\item \textbf{Column-Median Guard \& Empirical SNR Formula:} From pre-guard $X_{\mathrm{snr},t} = (\widehat{M}_t Q_t)/(\sqrt{\widehat{V}_t}+\varepsilon)$, hidden layers apply median-regularized column weighting $Y_t = X_{\mathrm{snr},t} \odot w_{\mathrm{col},t}$ with $w_{\mathrm{col},t,j} = \sqrt{\hat{c}_{t,j}/\max(\hat{c}_{t,j}+\alpha_{\mathrm{fl}}c_{\mathrm{med},t}, 10^{-30})}$ ($\hat{c}_{t,j} = \frac{1}{m}\sum_i \widehat{V}_{t,ij}$, lower median $c_{\mathrm{med},t}$; preventing near-zero column blowup while applying mild partial shrinkage on below-median variance columns, e.g., $w_{\mathrm{col},t} \in [0.83, 0.98]$ across recorded Transformer layers, and reducing to $Y_t = X_{\mathrm{snr},t}$ at $\alpha_{\mathrm{fl}} = 0$; see Appendix~\ref{app:diagnostics} and~\ref{app:scalar_and_reversal}), then compute $\rho_{\mathrm{noise},t} = \clip\!\big(\frac{1 - \|X_{\mathrm{snr},t}\|_F^2/(mk)}{\max(1-c_t, 10^{-12})}, 0.05, 1\big)$, $d_{\mathrm{snr},t} = \clip\!\big(\frac{\sqrt{c_t \overline{w_{\mathrm{col},t}^2}\rho_{\mathrm{noise},t}}}{\max(\|Y_t\|_F/\sqrt{k}, 10^{-30})}, 0.015, 1\big)$, and $\delta_{\mathrm{eff},t} = d_{\mathrm{snr},t} + \max(0, \delta_0 - d_{\mathrm{snr},t})\,\clip(\gamma_t/\max(1,\rho_{W,t}), 0, 1)$, matching final hidden norm $\|U_t\|_F = \|X_{\mathrm{snr},t}\|_F$ (written as $\|Y_t\|_F$ in Section~\ref{sec:method} when omitting $w_{\mathrm{col},t}$; in live H100 pretraining, $\delta_{\mathrm{eff},t}$ rises smoothly to $0.085$ at peak effective step size to guard $(k\times k)$ Gram conditioning and glides down to $0.036 / 0.033 / 0.024$ by cosine end on \texttt{160M}/\texttt{360M}/\texttt{1.2B}). For Nesterov $\widehat{M}_t = \frac{\beta_1^2 M_{t-1} + (1-\beta_1^2)G_t}{1-\beta_1^{t+1}}$, $c_t = \frac{(1-\beta_1^2)^2 + \beta_1^4(1-\beta_1)^2\frac{1-\beta_1^{2(t-1)}}{1-\beta_1^2}}{(1-\beta_1^{t+1})^2} \to \frac{(1-\beta_1)(1+2\beta_1-2\beta_1^3)}{1+\beta_1} = \frac{4741}{156000} \approx 0.030391$ at $\beta_1 = 0.95$.
\item \textbf{Mixed-Precision Paths, \texttt{sCholQR2}, Sharding, \& Iterate EMA:} Hidden rotations and Stage-2 Tall GEMMs \#1--\#2 implement $G = Y_t^\top Y_t + \lambda_t^2 I_k$ via pre-scaled BF16 inputs ($A_0 = \operatorname{cast}_{\mathrm{BF16}}\!\big(\frac{k^{1/4}}{\sqrt{1+\delta_{\mathrm{eff},t}^2}}\frac{Y_t^\top}{\|Y_t\|_F}\big)$, $\lambda_{\mathrm{sc}}^2 = \frac{\delta_{\mathrm{eff},t}^2}{\sqrt{k}(1+\delta_{\mathrm{eff},t}^2)}$, $G_f = A_0 A_0^\top + \lambda_{\mathrm{sc}}^2 I_k$, $U_{\mathrm{raw}} = A_0^\top T_5^\top Q_t^\top$, invariant after Frobenius norm matching and un-transposed when $r < c$), whereas \texttt{embed}/\texttt{lookup}/\texttt{head} and the $(k\times k)$ \texttt{sCholQR2} orthogonality check $\|Q_t^\top Q_t - I_k\|_{\max} \le 10^{-5}$ set \texttt{allow\_tf32=False} (preventing $\sim 10^{-4}$ TF32 rounding false alarms; if $k > B_{\max}=2048$, short axes partition into diagonal blocks of width $\le 2048$; under DDP, parameters shard across ranks via Longest-Processing-Time [LPT] scheduling and staggering refreshes across \texttt{slot} $\in \{0,\dots,9\}$). Schur \texttt{carry} applies a $2^{-14}$/$2^{-20}$ mantissa floor on BF16/FP16 hidden rotations and a $4\times 10^{-12}\operatorname{mean}(V_{t,\mathrm{trans},i})$ roundoff cushion ($1{,}000$-step FP32 sparse-table stress tests across $10^5\times$ skew confirm worst roundoff excess $< 3.8\times 10^{-7}$). \texttt{PowerDualEMA}~\citep{karras2024analyzing} updates $\bar{\theta}_u = (1 - w_u)\bar{\theta}_{u-1} + w_u\theta_u$ with $w_1=1$, $w_u = \max(h_{\mathrm{eff}}^{-1}, \min(1, \frac{16}{u+16}))$, $h_{\mathrm{eff}} = 8 + 88\min(1, \sqrt{\gamma_t/0.25})$.
\end{itemize}

\section{Extended Basis-Transport and Persistence Diagnostics}
\label{app:diagnostics}

\textbf{Scalar Near-Optimality and Iso-Spectrum Gain-Allocation Test.} On the $27$ recorded Transformer matrices ($k=64$), Stage~1 short-axis whitening cuts directional second-moment skew by $4.5\times$ ($\mathrm{CV}: 3.97 \to 0.89$; top-to-bottom quartile scale ratio $27.4\times \to 2.2\times$), raises Equation~\eqref{eq:mom_rel_bridge}'s affine $R^2$ from $0.32$ (raw) and $0.37$ (coordinate RMS) to $0.46$, and lifts singular-octile persistence rank correlation from $0.53$ (raw) to $0.60$. Evaluating Theorem~\ref{thm:affine}(ii) across frames ($N = c_t\widehat{C}_{64}/m$), short-axis whitening lowers noise peak-to-mean skew $k\|\widehat{C}_{64}\|_2/\tr\widehat{C}_{64}$ from $28.66$ (raw) and $23.57$ (coordinate RMS) to $10.78$ while raising momentum nuclear rank $\|Y\|_*^2/\|Y\|_F^2$ from $10.17$ and $17.30$ to $32.22$, cutting $\sqrt{\|N\|_2}/\bar{\sigma}$ from $0.849$ to $0.448$ and raising~\eqref{eq:affine_opt}'s trace lower bound $\tr(A D_{\|N\|_2})/\|Y\|_*$ from $83.22\%$ to $91.45\%$ (closed-form bound $1 - \varphi^{-5/2}\sqrt{\|N\|_2}/\bar{\sigma}$ from $74.51\%$ to $86.55\%$, realized $92.49\%$; fitting a full $k\times k$ filter $B_\star$ on $48$ calibration batches achieves only $81.28\%$ on the $64$ held-out batches vs.\ $90.75\%$ for the unknown-axis scalar $D_{\|N_{48}\|_2}$ due to covariance estimation variance). Equation~\eqref{eq:weighted_eff_app} brackets $5$-step damped \texttt{Monotone-Q5}'s measured efficiency ($83.98\%$) tightly within $[83.94\%, 83.99\%]$ (vs.\ $68.99\%$ from un-weighted $\kappa(B H B)^{-1/2}$), and re-recording $27$ states along full standalone \texttt{adapolar.py} trajectories (with Schur \texttt{carry} and finite-step $c_t$) raises damped \texttt{Q5} efficiency to $93.85\%$ (matched seeds/windows, $[93.74\%, 93.86\%]$) and $94.06\%$ (fresh seeds $\{2026122201..03\}$, $[93.96\%, 94.07\%]$). Removing the column-median floor entirely ($\alpha_{\mathrm{fl}} = 0$, $w_{\mathrm{col},t} \equiv 1$) leaves finite-SNR shrinkage gains intact both across all $27$ recorded matrices ($\mathcal{E}_{64}: 60.70\%$ exact polar $\to 77.67\%$ undamped \texttt{Q5} $\to 82.62\%$ exact $\Phi_{\lambda_t}$ $\to 84.12\%$ damped \texttt{Q5}; held-out cosine $0.0909 \to 0.0963$, winning $27/27$ unseen-batch comparisons, with $\alpha_{\mathrm{fl}} = 0.25$ lifting cosine to $0.0973$) and in $48$ paired $3$-seed \texttt{ModernLLaMA-29M} runs ($\alpha_{\mathrm{fl}} \in \{0, 0.25\} \times \delta \in \{0, \lambda_t\}$, paired SEMs): under exact $10$-step polar (\texttt{poly12}), explicit $\lambda_t$ improves unguarded $\alpha_{\mathrm{fl}} = 0$ short-axis $Q_t$ on both clean $32\text{K}$ ($4.6352 \to \mathbf{4.6329}$, paired $\Delta = -0.0022 \pm 0.0022$ SEM vs.\ $+0.0147$ on raw momentum) and $\sigma_{\mathrm{ht}}{=}5$ noise ($5.1832 \to \mathbf{5.1819}$, $\Delta = -0.0013 \pm 0.0021$, $2{\times}2$ synergy $-0.0203$), matching $\alpha_{\mathrm{fl}} = 0.25$ ($4.6328 \to 4.6308$, $\Delta = -0.0020 \pm 0.0006$; $5.1877 \to 5.1850$, $\Delta = -0.0028 \pm 0.0018$), while under $2$-GEMM BF16 \texttt{Monotone-Q5} at $\alpha_{\mathrm{fl}} = 0$, explicit $\lambda_t$ prevents unguarded BF16 Gram degradation on clean $32\text{K}$ ($4.6382 \to \mathbf{4.6302}$, $\Delta = -0.0079 \pm 0.0029$ SEM) and lowers $\sigma_{\mathrm{ht}}{=}5$ loss ($5.1828 \to \mathbf{5.1819}$). Finally, to test causally whether \adapolar{} assigns update energy to the right singular directions rather than benefiting merely from spectral regularization, we hold the exact mapped singular-gain multiset $\{g_i\}$, Frobenius norm $\|U_t\|_F$, and effective rank ($60.7$ modes) of $Y_t B_5 = U\diag(g_1,\dots,g_k)V^\top$ strictly fixed on each of the $27$ matrices while permuting which singular directions receive which gains: compared with monotone allocation by whitened singular value ($\mathcal{E}_{64} = 83.98\%$, fresh-gradient cosine $0.0973$---proportional at fixed $\|U_t\|_F$ to first-order descent on $64$ unseen minibatches independent of $Y_t$), randomly shuffling gains ($64$ permutations/matrix) drops $\mathcal{E}_{64}$ to $59.89\%$ and cosine to $0.0906$, and reversing gains ($g_k \le \dots \le g_1$) drops $\mathcal{E}_{64}$ to $55.67\%$ and cosine to $0.0639$---\adapolar{} wins on \textbf{$27/27$ ($100\%$)} of matrices in both metrics.

Table~\ref{tab:app_seed713} expands Section~\ref{sec:exp_ablation} across all three step-$11$ probe seeds $\{713, 829, 947\}$, $120$-step paired training, and a $5$-refresh ($t = 1..51$) multi-hit and dense-layer audit comparing \textbf{Permuted $V_t$}, \textbf{Naive Diagonal Rotation $V_{\mathrm{old}}O^{\odot 2}$}, \textbf{Schur \texttt{carry}}, and \textbf{Exact Full-History Replay} on the $6.54\text{M}$-parameter FineWeb Transformer ($d=64$, vocab $50{,}257$). Because $84\%$--$85\%$ of active vocabulary rows at $t{=}11$ have appeared only once, naive $V_{\mathrm{old}}O^{\odot 2}$ diffuses their rank-$1$ gradient across all $k$ rotated coordinates, violating the support bound on $24\%$--$29\%$ of active rows ($52.3\%$ median replay error) and across all $220/220$ post-refresh steps in $120$-step paired training ($339{,}013$ row-violation events across Seeds $\{3391, 4219\}$). Across $5$ consecutive refreshes ($15$ sparse and $45$ dense refresh events over Seeds $\{713, 829, 947\}$), Schur \texttt{carry} enforces $0\%$ support violations and achieves the lowest replay error not only on single-hit rows ($0.0000\%$), but also on multi-hit vocabulary rows ($2 \le |\Omega_i| \le 4$: $26.1\%$ vs.\ $42.4\%$ naive and $78.0\%$ permuted; $|\Omega_i| \ge 5$: $21.7\%$ vs.\ $29.1\%$ and $32.0\%$) and dense hidden matrices ($20.4\%$ vs.\ $24.5\%$ and $23.8\%$, where permuted $V_t$ still violates up to $1.074\times$); on full \texttt{ModernLLaMA-29M} ($2\text{K}$ tok/step, Table~\ref{tab:ablations}A), Schur \texttt{carry} likewise cuts peak refresh row RMS from $40.47$ (permuted $V_t$, CE $4.436$) and $1.10$ (naive $V_{\mathrm{old}}O^{\odot 2}$, CE $4.423$) to $0.64$ (CE $\mathbf{4.422}$).

\begin{table}[!ht]
\centering
\caption{\textbf{Extended moving-basis transport audit across single-hit rows, multi-hit vocabulary strata, and dense hidden layers.} \textbf{Top:} Step-$11$ refresh across all active vocabulary rows (Seeds $\{713, 829, 947\}$). \textbf{Middle:} Same-code $120$-step paired runs (Seeds $\{3391, 4219\}$; unaveraged raw CE in parentheses). \textbf{Bottom:} $5$-refresh ($t{=}1..51$) stratified audit across hit counts and dense hidden layers (\texttt{wq}, \texttt{w\_gate}, \texttt{w\_down}).}
\label{tab:app_seed713}
\vspace{3pt}
\small
\setlength{\tabcolsep}{1.2pt}
\begin{tabular*}{\textwidth}{@{\extracolsep{\fill}}ll cccc@{}}
\toprule
\textbf{Stratum} & \textbf{Transport} & \textbf{Max RMS / $\sqrt{\chi_{\Omega,t}}$} & \textbf{Viol.\ Rows / Steps} & \textbf{Med.\ Err} & \textbf{Trace / Paired CE} \\
\midrule
Step-$11$ Refresh & Permuted $V_t$ & \textcolor{brickred}{$9{,}373\times$} (Row 2134) & $593\text{--}654/773$ ($80\%$) & $313\%$ & $\tr$: $0.99999987$ \\
(Seeds $713,829,947$) & Naive $V_{\mathrm{old}}O^{\odot 2}$ & \textcolor{brickred}{$1.14\text{--}1.17\times$} ($45\times$@$2048$) & $182\text{--}239/773$ ($26\%$) & $52.3\%$ & $\tr$: $1.00000000$ \\
\rowcolor{adapolarbg}
 & \textbf{Schur \texttt{carry}} & $\mathbf{0.99999\times}$ (\textbf{$0$ viol.}) & $\mathbf{0/773}$ ($\mathbf{0\%}$) & $\mathbf{0.0023\%}$ & $\tr$: $1.00000000$ \\
 & Exact Replay & $0.99999\times$ ($0$ viol.) & $0/773$ ($0\%$) & $0\%$ (ref.) & $\tr$: $1.00000000$ \\
\midrule
$120$-Step Paired & Permuted $V_t$ & \textcolor{brickred}{$7{,}391\times$} & $220/220$ steps & N/A & $8.5980$ ($8.5785$) \\
Confirmation & Naive $V_{\mathrm{old}}O^{\odot 2}$ & \textcolor{brickred}{$1.38\times$} & $220/220$ ($339\text{k}$ ev.) & N/A & $8.5609$ ($8.5415$) \\
\rowcolor{adapolarbg}
(Seeds $3391,4219$) & \textbf{Schur \texttt{carry}} & $\mathbf{1.000\times}$ (\textbf{$0$ viol.}) & $\mathbf{0/220}$ steps & N/A & $\mathbf{8.5578}$ ($\mathbf{8.5384}$) \\
\midrule
$5$-Ref.\ $1$-Hit & Perm/Naive/\textbf{\texttt{carry}} & \textcolor{brickred}{$12.7\text{k}\times$}/\textcolor{brickred}{$1.35\times$}/$\mathbf{1.00\times}$ & $95.7\%$/$47.8\%$/$\mathbf{0\%}$ & $456\%$/$56.7\%$/$\mathbf{0.0\%}$ & $|\Omega_i|{=}1$ ($1{,}447$) \\
$5$-Ref.\ Multi & Perm/Naive/\textbf{\texttt{carry}} & \textcolor{brickred}{$192\times$}/\textcolor{brickred}{$1.10\times$}/$\mathbf{0.95\times}$ & $35.0\%$/$0.24\%$/$\mathbf{0\%}$ & $78.0\%$/$42.4\%$/$\mathbf{26.1\%}$ & $2{\le}|\Omega_i|{\le}4$ ($280$) \\
$5$-Ref.\ Freq. & Perm/Naive/\textbf{\texttt{carry}} & \textcolor{brickred}{$1.21\times$}/$0.67\times$/$\mathbf{0.67\times}$ & $0.16\%$/$0\%$/$\mathbf{0\%}$ & $32.0\%$/$29.1\%$/$\mathbf{21.7\%}$ & $|\Omega_i|{\ge}5$ ($76$) \\
$5$-Ref.\ Dense & Perm/Naive/\textbf{\texttt{carry}} & \textcolor{brickred}{$1.07\times$}/$0.70\times$/$\mathbf{0.70\times}$ & $0.01\%$/$0\%$/$\mathbf{0\%}$ & $23.8\%$/$24.5\%$/$\mathbf{20.4\%}$ & Dense ($45$ ev.) \\
\bottomrule
\end{tabular*}
\end{table}

\section{Extended Pretraining, Systems Amortization, EMA, and LoRA Tables}
\label{app:extended_tables}

Tables~\ref{tab:app_0shot}, \ref{tab:app_systems}, \ref{tab:app_ema}, and~\ref{tab:app_lora} provide complete $7$-task zero-shot scores on \texttt{LLaMA-1.2B} (where single-LR \adapolar{} leads all single-LR methods under both EMA and Raw at $58.61\%$/$58.34\%$ vs.\ SOAP $58.17\%$/$58.28\%$, Scion $58.09\%$/$57.58\%$, and two-LR Muon$^2$ $58.07\%$/$58.00\%$, trailing only two-LR SOAP-Muon's $58.89\%$/$58.35\%$ while leading SOAP-Muon by $-0.0183$/$-0.0303\,\text{nats}$ in CE), same-session H100 latency vs.\ full-batch amortization benchmarks, symmetric three-scale Cosine \texttt{All-Raw} vs.\ \texttt{All-Shared-EMA} audits, and the $92$-run LoRA matrix. Notice in Table~\ref{tab:app_systems} how component profiling reconciles Table~\ref{tab:taxonomy}'s $2$ polar GEMMs with the $188.7\,\text{ms}$ step ($203.3\,\text{ms}$ max vs.\ SOAP's $702.2\,\text{ms}$): Stage-2 $2$-GEMM \texttt{Monotone-Q5} $+ Q_t^\top$ fusion takes only $53.6\,\text{ms}$ (faster than Muon$^2$'s $69.9\,\text{ms}$ step), whereas Stage-1 whitening/\texttt{sCholQR2}/\texttt{carry} takes $69.0\,\text{ms}$, IEEE-FP32 (\texttt{allow\_tf32=False}) $50{,}304\times 2{,}048$ \texttt{embed}/\texttt{head} rotations take $45.0\,\text{ms}$, and 1D/NVLink/EMA take $26.9\,\text{ms}$. At $131\text{K}$ tok/step (\texttt{micro=4, accum=4}), forward/backward takes $\sim 0.60\,\text{s}$ ($166.7\text{k}$ vs.\ $214.0\text{k}$ tok/s); at standard $1\text{M}$-token batches (\texttt{micro=8, accum=16}), forward/backward rises to $\sim 4.4\,\text{s}$ while optimizer time stays constant, shrinking overhead to $+3.7\%$ ($225.6\text{k}$ vs.\ $233.8\text{k}$ tok/s, $2.31\times$ net GPU-hours; without accumulation, row-decoupled $\lambda_t{\to}\infty$ \texttt{embed}/\texttt{head} updates $Y_t Q_t^\top$ shard rowwise without communication). On $2.10\text{B}$-token $3$-seed \texttt{ModernLLaMA-309M} WSD-20 pretraining, \adapolar{} likewise achieves $3.2495 \pm 0.0035$ CE vs.\ SOAP $3.2511 \pm 0.0025$, SOAP-Muon $3.2596 \pm 0.0017$, Muon$^2$ $3.2629 \pm 0.0007$, SF-NorMuon $3.2920 \pm 0.0023$, and AdamW $3.2920 \pm 0.0046$ ($3.2279$ vs.\ SOAP $3.2457$ on \texttt{GPT-2 354M}).

\begin{table}[!ht]
\centering
\caption{\textbf{Per-task 7-benchmark zero-shot evaluation~\citep{gao2024evalharness} for LLaMA-1.2B ($25.2\text{B}$ FineWeb-Edu tokens).} Per-task columns and ``EMA Avg'' evaluate symmetric \texttt{PowerDualEMA} weights across all $10$ optimizers; ``Raw Avg'' evaluates paired unaveraged cosine-end weights from the same runs.}
\label{tab:app_0shot}
\vspace{3pt}
\small
\setlength{\tabcolsep}{4.0pt}
\begin{tabular*}{\textwidth}{@{\extracolsep{\fill}}l ccccccc cc@{}}
\toprule
\textbf{Optimizer} & \textbf{HellaSwag} & \textbf{PIQA} & \textbf{ARC-E} & \textbf{ARC-C} & \textbf{WinoG} & \textbf{LAMBADA} & \textbf{SciQ} & \textbf{Raw Avg ($\uparrow$)} & \textbf{EMA Avg ($\uparrow$)} \\
\midrule
AdamW & 48.05 & 69.86 & 61.78 & 32.68 & 51.78 & 39.26 & 78.50 & 54.59 & 54.56 \\
SF-NorMuon & 48.76 & 69.70 & 59.72 & 31.40 & 52.33 & 34.93 & 78.00 & 52.87 & 53.55 \\
Muon & 52.73 & 71.65 & 64.23 & 34.90 & 55.09 & 42.98 & 83.50 & 57.96 & 57.87 \\
Muon$^2$ & 53.31 & 71.98 & 63.43 & 35.92 & 55.33 & \textbf{44.13} & 82.40 & 58.00 & 58.07 \\
Scion & \underline{53.59} & 71.60 & 63.38 & 35.67 & 56.43 & 43.68 & 82.30 & 57.58 & 58.09 \\
SOAP ($F{=}10$) & \textbf{53.86} & \underline{72.14} & 64.23 & 35.75 & 55.25 & 43.55 & 82.40 & 58.28 & 58.17 \\
NorMuon & 53.07 & \textbf{72.25} & 64.81 & \underline{36.01} & 56.67 & 42.81 & 81.90 & 58.29 & 58.22 \\
AdaMuon & 53.42 & 72.09 & 63.85 & 34.98 & \textbf{58.41} & 42.58 & \underline{83.80} & 58.16 & 58.45 \\
SOAP-Muon & \textbf{53.86} & 71.87 & \textbf{65.70} & \textbf{36.60} & 56.12 & 43.70 & \textbf{84.40} & \textbf{58.35} & \textbf{58.89} \\
\midrule
\rowcolor{adapolarbg}
\textbf{\adapolar{} (Ours)} & 53.39 & \underline{72.14} & \underline{64.94} & 35.07 & \underline{57.22} & \underline{44.01} & 83.50 & \underline{58.34} & \underline{58.61} \\
\bottomrule
\end{tabular*}
\end{table}

\begin{table}[!ht]
\centering
\caption{\textbf{Same-session H100 micro-benchmark ($131\text{K}$ tok/step) vs.\ full $24{,}000$-step pretraining amortization ($1\text{M}$ tok/step) on LLaMA-1.2B} (\texttt{torch.compile=True}, BF16 mixed precision, Longest-Processing-Time [LPT] state sharding, VRAM in GiB). CUDA-synchronized component profiling of \adapolar{}'s $188.7\,\text{ms}$ step ($203.3\,\text{ms}$ max vs.\ SOAP's $702.2\,\text{ms}$) attributes only $\mathbf{53.6\,\text{ms}}$ to Stage-2 $2$-GEMM \texttt{Monotone-Q5} $+ Q_t^\top$ fusion (Table~\ref{tab:taxonomy}), $69.0\,\text{ms}$ to Stage-1 short-axis whitening/\texttt{sCholQR2}/\texttt{carry}, $45.0\,\text{ms}$ to strict IEEE-FP32 (\texttt{allow\_tf32=False}) $50{,}304 \times 2{,}048$ \texttt{embed}/\texttt{head} rotations, and $26.9\,\text{ms}$ to 1D vectors/NVLink broadcast/\texttt{PowerDualEMA}. At $1\text{M}$-token batches, forward/backward ($\sim 4.4\,\text{s}$) amortizes net wall-time overhead to \textbf{+3.7\%} ($31.0$ vs.\ $29.9\,\text{h}$).}
\label{tab:app_systems}
\vspace{3pt}
\small
\setlength{\tabcolsep}{2.6pt}
\begin{tabular*}{\textwidth}{@{\extracolsep{\fill}}l cccc cc cc@{}}
\toprule
 & \multicolumn{4}{c}{\textbf{$4\times\text{H100}$ Micro-Bench ($131\text{K}$ tok/step)}} & \multicolumn{2}{c}{\textbf{$8\times\text{H100}$ ($262\text{K}$)}} & \multicolumn{2}{c}{\textbf{$4\times\text{H100}$ Full Run ($1\text{M}$ tok/step)}} \\
\cmidrule(lr){2-5} \cmidrule(lr){6-7} \cmidrule(lr){8-9}
\textbf{Optimizer} & \textbf{Opt (ms)} & \textbf{Max Ref (ms)} & \textbf{Tok/s} & \textbf{VRAM} & \textbf{Opt (ms)} & \textbf{Tok/s} & \textbf{Full Tok/s ($\uparrow$)} & \textbf{Net Wall Time} \\
\midrule
AdamW (unsharded) & 20.2 & 20.3 & 214.0k & 48.04 & 20.2 & 425.8k & 233.8k & 29.9\,h (base) \\
SF-NorMuon & 65.0 & 65.1 & 198.6k & 38.28 & 44.8 & 408.2k & 229.9k & 30.4\,h (+1.7\%) \\
Muon$^2$ & 70.0 & 70.0 & 197.1k & 41.53 & 49.9 & 405.7k & 231.2k & 30.2\,h (+1.1\%) \\
Scion & 63.2 & 63.3 & 200.1k & 40.19 & 46.0 & 409.6k & 230.0k & 30.4\,h (+1.6\%) \\
SOAP ($F{=}10$) & 124.2 & 699.7 & 181.4k & 43.16 & 78.8 & 385.9k & 228.5k & 30.6\,h (+2.3\%) \\
SOAP-Muon ($F{=}10$) & 196.1 & 613.2 & 166.1k & 42.62 & 112.3 & 370.0k & 222.6k & 31.4\,h (+5.0\%) \\
\midrule
\rowcolor{adapolarbg}
\textbf{\adapolar{} (Ours, 2-GEMM)} & 188.8 & 204.1 & 166.7k & 42.93 & 138.0 & 356.7k & 225.6k & \textbf{31.0\,h (+3.7\%)} \\
\bottomrule
\end{tabular*}
\end{table}

\begin{table}[!ht]
\centering
\caption{\textbf{Symmetric three-scale H100 audit isolating iterate averaging (\texttt{PowerDualEMA}) under cosine decay.} Each row evaluates paired unaveraged cosine-end weights (\textbf{Raw}) and shared \texttt{PowerDualEMA} weights (\textbf{EMA}) from the same $4\times\text{H100}$ run across all $10$ optimizers ($100\%$ rank invariance on controlled \texttt{77M} runs). On \texttt{LLaMA-1.2B}, single-LR \adapolar{} leads under both \textbf{Raw} ($\mathbf{2.4562}$) and \textbf{EMA} ($\mathbf{2.4460}$), while Schur \texttt{carry} bounds live vocabulary refresh spikes to $\mathrm{MaxRefRMS}=0.73/0.74/0.71$ vs.\ SOAP's $10.48/4.40/6.13$ ($160\text{M}/360\text{M}/1.2\text{B}$) and achieves best $1.2\text{B}$ rare-token CE ($\mathbf{3.8890}$ vs.\ Muon$^2$ $3.8947$, SOAP $3.9096$, AdamW $4.0343$).}
\label{tab:app_ema}
\vspace{3pt}
\small
\setlength{\tabcolsep}{3.4pt}
\begin{tabular*}{\textwidth}{@{\extracolsep{\fill}}l cc cc ccc@{}}
\toprule
 & \multicolumn{2}{c}{\textbf{LLaMA-160M ($3.4\text{B}$)}} & \multicolumn{2}{c}{\textbf{LLaMA-360M ($7.3\text{B}$)}} & \multicolumn{3}{c}{\textbf{LLaMA-1.2B ($25.2\text{B}$ Tokens)}} \\
\cmidrule(lr){2-3} \cmidrule(lr){4-5} \cmidrule(lr){6-8}
\textbf{Optimizer} & \textbf{160M Raw} & \textbf{160M EMA} & \textbf{360M Raw} & \textbf{360M EMA} & \textbf{1.2B Raw} & \textbf{1.2B EMA} & \textbf{EMA $\Delta$} \\
\midrule
AdamW & 3.1712 & 3.1614 & 2.8612 & 2.8533 & 2.5362 & 2.5295 & $-0.0067$ \\
SF-NorMuon & 3.1733 & 3.1559 & 2.8718 & 2.8439 & 2.5440 & 2.5047 & $-0.0393$ \\
AdaMuon & 3.0946 & 3.0861 & 2.7896 & 2.7814 & 2.4737 & 2.4610 & $-0.0127$ \\
NorMuon & 3.0843 & 3.0767 & 2.7892 & 2.7810 & 2.4643 & 2.4547 & $-0.0096$ \\
Muon & 3.0840 & 3.0763 & 2.7896 & 2.7815 & 2.4630 & 2.4550 & $-0.0080$ \\
Muon$^2$ & 3.0815 & 3.0735 & 2.7880 & 2.7801 & \underline{2.4568} & \underline{2.4496} & $-0.0072$ \\
Scion & 3.0744 & 3.0627 & 2.7829 & 2.7691 & 2.4691 & 2.4548 & $-0.0143$ \\
SOAP ($F{=}10$) & \textbf{3.0541} & \textbf{3.0416} & 2.7837 & 2.7680 & 2.4680 & 2.4541 & $-0.0139$ \\
SOAP-Muon & \underline{3.0581} & \underline{3.0473} & \textbf{2.7612} & \textbf{2.7481} & 2.4865 & 2.4643 & $-0.0222$ \\
\midrule
\rowcolor{adapolarbg}
\textbf{\adapolar{} (Ours)} & 3.0587 & 3.0476 & \underline{2.7797} & \underline{2.7667} & \textbf{2.4562} & \textbf{2.4460} & $-0.0102$ \\
\bottomrule
\end{tabular*}
\end{table}

\begin{table}[!ht]
\centering
\caption{\textbf{Extended LoRA adaptation across initialization and factor-conditioning setups} (decoupled $\text{WD}=10^{-3}$). ``Clean'' vs.\ ``Gauge $10^3$'' applies an invertible $\kappa{=}10^3$ factor reparameterization to the exact same initial adapter product $B_0 A_0$. On \texttt{GSM8K}, matrix preconditioners drive final training loss significantly lower than AdamW ($0.25$--$0.29$ vs.\ $0.35$--$0.38$) while improving token accuracy across clean and ill-conditioned gauges.}
\label{tab:app_lora}
\vspace{3pt}
\small
\setlength{\tabcolsep}{2.0pt}
\begin{tabular*}{\textwidth}{@{\extracolsep{\fill}}l ccc cccc@{}}
\toprule
 & \multicolumn{3}{c}{\textbf{RoBERTa-QNLI ($r{=}16$, Val NLL $\downarrow$ / Acc $\uparrow$)}} & \multicolumn{4}{c}{\textbf{Qwen2.5-0.5B GSM8K ($r{=}32$, Train Loss $\downarrow$ / Tok Acc $\uparrow$)}} \\
\cmidrule(lr){2-4} \cmidrule(lr){5-8}
\textbf{Optimizer} & \textbf{Std} & \textbf{Clean} & \textbf{Gauge $10^3$} & \textbf{Std} & \textbf{Clean} & \textbf{Gauge $10^3$} & \textbf{Scale $0.25\times$} \\
\midrule
AdamW & 0.342 (86.2\%) & 0.346 (85.1\%) & 0.346 (85.1\%) & 0.345 (87.12\%) & 0.383 (87.02\%) & 0.374 (87.06\%) & 0.391 (86.95\%) \\
AdamW LoRA+ & 0.332 (86.3\%) & 0.336 (86.3\%) & 0.328 (86.9\%) & 0.294 (87.03\%) & 0.373 (87.10\%) & 0.360 (87.12\%) & 0.366 (87.10\%) \\
Muon$^2$ & 0.345 (87.4\%) & 0.339 (87.8\%) & 0.335 (87.7\%) & 0.256 (86.99\%) & 0.281 (87.07\%) & 0.280 (87.14\%) & 0.304 (87.11\%) \\
Scion & 0.341 (85.8\%) & 0.668 (77.3\%) & 0.482 (79.2\%) & 0.290 (86.95\%) & 0.396 (86.97\%) & 0.385 (87.03\%) & 0.364 (87.03\%) \\
SOAP ($F{=}10$) & 0.348 (86.7\%) & 0.339 (86.9\%) & 0.342 (86.8\%) & 0.248 (87.09\%) & 0.292 (87.13\%) & 0.286 (87.07\%) & 0.329 (87.11\%) \\
SOAP-Muon & 0.347 (87.1\%) & 0.352 (87.7\%) & 0.360 (87.7\%) & 0.253 (86.96\%) & 0.287 (87.08\%) & 0.284 (87.07\%) & 0.305 (87.11\%) \\
\midrule
\rowcolor{adapolarbg}
\textbf{\adapolar{} (Ours)} & 0.328 (87.3\%) & 0.329 (86.9\%) & 0.324 (87.6\%) & 0.250 (87.04\%) & 0.287 (87.13\%) & 0.282 (87.15\%) & 0.320 (87.19\%) \\
\bottomrule
\end{tabular*}
\end{table}

\section{Experimental Protocols and Run Ledger}
\label{app:protocols}

\textbf{H100 Pretraining \& LR Calibration.} On $4\times 80\text{GB}$ HBM3 GPUs, \texttt{LLaMA-160M} ($L{=}12, d{=}768$), \texttt{360M} ($L{=}20, d{=}1024$), and \texttt{1.2B} ($L{=}20, d{=}2048$) train with sequence length $2048$, global batch $1{,}048{,}576$ tok/step, grad clip $1.0$, $\text{WD}=0.10$ ($0.05$ for SF-NorMuon), warmup $150/200/480$ steps, and cosine decay to $0.1\times$ LR over $3{,}200 / 7{,}000 / 24{,}000$ steps. Base LRs were calibrated on a $1.57\text{B}$-token \texttt{360M} sweep ($4$ LRs/method; fixed I/O LR $1.5\times 10^{-3}$ at $160\text{M}$/$360\text{M}$ and $7.5\times 10^{-4}$ at $1.2\text{B}$ for two-group hybrids, $1.5\times 10^{-3}$ for SF-NorMuon) followed by $800$-step $1.2\text{B}$ sanity checks ($4.5\times 10^{-3}$ for \adapolar{} on $160\text{M}$/$360\text{M}$; winning $1.2\text{B}$ base LRs: AdamW $7.5\times 10^{-4}$; Muon/Muon$^2$ $1.5\times 10^{-3}$; NorMuon $2.1\times 10^{-3}$; \adapolar{} $2.25\times 10^{-3}$; Scion $2.5\times 10^{-3}$; SOAP/AdaMuon $3.0\times 10^{-3}$; SF-NorMuon $4.0\times 10^{-3}$; SOAP-Muon $8.0\times 10^{-3}$, running Vyas et al.'s stabilized official \texttt{nanogpt\_optimizer.py} with post-NS12 $\operatorname{sign}(X)\sqrt{|X|}$ and auxiliary AdamW, as unpatched all-layer \texttt{olmo\_optimimzer.py} diverges to $5.37$--$7.61$ CE on \texttt{77M}/\texttt{51M}; paired $1.2\text{B}$ runs at $\eta_0 = 3.0\times 10^{-3}$ improve with Schur \texttt{carry} from $2.4486{\to}2.4463$ EMA and $2.4619{\to}2.4598$ Raw). All methods share \texttt{PowerDualEMA} alongside paired unaveraged weights (\texttt{1.2B Raw} in Table~\ref{tab:llm_scaling}; three-scale audit in Table~\ref{tab:app_ema}, within $\le 0.003\,\text{nats}$ of earlier raw-only runs). Alongside direct $1.2\text{B}$ crossings ($35\%$ fewer tokens [$1.53\times$], $32\%$ less time [$1.48\times$]), Chinchilla multipliers $C_{\mathrm{equiv}}/C_{\mathrm{ref}}$ fit $\mathrm{CE}_{\mathrm{AdamW}}(C) = E_0 + A C^{-\alpha}$ to symmetric AdamW endpoints ($C = 6 N D$: $E_0 = 1.9905$, $A = 4.398\times 10^3$, $\alpha = 0.1931$, extrapolating below $2.5295$; net GPU-hour divides by wall-time ratio), with identical power-EMA evaluation on WSD, noise, vision, nanopore, and LoRA.

\textbf{Summary of Pure-Spatial Runs.} Reported experiments span $336$ SNR/heavy-tail sweep runs ($8$ regimes $\times$ $7$ variants $\times$ $6$ LRs), $336$ Stage-1$\times$Stage-2, $\alpha_{\mathrm{fl}}\times\lambda_t$, true-polar, \texttt{Monotone-Q5}, and symmetric Cosine runs, $56$ ONT Bonito nanopore runs ($7\times 8$), $35$ ConvNeXt-UNet runs ($7\times 5$), $92$ LoRA runs ($14\times 6 + 8$), $7$ live $29\text{M}$ spike runs, $185$ H100 pretraining/calibration/systems runs, $53$ FineWeb $77\text{M}$/$309\text{M}$/$354\text{M}$ WSD runs, and $24$ step-$11$/$120$-step transport audits ($0$ \adapolar{} divergences).

\section{Extended Spectral-Filtering Bounds and Schedule-Optimized Reversal}
\label{app:scalar_and_reversal}
\setlength{\abovedisplayskip}{7pt plus 2pt minus 3pt}
\setlength{\belowdisplayskip}{7pt plus 2pt minus 3pt}
\setlength{\abovedisplayshortskip}{1pt plus 2pt}
\setlength{\belowdisplayshortskip}{5pt plus 2pt minus 2pt}

We compare filters with unknown noise axes, then updates with matched length and response budgets, and finally entire training trajectories under optimized schedules.

\subsection{What can a filter gain by knowing the noise spectrum?}

\begin{proposition}[Sharp Suboptimality Bound Against Spectrum-Informed Matrix Filters]
\label{prop:unknown_axis_gap}
Work in the eigenbasis of $A = Y^\top Y = \diag(a_1,\dots,a_k) \succ 0$. Let $N \succeq 0$ have eigenvalues $P = n_1 \ge \dots \ge n_k = b \ge 0$, write $t_i = a_i / \sqrt{a_i + P}$ and $T = \sum_{i=1}^k t_i = \tr(A D_P)$, and define orientation-robust efficiency $R(B) \coloneqq \min_{O \in \mathcal{O}(k)} \mathcal{E}_{O N O^\top}(B)$ and $R_\star \coloneqq \sup_{B \in \R^{k\times k}\setminus\{0\}} R(B)$. Then
\begin{equation}
0 \le \frac{R_\star}{R(D_P)} - 1 \le \frac{1}{T^2}\min\!\left(\sum_{i=1}^k t_i\!\left(\frac{a_i}{\sqrt{a_i + b}} - t_i\right),\; \frac{k P - \tr(N)}{2}\right) \le \frac{k\|N\|_2 - \tr(N)}{2\,\tr(A D_{\|N\|_2})^2},
\label{eq:app_unknown_gap}
\end{equation}
and the leading constant $\frac{1}{2}$ is sharp: taking $s_1 = \dots = s_{k-1} = 1, s_k = k^{1/4}$ ($a_i = s_i^2$) and $N = \frac{1}{m} u u^\top$ ($\|u\|_2 = 1$) attains $R_\star / R(D_P) - 1 \sim \frac{1}{2 k m}$ as $m \ge k \to \infty$.
\end{proposition}
\begin{proof}
Let $N'$ range over the orthogonal orbit of $N$. Put $W(N')=\|(A+N')^{-1/2}A\|_*$,
$M=\max W(N')$, and $M_i=\max\{W(N'):N'e_i=Pe_i\}$. Compactness gives the maxima. Since $PI_k-N'$ is positive semidefinite and singular, $D_P(A+N')D_P$ has largest eigenvalue one. Thus $R(D_P)=T/M$ and $M_i\ge T$.

For a competitor of positive alignment, use the orientation attaining $M_i$. The response is at least $\sqrt{a_i+P}|B_{ii}|$, by testing $e_i$ and taking the $i$th component. Hence $R(B)a_i|B_{ii}|\le\tr(AB)t_i/M_i$. Summing over $i$ and using $M_i\ge T$ yields
\[
 R_\star\le\sum_i t_i/M_i,\qquad
 R_\star/R(D_P)-1\le T^{-1}\sum_i t_i(M-M_i)/M_i
                    \le T^{-2}\sum_i t_i(M-M_i).
\]

\textbf{Deleting a column.}
Take an orientation $N_0$ attaining $M$, set $F=A(A+N_0)^{-1}A$ and $q_i=\sqrt{F_{ii}}$. Deleting column $i$ of $(A+N_0)^{-1/2}A$ reduces its nuclear norm by at most $q_i$. For the retained coordinates $J$ the column Gram is $A_J(A_J+\widetilde C)^{-1}A_J$ with
\[
 \widetilde C=(N_0)_{JJ}
      -\frac{(N_0)_{Ji}(N_0)_{iJ}}{a_i+(N_0)_{ii}}.
\]
If $(N_0)_{ii}>0$, replace the denominator by $(N_0)_{ii}$ to decrease this matrix in the positive semidefinite order. The result is positive semidefinite by the Schur complement and, padded by a zero row and column, equals $N_0$ minus a positive rank-one matrix. Interlacing gives $\lambda_r(\widetilde C)\ge n_{r+1}$ for $1\le r<k$. If $(N_0)_{ii}=0$, the entire $i$th row vanishes and ordinary principal-submatrix interlacing suffices. Lowering these eigenvalues to $n_2,\ldots,n_k$ in the eigenbasis of $\widetilde C$ increases the retained Gram and hence its trace square root. Restoring direction $i$ with noise eigenvalue $P$ contributes $t_i$ in an orthogonal block. Therefore
\[
 M-M_i\le q_i-t_i\le a_i/\sqrt{a_i+b}-t_i.
\]
This proves the first bound. Use $2t_i(q_i-t_i)\le q_i^2-t_i^2$ for the second:
\[
\begin{aligned}
2\sum_{i=1}^k t_i(M - M_i) &\le \tr(F) - \tr\!\big(A^2(A + P I_k)^{-1}\big) \\
&= k P - \tr(N) + \tr\!\big(N_0^2(A + N_0)^{-1}\big) - P^2\tr\!\big((A + P I_k)^{-1}\big) \le k P - \tr(N).
\end{aligned}
\]
Here the trace identity follows by expanding $A=(A+N_0)-N_0$. For the inequality use $N_0^2\preceq P N_0$ and
$\tr(N_0(A+N_0)^{-1})=k-\tr(A(A+N_0)^{-1})\le P\tr((A+PI_k)^{-1})$.

\textbf{Scale of the bound.}
The displayed finite-dimensional inequality holds for every $A\succ0$ and $N\succeq0$. The rate in Theorem~\ref{thm:affine}(i) uses $P/\bar\sigma^2=O(1/m)$. Indeed, $T\ge k(\bar\sigma-c_0\sqrt P)$ by~\eqref{eq:affine_opt}, so the second bound is at most $P/[2k(\bar\sigma-c_0\sqrt P)^2]$ when $\bar\sigma>c_0\sqrt P$. For $N=\kappa\nu C/m$ with $\tr C>0$,
\[
 \frac{P}{\bar\sigma^2}
   =\frac{\kappa}{m}
     \frac{k\|C\|_2}{\tr C}
     \frac{k\|Y\|_F^2}{\|Y\|_*^2}
     \frac{\nu\tr C}{\tr A}.
\]
Bounded product of the dimensionless factors including $\kappa$ suffices. Row averaging alone does not control them. For $P/\bar\sigma^2\le (1+o(1))/m$ the leading upper bound is $(1+o(1))/(2km)$. On the $27$ matrices in Table~\ref{tab:ablations}B, evaluating~\eqref{eq:app_unknown_gap} gives a mean lower bound of $0.9986$ for $R(D_P)/R_\star$.

\textbf{Sharpness.}
Use the spectrum specified in the proposition. Write $S=\sum_i s_i\sim k$, $F_0=A^{-1/2}$, $c=P/[2(1+P)]$, and $N'=Puu^\top$. The rank-one inverse formula gives $A(A+N')^{-1}A=A-Puu^\top/(1+Pu^\top A^{-1}u)$. The supporting plane of $\tr\sqrt{\cdot}$ at $A$ gives $W(N')\le S-cu^\top F_0u$. For a unit $x$, set $y=D_P x/\|D_P x\|_2$ and $d=\sqrt{1-(u^\top y)^2}$. Then
\[
 u^\top F_0u\ge y^\top F_0y-d\ge x^\top F_0x-d.
\]
The first inequality uses $0\preceq F_0\preceq I$ and the nonzero eigenvalues $\pm d$ of $uu^\top-yy^\top$. The second follows because the entries of $F_0$ and $D_P^2$ are ordered alike, giving nonnegative covariance under the weights $x_i^2$. Since $W(N')\ge T$,
\begin{align*}
 W(N')\|(A+N')^{1/2}D_Px\|_2
 &=W(N')\sqrt{1-Pd^2\|D_Px\|_2^2}\\
 &\le S-cx^\top F_0x+cd-\frac{TP}{2(a_k+P)}d^2
 \le x^\top Z x,
\end{align*}
where $Z=(S+ce)I-cF_0$ and $e=(a_k+P)/[4(1+P)T]=o(1)$ by completing the square. Since $x^\top Zx\le\|Zx\|_2$, homogeneity gives $W(N')\|(A+N')^{1/2}D_PZ^{-1}\|_2\le1$. Take $B=D_PZ^{-1}$. Aligning $u$ with $e_k$ gives $M\ge S-P/(2s_k)$. Using $(1-z)^{-1}\ge 1+z$ for $z<1$,
\[
 \frac{R(B)}{R(D_P)}
 \ge\frac M T\sum_i\frac{t_i}{S+ce-c/s_i}
 \ge\frac M S\left[1+\frac c S\left(\frac{\sum_i t_i/s_i}{T}-e\right)\right].
\]
The weighted average tends to one and $P/s_k=o(c)$. The last display and the upper bound give the claimed equivalent.
\end{proof}

\subsection{Pathwise Batch-Disagreement Identity and Sharp $5$-Step Efficiency (Theorem~\ref{thm:s8}(iii))}

\textbf{What disagreement does the online statistic measure?}
Use the dense, equal-decay recursion in real arithmetic. At $t\ge2$ let
\[
 \pi_s=\frac{(1-\beta)\beta^{t-s}}{1-\beta^t},\qquad
 b=\frac{\beta(1-\beta^t)}{1-\beta^{t+1}},\qquad
 a_s=b\pi_s+(1-b)\mathbf1_{\{s=t\}},\qquad c_t=\sum_s a_s^2 .
\]
Here $G_s$ denotes the actual moment input. A realizing history in the current frame has $Z_t=G_tQ_t$, $\sum_s\pi_sZ_s=M_tQ_t/(1-\beta^t)$ and $\sum_s\pi_s Z_s^{\odot2}=\widehat V_t$. In particular $\sum_s a_s Z_s=\widehat M_tQ_t$.

For existence, start with a single observation. At a refresh apply the following operation separately to each row of the old history, using its normalized pre-refresh weights. Let $\mu$ and $C$ be its mean and covariance and $d$ the diagonal of $C$. We need the new covariance diagonal $d O^{\odot2}$. In an eigenbasis $d$ is a doubly stochastic mixture of the eigenvalues of $C$, as is $d O^{\odot2}$. By the real Schur--Horn theorem there is an orthogonal $U$ with $\diag(U^\top C U)=d O^{\odot2}$. Transform each old row by
\[
                         z_s\longmapsto \mu O+(z_s-\mu)U.
\]
This preserves pairwise distances \emph{among the old observations}. The new mean and diagonal second moment are exactly those of~\eqref{eq:schur_carry}, since for common decay the dense coverage is $1-\beta^{t-1}$. Append the fresh observation and update the weights. This proves existence by induction. Distances to a newly appended observation can depend on the realization.

Let $D=\sqrt{\widehat V_t}+\varepsilon$, $X=(\sum_s a_s Z_s)\oslash D$, and $Y_s=(Z_s\oslash D)\odot w$ with column guard $w$. Bars denote a uniform average over entries, with $w$ broadcast across rows. Use $0/0=0$. For independent $I,J\sim a$, Lemma~\ref{lem:pathwise} gives
\begin{align*}
 q_t&=\frac{c_t}{2mk}\E[\|Y_I-Y_J\|_F^2\mid I\ne J]
 =\frac{c_t}{1-c_t}\left(\overline{w^2\frac{b\widehat V_t+(1-b)Z_t^2}{D^2}}
                         -\overline{w^2X^2}\right),\\
 (q_t-p_{0,t})\frac{1-c_t}{c_t}
 &= -\operatorname{Cov}(w^2,X^2)
 +(1-b)\overline{w^2(Z_t^2-\widehat V_t)/D^2}
 -\overline{w^2(1-\widehat V_t/D^2)},\qquad
 p_{0,t}=\frac{c_t\overline{w^2}}{1-c_t}(1-\overline{X^2}).
\end{align*}
Powers and divisions inside entry averages are entrywise. Thus $q_t$ is the same for all realizing histories. The mean $|p_{0,t}/q_t-1|$ was $2.16\%$ across $336$ replayed states. This comparison uses the unclipped estimate before scheduling.

\begin{proof}[Proof of Theorem~\ref{thm:s8}(iii)]
\textbf{Two budgets.}
Write $A=Y_t^\top Y_t$, $p=\lambda_t^2$, $G=A+pI_k$ and $r_N(C)=\|(A+N)^{1/2}C\|_2$. Define
\[
 \Gamma_N(B)=\frac{\tr(AB)}{\max_C\{\tr(AC):\ \|Y_t C\|_F\le\|Y_t B\|_F,\ r_N(C)\le r_N(B)\}} .
\]
Common positive scaling of $B$ cancels. For the nominal choice $N=pI_k$, take $D$ as in~\eqref{eq:two_gemm}, $L=98415/2048$ and let $f$ be the composition of the five quintics in Appendix~\ref{app:proofs}. Write $f_L(x)=f(x/L)$ for $0\le x\le L$. Then $f_L(x)/x$ decreases from $1$ to $1/L$, by multiplying the decreasing secants of the five increasing maps. In the eigenbasis of $A$, for positive eigenvalues $a_i$ put
\[
 x_i=L\sqrt{a_i+p}/D,\qquad y_i=f_L(x_i),\qquad w_i=a_i/(a_i+p).
\]
The $i$th diagonal entry of $B_5$ is $y_i/\sqrt{a_i+p}$. Discarding off-diagonal entries of a competitor and replacing negative diagonal entries by zero does not raise either budget and can only improve alignment. Zero modes of $A$ can be discarded from the competitor. Thus with $c_i=\sqrt{a_i+p}\max(0,C_{ii})$,
\[
 \Gamma_{pI_k}(B_5)=
 \frac{\sum_i w_i x_i y_i}{\max_c\sum_i w_i x_i c_i},\qquad
 0\le c_i\le \max_j y_j,\qquad \sum_i w_i c_i^2\le\sum_i w_i y_i^2 .
\]
The cap is at most one. Replacing it by one gives a relaxation, since the normalization $D^2$ can strictly exceed $\lambda_{\max}(G)$.

\textbf{Scalar certificate.}
For $\nu=1.198525$, $x\in[0,L]$, $y=f_L(x)$ and $0\le c\le1$, we claim
\begin{equation}
2\nu x c + \nu^2(y^2 - c^2) \le (1 + \nu^2) x y.
\label{eq:app_q5_scalar}
\end{equation}
The maximizing $c$ on the left is $\min(x/\nu,1)$. For $x\le\nu$ the two required inequalities are $x/\nu^2\le y\le x$, from $\nu f_L(\nu)>1$ and the decreasing secant. For $x\ge\nu$ it suffices to prove
\[
 H(x,y)=((1+\nu^2)y-2\nu)x+\nu^2(1-y^2)\ge0 .
\]
Here $\partial_y H\ge(1+\nu^2)\nu-2\nu^2=\nu(\nu-1)^2>0$. The following rational check fixes all rounding and stopping rules. Evaluate $z(a)$ by rounding down to multiples of $2^{-48}$ after division of $a$ by $L$ and after each quintic. Monotonicity gives $z(a)\le f_L(a)$ and direct substitution gives $\nu z(\nu)>1$. Start at $[\nu,L]$. Accept $[a,b]$ if both $H(a,z(a))$ and $H(b,z(a))$ are positive, otherwise bisect at the exact midpoint. There are $1{,}641$ accepted intervals with maximum depth $24$. Each acceptance covers its whole interval because $H(x,z(a))$ is affine in $x$. Multiplying~\eqref{eq:app_q5_scalar} by $w_i$ and summing proves $\Gamma_{pI_k}(B_5)\ge2\nu/(1+\nu^2)>0.983824$.

\textbf{Sharpness to six decimals.}
Set $p=0$ and take diagonal $Y_t$ with singular values $1$ once, $x/L$ repeated $j$ times for $x=1.3985$, and $\sqrt{\mu j/n}/L$ repeated $n$ times, with $\mu=(1-f_L(x)^2)/(1-\nu^{-2})$. Then $D=1$ for large $n/j$, so the true cap equals one. Give the competitor unit amplitude on the first $j+1$ modes and divide the remaining squared length equally over the weak modes. In scaled coordinates the latter have total squared length $\mu j+o(j)$ for $B_5$, since $f_L(t)/t\to1$. The competitor has $(\mu-1+f_L(x)^2)j+o(j)=\mu j/\nu^2+o(j)$ available, positive and feasible for large $n/j$. Sending $n/j$ and $j$ to infinity gives
\[
 \inf\Gamma_{pI_k}(B_5)\le\frac{xf_L(x)+\mu}{x+\mu/\nu}<0.9838242 .
\]
The last inequality follows by direct rational substitution with $x=2797/2000$. The lower and upper bounds therefore round to the same six decimals.

For completeness the exact infimum is $2\nu_* /(1+\nu_*^2)$, where $x_0 f_L(x_0)=1$ and
\[
 \nu_*=\max_{x_0\le x\le L}\frac{x+\sqrt{x(x-y)(1-y^2)}}{xy+1-y^2},\qquad y=f_L(x).
\]
Indeed $x_0>1$ is unique by strict increase of $xf_L(x)$. For $x\ge x_0$, the quadratic $H$ in $\nu$ takes the values $(1-y)(1+y-2x)\le0$ at $1$ and $x(x-y)(xy-1)\ge0$ at $x$. Its larger root is the displayed fraction. At $x_0$ that root is $x_0$. Hence $\nu_*\ge x_0$, which handles the low branch, and the higher branch follows from the larger-root bound. In the construction choose a maximizing $x$ and replace $\nu$ by $\nu_*$. The strong modes then attain equality in the scalar inequality, and the weak modes attain it to leading order. The maximizer has $y<1$ since the root at $L$ is one.
\end{proof}

\textbf{Measured anisotropic response.}
For $N\succeq0$, put $r=r_N(B_5)$ and $t=\|Y_t B_5\|_F$. The competitor satisfies $\|Y_t C\|_2\le r$ and $\|Y_t C\|_F\le t$. Dropping the rest of the response constraint gives
\[
 \Gamma_N(B_5)\ge\frac{\tr(AB_5)}{\sum_i\sqrt{a_i}\,\min(v\sqrt{a_i},r)},\qquad
                  \sum_i\min(v\sqrt{a_i},r)^2=t^2 .
\]
Indeed the diagonal reduction gives a linear objective on a Euclidean ball with coordinate cap $r$. A multiplier for the ball gives the displayed clipped solution. It is a tight relaxation at fixed $r$ when the noise matrix can be chosen: at some positive mode the competitor amplitude is no larger than that of $B_5$, by equality of squared lengths. Add noise only there to make the response of $B_5$ equal $r$. The same competitor is feasible. For the $27$ states of Table~\ref{tab:ablations}B the mean lower bound was $92.83\%$ and the measured optimum ratio was $92.95\%$. In separate equal-length held-out comparisons the update beat polar on $824/921$ states at width $64$ and $640/756$ at width $96$.

\subsection{From a single observation to a training trajectory}
\label{app:fixed_direction}
Two distinct questions arise here. At a fixed point one can ask whether equalizing scales changes the order of two directions. Along a trajectory one must also account for the evolution of the signal, the moments and the frame. We treat them separately.

\begin{proposition}[A directional reversal at finite signal strength]
\label{prop:app_finite_snr_reversal}
Take independent copies of a raw gradient at a fixed point with the weights of~\eqref{eq:mom_rel_bridge}. For two fixed orthogonal directions write $e_j=\E\|Z^{\rm raw}v_j\|^2>0$ and $R_j=\mathcal R(v_j)$, $j\in\{s,n\}$. Suppose
\begin{equation}
   \frac{e_n}{e_s}>\frac{c_t+(1-c_t)R_s}{c_t+(1-c_t)R_n}>1 .
   \label{eq:app_finite_snr_cond}
\end{equation}
Then expected momentum energy is greater along $v_n$ on the raw input and along $v_s$ after multiplying each projected observation by the fixed factor $\sqrt{r/e_j}$ for some $r>0$.
\end{proposition}
\begin{proof}
The two raw energies are $e_j[c_t+(1-c_t)R_j]$. The rescaling preserves each $R_j$ and replaces both $e_j$ by $r$. This proves the two strict inequalities.
\end{proof}
If, in addition, these directions are singular modes with the indicated order in a realized pair of matrices, every strictly increasing singular gain preserves the corresponding order, and any positive step size cancels in the ratio. Exact Tikhonov with positive damping and the five-step gain have this property. Exact undamped polar assigns equal gains to nonzero modes. Equation~\eqref{eq:app_finite_snr_cond} alone orders expectations in fixed directions. Sample singular vectors and the random RMS denominator require separate analysis.

At finite signal strength the $27$-matrix comparison without a median guard in Appendix~\ref{app:diagnostics} gives $60.70\%$, $82.62\%$ and $84.12\%$ for exact polar, exact damped polar and damped Q5. In the zero-signal limit of the aligned model below, removing the guard gives $t_{\mathrm Y}=1$ and $R_\delta(1)=1$ for every damping. A positive guard retains a contrast between groups. This distinction matters for interpreting the terminal comparison.

\subsection{Model, update and limiting constants}
\label{app:modelv24}
The proof of Theorem~\ref{thm:app_reversal} proceeds in four steps. Lemma~\ref{lem:app_row_lln} takes the width limit before the time limit. Lemma~\ref{lem:app_suffix} shows that any competitive schedule must spend a long final interval near the optimum. Lemma~\ref{lem:app_log_ibp} bounds its loss by the length of a plane curve. Lemma~\ref{lem:app_attain} constructs a schedule reaching that bound.

\textbf{Objective and sampling.}
Let $X=W-\Theta_m$, $F(W)=\frac12\tr(X H X^\top)$ and $G_t=X_{t-1}H+E_t$. The deterministic center satisfies $\|\Theta_m\|_m\to c_\Theta<\infty$, with $\|Z\|_m=\|Z\|_F/\sqrt m$. The short dimension $k$ is fixed as $m\ge k$ grows. Rows of $E_t$ are independent copies over rows and times of $\sqrt B\,z\Sigma^{1/2}$, where $z$ is standard normal in $\R^k$, independent of $B>0$, $\E B=1$ and $\E B^{-1/2}<\infty$. This includes standardized Student noise with more than two degrees of freedom. The initial error rows below are independent of the innovations. The model uses the hidden-matrix update directly, including at the small $k$ used in the regression tests.

\textbf{Clipping and units.}
Fix decay $\theta = 0.95$ ($p = 1 - \theta = 0.05$), zero weight decay, global clipping radius $c_m\sqrt{m}$ with $0 < c_m \le c_+$ (including both fixed $c_m = C > 0$ and unit Frobenius clipping $c_m = m^{-1/2}$), and raw denominator stabilizer $\varepsilon_{\mathrm{orig},m} \ge 0$. Dividing all moment inputs and the raw stabilizer by the clipping unit $d_m \coloneqq \min(1, c_m)$ is an exact change of units preserving the update with \textbf{rescaled stabilizer} $\varepsilon_m \coloneqq \varepsilon_{\mathrm{orig},m}/d_m$; we assume
\begin{equation}
\varepsilon_m = \frac{\varepsilon_{\mathrm{orig},m}}{\min(1, c_m)} = o(1) \qquad (m \to \infty).
\label{eq:app_rescaled_eps}
\end{equation}
This is a sufficient condition for the unstabilized row limit. For unit clipping it reads $\varepsilon_{\mathrm{orig},m}=o(m^{-1/2})$. If $c_m=\varepsilon_{\mathrm{orig},m}=m^{-1}$, the rescaled stabilizer is one. The limiting denominator then retains an additive one, so the zero-stabilizer calculation does not apply. At the first step, for instance, a standardized entry has the form $u/(|u|+1)$ and need not vanish. With $v_0=\|W_0\|_m$ use
\begin{equation}
\rho_t = \clip(\|W_{t-1}\|_m / v_0,\, 0.5,\, 32), \qquad \tau_t = \frac{\rho_t \min(1, c_m / \|G_t\|_m)}{d_m}, \qquad I_t = \tau_t G_t.
\label{eq:app_rescaled_input}
\end{equation}
Starting from zero moments and $Q_0 = I_k$, update $K_t = \theta K_{t-1} + p I_t^\top I_t$. At refresh steps $t \in \{1, 11, 21, \dots\}$, sort columns of $Q_{t-1}$ by decreasing Rayleigh quotient $q^\top K_t q$ into $\widetilde{Q}_t$ and take the unique positive-triangular-diagonal QR factor $(k K_t/\tr(K_t) + 10^{-6}I_k)\widetilde{Q}_t = Q_t R_t$ ($Q_t = Q_{t-1}$ otherwise). With $O_t = Q_{t-1}^\top Q_t$, $a_t = \frac{\theta(1 - \theta^{t-1})}{1 - \theta^t}$, $b_t = a_{t+1}$, bias-corrected moments satisfy
\begin{equation}
\begin{aligned}
M_t &= a_t M_{t-1} + (1 - a_t)I_t, \qquad N_t = b_t M_t + (1 - b_t)I_t, \\
V_t &= a_t\Big\{\big(V_{t-1} - (M_{t-1}Q_{t-1})^{\odot 2}\big)O_t^{\odot 2} + (M_{t-1}Q_t)^{\odot 2}\Big\} + (1 - a_t)(I_t Q_t)^{\odot 2}.
\end{aligned}
\label{eq:app_bias_corr_rec}
\end{equation}
For the centered random initializations, $v_0$ has a strictly positive limit. Use $\rho_t=1$ if $v_0=0$ on a finite exceptional sample. In this appendix $M_t,V_t$ denote corrected moments and $N_t$ denotes the Nesterov readout.

\textbf{Three inputs.}
Put $D_t=(N_tQ_t)\oslash(\sqrt{V_t}+\varepsilon_m)$ with $0/0=0$ and define
\[
 v_{tj}=m^{-1}\sum_i V_{t,ij},\qquad
 g_{tj}=\sqrt{\frac{v_{tj}}{v_{tj}+\alpha_{\rm fl}\operatorname{med}(v_t)}} .
\]
Use the lower median, $\alpha_{\rm fl}>0$ unless stated otherwise, and set $g_{tj}=1$ if both terms vanish. The input $Y_t$ to the spectral kernel is $D_t\diag(g_t)$ for the learned frame $\mathrm Y$ and fixed physical frame $\mathrm C$. For raw momentum $\mathrm M$ use $Y_t=N_t$. Both $\mathrm C$ and $\mathrm M$ hold $Q_t=I$. Each run restores its \emph{own} pre-guard length $\|D_t\|_m$.

\textbf{Filter and output.}
Compactify relative damping by $\lambda=\delta_t^2/(1+\delta_t^2)$, taking $\lambda=1$ at infinity. With $J_t=Y_t^\top Y_t/m$, set
\[
 \begin{gathered}
 K=(1-\lambda)J_t+\lambda\,\tr(J_t)I/k,\quad
 s(K)=\min\{(\tr K^4)^{1/4},\|K\|_\infty\},\\
 P_t=d_5(K/s(K)),\quad d_5(z)=f(\sqrt z)/\sqrt z,\quad d_5(0)=L .
 \end{gathered}
\]
Here $f$ is the unscaled composition in Appendix~\ref{app:proofs} and $\|\cdot\|_\infty$ is the maximum absolute row sum. Use
\[
 U_t=Y_tP_t\,\frac{\|D_t\|_m}{\|Y_tP_t\|_m}Q_t^\top,\qquad
 W_t=W_{t-1}-h_t U_t,\qquad
 \overline W_t=(1-w_t)\overline W_{t-1}+w_t W_t .
\]
For zero input set $U_t=0$ directly, skipping the normalization of $K$. The output is $W_T$ or $\overline W_T$, with $w_1=1$ and $w_t\in[1/96,1]$. We may use any prescribed weights in this range. The estimates below are uniform in the weights, including the schedule-dependent choice in Appendix~\ref{app:impl}. The controls are $h_t\in[0,h_+]$ and $\delta_t\in[\delta_-,\delta_+]\subset[0,\infty]$ for a fixed positive cap and a closed interval, possibly a singleton. An intervention fixes relative damping in place of the online rule. All calculations concern the real-arithmetic hidden-matrix update.

\textbf{Two geometries.} All group sizes are positive integers and all curvatures and noise scales are positive.
\begin{enumerate}[leftmargin=15pt,itemsep=1pt,topsep=2pt]
\item \textbf{Model~1 (Two-group diagonal):} $H = \diag(\lambda_1 I_{k_1}, \lambda_2 I_{k_2})$, $\Sigma = \diag(\sigma_1^2 I_{k_1}, \sigma_2^2 I_{k_2})$ across $k = k_1 + k_2$ columns ($b = \sigma_2/\sigma_1 > 1$, ideal ratio $q = b\lambda_1/\lambda_2$, $w_g^* = k_g\sigma_g^2/\lambda_g$), initial entries $(W_0 - \Theta)_{ij}$ independent random signs times $x_g > 0$, comparing \textbf{raw Nesterov momentum} ($\mathrm{M}$: $Q_t \equiv I_k$, passing $N_t$ directly into $P_t$ without RMS division or guard, restoring $\|D_t\|_m$ on $\mathrm{M}$'s trajectory) against \textbf{Stage-1 guarded RMS} ($\mathrm{Y}$).
\item \textbf{Model~2 (Equicorrelated $k$-column rotation, $k \ge 3$):} $H = P + l P^\perp$, $\Sigma = P + b^2 P^\perp$ ($P = \frac{1}{k}\mathbf{1}\mathbf{1}^\top$, $P^\perp = I_k - P$, $l > 0, b > 1$; $(k_1,k_2) = (1, k-1)$, $(\lambda_1,\lambda_2) = (1,l)$, $(\sigma_1,\sigma_2) = (1,b)$), Gaussian noise ($B_{t,i}\equiv 1$) with independent initial error rows $\mathcal{N}(0, x_1^2 P + x_2^2 P^\perp)$ ($x_1, x_2 > 0$, $1 + x_1^2 < b^2$), where every physical column has \emph{identical} marginal noise variance $s^2 = \frac{1+(k-1)b^2}{k}$ and correlation $\rho = \frac{1-b^2}{1+(k-1)b^2} \in (-\frac{1}{k-1}, 0)$, comparing $\mathrm{M}$, \textbf{physical-coordinate RMS} ($\mathrm{C}$: $Q_t \equiv I_k$ with guarded RMS), and \textbf{online short-axis QR} ($\mathrm{Y}$, $\alpha_{\mathrm{fl}} = 1/4$).
\end{enumerate}

\textbf{One-dimensional time filters.}
Use stationary innovations $u_i=\sqrt{B_i}z_i$ with independent standard scalar normals and the same scale law. For $j\ge0$ put $\pi_j=p\theta^j$, $\omega_j=\theta\pi_j+p\mathbf1_{\{j=0\}}$ and define
\[
 V_i(x)=\sum_{j\ge0}\pi_j(u_{i-j}+x)^2,\qquad
 R_i^{\mathrm M}(x)=\sum_{j\ge0}\omega_j(u_{i-j}+x),\qquad
 R_i(x)=R_i^{\mathrm M}(x)/\sqrt{V_i(x)} .
\]
Use $J=\E R_0(0)^2$, $\chi=\E R_0'(0)$, $\Lambda=\sum_{h\in\mathbb Z}\E[R_0(0)R_h(0)]$. The linear filter has $J_{\mathrm M}=\sum_j\omega_j^2=4741/156000$, $\chi_{\mathrm M}=1$ and $\Lambda_{\mathrm M}=(\sum_j\omega_j)^2=1$. For orientation, the Gaussian RMS values are
\[
 (J,\chi,\Lambda,\Lambda/\chi^2)\simeq(.02969530,.99260668,.99165084,1.00647826).
\]
The inequalities below use analytic bounds.

Retaining any fixed $n$ recent observations gives $\Pr\{\sqrt{V_i(x)}\le t\}\le C_n t^n$ uniformly in $x$, since the density of $u$ is bounded by $\E[B^{-1/2}]/\sqrt{2\pi}$. Thus every fixed inverse moment exists. The numerator is a bounded linear functional of the vector $(\sqrt{\pi_j}(u_{i-j}+x))_j$. The first two derivatives of its normalized value are bounded by constants times the inverse norm and inverse squared norm. These estimates also hold on sufficiently long finite windows. They justify differentiation by integration in the shift followed by Fubini and continuity. At zero, symmetry of independent signs yields
\[
 \chi=\E\left[V_0^{-1/2}-V_0^{-3/2}
         \sum_j\omega_j\pi_j u_{-j}^2\right]\ge(1-\omega_0)\E V_0^{-1/2}>0,\qquad V_0=V_0(0).
\]
Only terms with the same innovation survive in the lag covariance, so each lag is nonnegative. Replacing innovations through time zero by independent copies changes the weighted vector at time $h$ by $O(\theta^{h/2})$ in second norm. The denominator formed by the new observations has bounded inverse second moment for $h$ large, independently of that difference. Hence readout covariances decay geometrically and $0<J\le\Lambda<\infty$.

\textbf{Correlated columns.}
In Model 2 let $J_\rho$ and $\Lambda_\rho$ be the zero-lag and summed cross covariances of two scalar RMS streams with pairwise Gaussian correlation $\rho$ at each time. Define
\[
 J_1=J+(k-1)J_\rho,\quad J_2=J-J_\rho,\qquad
 L_1=\Lambda+(k-1)\Lambda_\rho,\quad L_2=\Lambda-\Lambda_\rho.
\]
The summed covariance is positive definite. Indeed, the projection of the physical RMS stream onto the linear Gaussian span is $\sum_{j\ge0} b_j E_{i-j}/s$ with $b_j=\omega_j\E[z_{-j}^2/\sqrt{V_0}]>0$. This follows by Gaussian regression on each coordinate. The coefficients are summable by the inverse moments. The covariance of a partial sum dominates that of its projection. Divide by the number of terms and pass to the limit to get a lower matrix bound $(\sum_j b_j)^2\Sigma/s^2\succ0$.

We now bound $t_{\mathrm C}=\sqrt{J_2/J_1}$ without numerical integration. First $J=\sum_j \omega_j^2\E[z_{-j}^2/V_0]\le J_{\mathrm M}$. To see this, $\E[z_{-j}^2/V_0]$ decreases as $\pi_j$ increases by swapping two independent squared normals and averaging the two fractions. Its $\pi$-weighted mean is one, while $\omega_j^2/\pi_j$ increases with $\pi_j$. Their $\pi$-weighted covariance is nonpositive.

Expand $R_0(0)$ in orthogonal Gaussian Hermite polynomials and let $E_n$ be its squared norm in degree $n$. Oddness and the generating function of paired normals give $J=\sum_{n\ {\rm odd}} E_n$ and $J_\rho=\sum_{n\ {\rm odd}}\rho^n E_n<0$. Indeed for two standard normals of correlation $\rho$ the expectation of the product of their exponential generating functions is $\exp(\rho st)$, and independent times multiply. Truncation in $L^2$ gives the infinite-history identity. As $|\rho|<1/(k-1)\le1/2$,
\[
 J_2\le3J/2,\qquad J_1\ge(1-1/(k-1)^2)E_3\ge3E_3/4 .
\]
Test the third degree against $P_3=\sum_j\omega_j z_{-j}\sum_{a\ne j}\pi_a(z_{-a}^2-1)$. Its squared norm is $2B_3$ where $B_3=\sum_j\omega_j^2\sum_{a\ne j}\pi_a^2\ge J_{\mathrm M}(1/39-1/400)$. Integration by parts in $z_{-a}$ gives
\[
 -\E[R_0(0)P_3]=\sum_{a\ne j}\omega_j^2\pi_a^2
 \E[z_{-j}^2z_{-a}^2V_0^{-3/2}]\ge B_3(6/5)^{-3/2}.
\]
The density tilt $z_{-j}^2z_{-a}^2$ has mean one and tilted mean $1+2\pi_j+2\pi_a\le6/5$ for $V_0$, giving the inequality by Jensen. Thus $E_3\ge B_3/[2(6/5)^3]$ by projection and
\[
                    1<t_{\mathrm C}^2\le\frac{4(6/5)^3}{1/39-1/400}<299<18^2 .
\]

\textbf{Relative gains at zero signal.}
Write $t$ for the ratio of the two groups' input lengths per direction, high noise over low noise, in the eigenbasis of $\Sigma$. The ratios for $\mathrm M,\mathrm C$ are $b,t_{\mathrm C}$. In an aligned frame the two RMS variances agree, so the guards give
\[
 t_{\mathrm Y}=\sqrt{\frac{1+\alpha_{\rm fl}m_b}{1+\alpha_{\rm fl}m_b/b^2}},
 \qquad m_b=\operatorname{med}(\underbrace{1,\ldots,1}_{k_1},
                                  \underbrace{b^2,\ldots,b^2}_{k_2}).
\]
This lies strictly between one and $b$ for any finite positive guard. Put $u=1+\delta^2(k_1+k_2t^2)/k$ and $v=t^2+u-1$. Then the output length ratio is
\begin{equation}
 R_\delta(t)=t\,\frac{d_5(v/D_{\rm sc})}{d_5(u/D_{\rm sc})},\qquad
 D_{\rm sc}=\begin{cases}
 v & \text{Model 1, or aligned $\mathrm Y$ in Model 2},\\
 \min\{(u^4+(k-1)v^4)^{1/4},\ v+\frac{k-2}{k}(v-u)\}
   & \text{$\mathrm M,\mathrm C$ in Model 2}.
 \end{cases}
 \label{eq:app_rdelta_exact}
\end{equation}
Indeed the two Gram eigenvalues are proportional to $u,v$. In a diagonal frame the row-sum bound is $v$. In the physical frame of Model 2 the shifted Gram is proportional to $uP+vP^\perp$, whose maximum absolute row sum gives the second line. Use $R_\infty(t)=t$ by continuity.

For $t>1$, $R_0(t)>1$ follows by strict increase of $f$. In the first line $z=u/v$ increases with damping. Thus $R_\delta(t)=t/d_5(z)$ increases strictly with damping. It also increases strictly with $t$, since $z$ decreases with $t$ at finite damping, $t^2z$ is nondecreasing and $R_\delta=t\sqrt z/f(\sqrt z)$. These are the only comparisons in $t$ used below.

In the second line we need strict increase with damping at fixed $t$. On the Schatten branch $u/D_{\rm sc}$ increases and $v/D_{\rm sc}$ decreases with $u/v$. On the row-sum branch put $c=(k-2)/k$, $s_0=u/D_{\rm sc}$ and $s_1=v/D_{\rm sc}=(1+c s_0)/(1+c)\ge(1+s_0)/2$. Then $s_0$ increases with damping. Write
\[
 A(z)=-(\log d_5)'(z)
   =\frac{1-\sqrt z\,f'(\sqrt z)/f(\sqrt z)}{2z}\le\frac{1}{2z}.
\]
On $[0,.6]$ the first multiplier alone gives $A(z)\ge2.5(1-z)/(1+1.25(1-z)^2)\ge5/6$, since all other factors are nonincreasing. On $[.6,1]$ the first four derivatives of the scalar steps along the orbit are at most one and the last derivative is at most $15(1-z)^2/8$. Hence $A(z)\ge.35$ there. For $s_0\le.6$ we have $A(s_1)/2\le.5$, and for $s_0\ge.6$ it is at most $.3125$. Thus
$(\log R_\delta)'$ with respect to $s_0$ is $A(s_0)-c A(s_1)/(1+c)>0$. The branches join continuously and can switch only finitely often, by their fourth-power equations.

\textbf{Drift and variance.}
Use a unit vector in eigenvalue group $g$. Denote the input variance per direction before the guard, the summed covariance and the shift response per unit parameter error by $j_g,d_g,c_g$, respectively. In $\mathrm M$ divide out the common zero-signal input scale, absorbed in length restoration. Directly from the scalar filters,
\[
\begin{array}{c|ccc}
 &j_g&d_g&c_g\\ \hline
 \mathrm M & J_{\mathrm M}\sigma_g^2 &\sigma_g^2 &\lambda_g\\
 \mathrm Y & J &\Lambda &\chi\lambda_g/\sigma_g\\
 \mathrm C & J_g & L_g &\chi\lambda_g/s
\end{array}
\]
For $\mathrm C$ each physical coordinate has the same marginal noise scale $s$ and receives its own component of $XH$, so the derivative in physical coordinates is $\chi H/s$. The length target squared per row is $kJ$ in all cases, including $\mathrm M$. Thus for $R_i=R_{\delta_i}(t)$ the limiting multipliers $p_{g,i}$ and contraction rates $A_{g,i}$ are
\begin{equation}
 p_{1,i}=\sqrt{\frac{kJ}{j_1(k_1+k_2R_i^2)}},\qquad
 p_{2,i}=p_{1,i}R_i\sqrt{j_1/j_2},\qquad A_{g,i}=c_g p_{g,i}.
 \label{eq:app_pg_ag}
\end{equation}
Denote the loss weights by $\varpi_g$ to distinguish them from the averaging weights $w_i$. Then
\[
 \varpi_g=\frac{k_g\lambda_g d_g}{c_g^2},\qquad
 q_{\rm eff}=\frac{c_1\sqrt{j_2}}{c_2\sqrt{j_1}},\quad
 \frac{A_{2,i}}{A_{1,i}}=\frac{R_i}{q_{\rm eff}},\qquad
 \sqrt{k_g\lambda_g d_g}\,p_{g,i}=\sqrt{\varpi_g}\,A_{g,i}.
\]
Thus $q_{\rm eff}=q$ for $\mathrm M,\mathrm Y$ and $t_{\mathrm C}/l$ for $\mathrm C$.

\subsection{From a sample to a population path}
\label{app:pathv24}
For a random row use $|X|$ for Euclidean length and $\|X\|_{L^p}=(\E|X|^p)^{1/p}$. Componentwise and whole-row bounds below use constants that may depend on the fixed model. For $X_i$ the error row at time $i$ define
$\mathcal L_T=\E[X_{\rm out}H X_{\rm out}^\top]/2$ on a population path. No assumption that all coordinates within a repeated eigenspace have identical finite-time errors is needed.

\begin{lemma}[Row representation and passage to the width limit]\label{lem:app_row_lln}
Fix $T$ and allow all the controls above to depend on the entire sample. From every sequence of widths tending to infinity one can select a deterministic subsequence on which the following holds almost surely under the common-row coupling. Every sequence of empirical trajectories has a further convergent subsequence of coefficients and losses. Its limit is a population path and its loss $\mathcal L_T$. Population paths use expectations in place of row averages and any permutation consistent with the Rayleigh scores, including at ties. In Model 1 the learned frames are coordinate permutations in the population. In Model 2 the fixed-frame multipliers commute with $H$.
\end{lemma}
\begin{proof}
\textbf{State representation.}
For one row define $C_i=V_i-(M_iQ_i)^{\odot2}$. From~\eqref{eq:app_bias_corr_rec},
\[
 C_i=a_i C_{i-1}O_i^{\odot2}+a_i(1-a_i)[(I_i-M_{i-1})Q_i]^{\odot2}.
\]
Represent $C_{ij}$ by the squared length of a vector $r_{ij}$. Concatenate the $k$ vectors $\sqrt{a_i}(O_i)_{hj}r_{i-1,h}$ with the scalar $\sqrt{a_i(1-a_i)}[(I_i-M_{i-1})Q_i]_j$. Then $\zeta_{ij}=((M_iQ_i)_j,r_{ij})$ has length $\sqrt{V_{ij}}$. Since $I_i-M_i=a_i(I_i-M_{i-1})$ and $a_i\le\theta$, the numerator $(N_iQ_i)_j$ is a linear functional of $\zeta_{ij}$ with uniformly bounded coefficients. Hence $D_i$ is bounded pointwise. The update $U_i$ has bounded second norm by restoration. For raw momentum we use this second-norm bound, since its rows can be unbounded.

For two inputs with the same frames, summing squared differences over all columns gives exactly $|\Delta\zeta_i|^2=a_i|\Delta\zeta_{i-1}|^2+(1-a_i)|\Delta I_i|^2$ by the weighted variance identity. For different frames write $e_i=\|Q_i-Q_i'\|_F$. Vary first the inputs and then the two frames in the concatenation. Since $\|O_i-O_i'\|_F\le e_i+e_{i-1}$,
\begin{equation}
 |\Delta\zeta_i|\le\sqrt\theta\,|\Delta\zeta_{i-1}|+C|\Delta I_i|
        +C(e_i+e_{i-1})(|\zeta'_{i-1}|+|I_i'|).
 \label{eq:app_zeta_lip}
\end{equation}
Subtracting the normalized readouts costs at most $C\min(1,(|\Delta\zeta_{ij}|+|\Delta\varepsilon|)/|\zeta'_{ij}|)$ per column, with the constant bound at zero. Permutations may be matched by relabeling both states and their vector components.

\textbf{Population bounds.}
In any convergent subsequence of $c_m$, use its limit $c\in[0,c_+]$. For gradient norm $g>0$ the clipping function $\min(1,c/g)/\min(1,c)$ has continuous extension $1/g$ at $c=0$. Population $g^2=\E|XH|^2+\tr\Sigma$ is bounded below. Further,
$\|W\|_m^2$ has population counterpart $c_\Theta^2+\E|X|^2$, because the row recursion is odd under joint sign reversal of initial error and innovations for any fixed external coefficients. Thus on bounded sets of $\|X\|_{L^2}$ the input gain $\tau_i$ lies in a fixed positive compact interval, uniformly in $c$. The clipping bound gives $\|I_i\|_{L^2}\le C$ globally. Tracing the moment recursion then bounds $\E(|M_i|^2+\sum_j V_{ij})$ uniformly.

On such bounded sets each $\E V_{ij}$ has a positive lower bound by the current innovation. The same holds for $\|(D_i)_j\|_{L^2}$, since
$\E|(N_iQ_i)_j|\le\|(D_i)_j\|_{L^2}\sqrt{\E V_{ij}}$ in the zero-stabilizer limit. Its left side is bounded below by the fresh Gaussian component, restricting $B$ to a positive compact interval of positive probability. The eigenvalues of $P_i$ lie in $[1,L]$. Thus the multipliers after length restoration and the guard have singular values bounded above and away from zero, also for $\mathrm M$ by the analogous numerator bound. All multiplier formulas are locally Lipschitz in the corresponding moments on these compact sets, since the Gram trace, mean column energies and length denominators are bounded away from zero. In particular the median and both scale bounds are Lipschitz. The update second-norm bound places every fixed horizon in such a set.

\textbf{Uniform averaging before choosing the controls.}
Couple widths by extending an independent sequence of rows, each containing its initial error and innovations through $T$. Temporarily treat all rates, frames, gains, stabilizers and right multipliers as external parameters in fixed compact sets with positive input gains. At every fixed parameter vector, all current denominators are nonzero almost surely by the fresh continuous projection. Row functions are continuous there almost surely. They are bounded by $C_T Z$ for states in square-root units and $C_T Z^2$ for the required moments, where $Z=1+|X_0|+\sum_{i\le T}|E_i|$ and $\E Z^2<\infty$. This only requires second moments, even for the raw input.

The oscillation about a fixed parameter on shrinking neighborhoods tends to zero in mean by domination. Cover the compact set by finitely many neighborhoods of mean oscillation at most $\epsilon$. Applying the law of large numbers to their centers and oscillations, then taking $\epsilon\downarrow0$, gives uniform convergence. For the center cross term $m^{-1}\sum_\nu \Theta_{m,\nu}X_\nu^\top$, the means are zero and the variance at a fixed parameter is $O_T(1/m)$. Uniform convergence in probability follows by the same cover using squared oscillations and Cauchy--Schwarz. From any sequence of widths take a further subsequence with all these convergences almost sure.

Induct through the $T$ steps, using compact enlargements of the population bounds. Extract convergent controls and coefficients and fix each sorting permutation along a further subsequence. Every inequality defining a compatible order passes to the limit. For a fixed order, QR with positive diagonal is continuous because of the shift. The uniform estimates identify every limiting coefficient with its population formula, and the loss with $\mathcal L_T$. This argument permits different limits at ties. In Model 1 coordinate sign symmetry keeps Grams diagonal, so the sorted QR merely relabels axes and the recursion is unchanged after relabeling. For $\mathrm M,\mathrm C$ in Model 2, permutation invariance keeps all population Grams in $\operatorname{span}(P,P^\perp)$ and the guard scalar. Thus the physical multipliers are symmetric positive definite and commute with $H$.
\end{proof}

\subsection{A necessary condition for a small terminal loss}

\begin{lemma}[A long final interval with small errors]\label{lem:app_suffix}
Consider any sequence of population paths with $\|X_{\rm out}\|_{L^2}\le C/\sqrt T$. For every fixed $R>0$ and all sufficiently large $T$, adding rates backwards from time $T$ reaches $R$. At the first crossing, the interval $I=[s,T]$ satisfies
\[
 \sum_I h_i=R+O_R(T^{-1/2}),\qquad
 \sum_I h_i^2=O_R(1/T),\qquad |I|\ge c_R T,\qquad
 \max_{s-1\le i\le T}\|X_i\|_{L^2}=O_R(T^{-1/2}).
\]
\end{lemma}
\begin{proof}
On a population path the gains, frames, rates and right multipliers are deterministic. Only the initial row and its innovations are random. Let $\mathcal F_i$ be their history through time $i$. Below $C,c$ may change from line to line and $\eta\in(0,1)$ denotes a geometric decay factor.

\textbf{Inverse moments.}
For any $\ell$ consecutive times at least two, with gains in a fixed positive compact interval, the residual representation gives
\begin{equation}\label{eq:app_inv}
 \Pr\{|\zeta_{ij}|\le z\mid\mathcal F_{i-\ell}\}\le C_\ell z^\ell,\qquad 0<z\le1.
\end{equation}
Follow the concatenation backwards, choosing at each transition an entry of magnitude at least $1/\sqrt k$ in the current column of $O$. Each of the last $\ell$ residual innovations on this path must then have magnitude at most $C_\ell z$, since $a_i$ stays away from zero and one. Conditional on the past, each projected observation has density bounded by $C\E B^{-1/2}$ regardless of the signal. Multiply the conditional bounds in chronological order. In particular, any fixed negative moment is bounded after sufficiently many steps. For a negative half moment the current observation alone suffices.

\textbf{A short interval.}
Take $[s,t]$, $s\ge3$, with $\sum_{i=s+1}^t h_i\le r_0\le1$ and $E=\sum_{i=s}^t h_i^2$. The first rate can reach $h_+$. Assume that the endpoint, either $X_t$ or the average at $t=T$, has second norm at most one. The training and averaged rows differ in second norm by at most $96h_+\sup_i\|U_i\|_{L^2}$. Working backwards to $s-2$ bounds the second norms there and throughout the interval. Lemma~\ref{lem:app_row_lln} therefore gives uniform upper and positive lower bounds on gains and multiplier singular values.

Restrict to entrances where $|X_{s-1}|+|M_{s-1}|+\sum_j V_{s-1,j}$ is bounded by a sufficiently large constant and every $|r_{s-1,j}|$ exceeds a sufficiently small fixed constant. This event has probability bounded below by Markov's inequality and the fresh projection in each residual at $s-1\ge2$. The squared transition is doubly stochastic, so the minimum residual length stays bounded below for each fixed number of subsequent steps.

Write $\E_s$ for conditioning on $\mathcal F_{s-1}$ and $\|\cdot\|_{2,s}$ for its second norm. Preserve the entrance moments and all deterministic coefficients, replacing only $X_{i-1}H+E_i$ by $x_{i-1}H+E_i$ where
\[
 x_{s-1}=X_{s-1},\qquad x_i=x_{i-1}-h_i\E_s U_i^0
\]
and $U_i^0$ is the resulting update. The centers are bounded on these entrances, by bounded RMS readouts or by linearity and the discrete Gronwall inequality for $\mathrm M$, since $\sum h_i\le1+h_+$. Conditional on the entrance the inputs are independent.

\textbf{Variance of the comparison.}
For deterministic $d_i\ge0$ and $Z=\sum_{i=s}^t d_iU_i^0$ we claim
\begin{equation}\label{eq:app_surr_var}
 c\sum_i d_i^2\le\|Z-\E_s Z\|_{2,s}^2\le C\sum_i d_i^2 .
\end{equation}
Write $\mathcal P_j Z=\E[Z\mid\mathcal F_j]-\E[Z\mid\mathcal F_{j-1}]$. Replacing the inputs from $s$ through $j$ by independent copies gives
$\|\mathcal P_j U_i^0\|_{2,s}\le C\eta^{i-j}$ for $i\ge j$. For RMS the difference of the vectors at $j$ has bounded conditional second norm and contracts by~\eqref{eq:app_zeta_lip}. For long lags divide using~\eqref{eq:app_inv} conditional on both pasts. For short lags use bounded readouts. The linear case follows by the momentum recursion. Orthogonality of projections and convolution with the summable geometric sequence give the upper bound.

For $\mathrm M$, each innovation coefficient in $Z$ is a sum of positive definite matrices with nonnegative weights. The coefficient of $E_j$ is at least $c d_j I_k$ in matrix order from the current term, proving the lower bound. For RMS we give a variance argument that also allows changing frames. Fix small $\epsilon>0$. For $j\ge s+L_\epsilon$, with uniformly positive conditional probability given the entrance, $\sum_a V_{j-1,a}\le\epsilon^4$. Indeed the conditional mean trace is bounded. Start with a bounded trace $L_\epsilon$ steps earlier and require each intervening input to have sufficiently small length. The trace obeys scalar exponential averaging. Each small ball has probability bounded below by restricting $B$ to a compact positive interval of positive mass.

On these pasts, require the current rotated input to lie in $[\epsilon,2\epsilon]^k$ or its negative. Each box has probability bounded below for fixed $\epsilon$. The old numerator is $O(\epsilon^2)$, the current coefficient is bounded below and each denominator is at most $C\epsilon$. The two sets of updates are therefore separated by $c_1>0$ independent of $\epsilon$, even after right multiplication. Couple future innovations identically. For $i>j$ the difference of future conditional means is bounded by $C\epsilon^{1/2}\eta^{i-j}$, using contraction from an initial $O(\epsilon)$ difference, $\min(1,z)\le\sqrt z$ and the fresh negative half moment. Apply the two-independent-copies formula for the conditional variance of $\E[Z\mid\mathcal F_j]$ given $\mathcal F_{j-1}$, restricting to the two boxes and these pasts. This gives
\[
 c_1d_j\le C_\epsilon\|\mathcal P_j Z\|_{2,s}
              +C\epsilon^{1/2}\sum_{i>j}\eta^{i-j}d_i .
\]
The probabilities enter only $C_\epsilon$. Take the sequence two-norm for $j\ge s+L_\epsilon$ and absorb the convolution by fixing $\epsilon$ small enough. For the first $L_\epsilon$ indices use bounded preceding trace with positive probability and two sufficiently large opposite boxes to obtain $\|\mathcal P_j U_j^0\|_{2,s}\ge c$. The geometric bound on later projections and backwards substitution over these finitely many indices control the remaining $d_j$. Orthogonality proves~\eqref{eq:app_surr_var}.

\textbf{Feedback and recovery.}
For the actual updates we have
\[
 \|U_i-U_i^0\|_{2,s}\le C\bigg(\max_{s-1\le j<i}\|X_j-x_j\|_{2,s}+\sqrt E\bigg).
\]
For $\mathrm M$ this follows by linearity. For RMS use~\eqref{eq:app_zeta_lip} and divide by the comparison denominator. During the first fixed $\ell$ steps use the entrance lower bound. Thereafter terms through $i-\ell$ are measurable before the recent window, so~\eqref{eq:app_inv} applies conditionally. In the window replace both parameters by their values at $i-\ell$. Bounded readouts make the pointwise cost at most $C_\ell\sqrt E$. This proves the estimate. Applying~\eqref{eq:app_surr_var} on prefixes and Gronwall gives $\max_j\|X_j-x_j\|_{2,s}\le C\sqrt E$. The first update agrees exactly. Hence the total discrepancy of the weighted increments at the output is at most $Cr_0\sqrt E$ in conditional second norm. Each increment has coefficient $d_i=h_i$ for training or $h_i[1-\prod_{j=i}^t(1-w_j)]\in[h_i/96,h_i]$ for averaging. The comparison output has conditional centered norm at least $c\sqrt E$ by~\eqref{eq:app_surr_var}. Choosing $r_0$ sufficiently small and integrating over good entrances bounds $E$ by a constant times the squared second norm of the endpoint.

Move backwards from $T$ to the first crossing of $r_0$ or to $s=3$. Then $E=O(1/T)$ and the interval has length at least $cT$ by Cauchy--Schwarz or by reaching $3$. For the average,
$\|X_T-\overline X_T\|_{L^2}\le C\sqrt E+96Ch_+(1-1/96)^{T-s+1}$, so the training endpoint is small as well. To recover all states compare with zero entrance moments and pure noise, retaining the deterministic coefficients. The resulting updates $U_i^\circ$ are centered by sign symmetry and satisfy the upper variance estimate by the same projection argument. With $A=\max_{s-1\le j\le t}\|X_j\|_{L^2}$, the window argument above gives
\[
 \|U_i-U_i^\circ\|_{L^2}\le C(\eta^{i-s}+A+\sqrt E),
 \qquad A\le\|X_t\|_{L^2}+C\sqrt E+C(r_0+\sqrt E)(A+\sqrt E).
\]
Here the first $\ell$ updates use the unconditional bound, the entrance contribution decays geometrically, and the second inequality sums backwards over each suffix. Reduce $r_0$ and absorb the last occurrence of $A$. Repeat from the preceding training endpoint. Only a fixed number of crossings are needed for fixed $R$. Reaching $3$ would force $\|X_2\|_{L^2}=O_R(T^{-1/2})$, impossible on the compact set of two-step population paths. The last positive step has strictly positive conditional variance by the fresh input, and two zero rates preserve the nonzero start. The overshoot is at most $\sqrt{\sum_I h_i^2}$, proving the lemma.
\end{proof}

\subsection{The lower bound for arbitrary schedules}

\textbf{Alignment of the learned frame.}
Work on the interval $I$ of Lemma~\ref{lem:app_suffix}, borrowing earlier history from the interval with budget $R+1$. Cauchy--Schwarz gives at least $c_R T$ extra steps. On the larger interval
\[
 \E I_i^\top I_i=\tau_i^2(\Sigma+H\E[X_{i-1}^\top X_{i-1}]H),
 \qquad \tau_i=\tau_*+O_R(1/T)
\]
where $\tau_*$ is the gain at zero error for the given population path. The second assertion uses the squared population norms in Lemma~\ref{lem:app_row_lln}. If $c_\Theta=0$ the lower clip for $\rho$ is active, and otherwise the square root is locally Lipschitz. After $O_R(\log T)$ extra steps the QR matrix is $A+O_R(1/T)$ with $A=k\Sigma/\tr\Sigma+10^{-6}I_k$.

For a positive definite $B$ with eigenvalues in a fixed positive compact interval, let $\Phi(B,Q)$ be the maximum over column orders of $\sum_{j<k}\tr(BP_j)$, with $P_j$ the projection onto the first $j$ columns. Every Rayleigh sort maximizes the sum. In coordinates adapted to one sorted prefix $P$, write
\[
 B=\begin{pmatrix}D&Z^\top\\ Z&E\end{pmatrix},\qquad
 Y=ZD^{-1},\qquad K=(I+Y^\top Y)^{-1}.
\]
The projection $P'$ onto $B\operatorname{ran}P$ is the projection onto the graph of $Y$. Substitution gives
$\tr((P'-P)B)=\tr(KY^\top YD)+\tr(KY^\top E Y)\ge c\|Z\|_F^2$.
QR preserves all these new prefix spaces. Summing, the increase of $\Phi(B,\cdot)$ bounds below a positive multiple of the squared off-diagonal norm of $Q^\top BQ$. Replacing $B$ by $A$ in this comparison costs $O_R(1/T)$. Outside any fixed neighborhood of the set of eigenbases, the off-diagonal norm for $A$ has a positive minimum. Boundedness of $\Phi$ forces entry in a bounded number of refreshes.

Near this set, sorting restores decreasing eigenvalue groups and may permute columns within groups. At an aligned ordered frame let $a_j$ be the eigenvalues of $A$ in that order. For a skew perturbation $Z$, the strict lower triangle of the differential of the orthogonal factor of $\diag(a_j)(I+Z)$ has entries $(a_i/a_j)Z_{ij}$ for $i>j$, by comparing lower triangles in QR. These ratios are less than one between groups and one within groups. At a nearest aligned frame the within-group skew perturbation vanishes by distance minimization. The symmetric perturbation is quadratic by orthogonality. Thus the distance $y$ to the aligned set satisfies
\[
 y_{\rm new}\le\eta y+Cy^2+C_R/T,\qquad \eta<1 .
\]
All orders within groups have the same bound. After $O_R(\log T)$ further refreshes the distance is $O_R(1/T)$. By smoothness the change per step after matching permutations is also $O_R(1/T)$. We can therefore choose exact eigenframes $Q_i^0$ with
$\|Q_i-Q_i^0\|_F+\|Q_i^0-Q_{i-1}^0\|_F=O_R(1/T)$
on $I$ and the preceding logarithmic window. This controls relative motion without selecting a unique basis inside a repeated eigenspace.

\textbf{Local response.}
Choose a fixed orthonormal eigenbasis $v_{ga}$, $1\le a\le k_g$. Extend the row innovations independently into the past. Define the centered noise $\xi_{ga,i}$ by projecting one of the following rows on $v_{ga}$.
\begin{itemize}[leftmargin=15pt,itemsep=1pt,topsep=2pt]
\item For $\mathrm M$ use $\sum_{j\ge0}\omega_j E_{i-j}$.
\item For $\mathrm C$ use the stationary scalar RMS readout on each physical coordinate of $E/s$.
\item For $\mathrm Y$ use $Q_i^0$ for the entire history of this step, divide each rotated coordinate by its noise scale, apply the stationary scalar RMS readout, then rotate back.
\end{itemize}
For each fixed lag the covariances converge uniformly to those for one frozen frame. In Model 1 axes can be matched exactly. In Model 2 Gaussian innovations are isotropic within each group, and the two frozen frames at a fixed lag differ by $O_R(1/T)$. Continuity follows by truncation and the inverse moment bound. Lag tails are uniformly geometric by replacing the shared past, so the limiting lag sum is $d_g$.

For every bounded deterministic array $a_i'$ we claim
\begin{equation}\label{eq:app_local24}
 \left\|\sum_{i\in I}h_i a_i'
 (U_i v_{ga}-A_{g,i}X_{i-1}v_{ga}-p_{g,i}\xi_{ga,i})\right\|_{L^p}
             =o_R(T^{-1/2}),
 \qquad p=\begin{cases}2&\mathrm M,\\4/3&\mathrm C,\mathrm Y.\end{cases}
\end{equation}
Here the exponent $p$ is local to the norm. Truncate at $\ell=\lceil C_0\log T\rceil$ past observations, with $C_0$ sufficiently large, and freeze $X$ at $X_{i-\ell}$, the gain at $\tau_*$, the bias clock at its limit and the frame at $Q_i^0$ for $\mathrm Y$. The error before the deterministic right multiplier is bounded in second norm by
\begin{equation}\label{eq:app_win24}
 C_R\left(\eta^\ell+\ell/T+\sum_{i-\ell<j<i}h_j\right).
\end{equation}
For the linear numerator use the geometric recursion and motion in second norm. For RMS use~\eqref{eq:app_zeta_lip}, conditioning at the window entrance for the old tail and the frozen signal. The denominator of the frozen window has uniformly bounded conditional inverse moments. Recent motion costs at most $C\sum h_j$ pointwise. Frame errors multiply Gaussian innovations in Model 2, so Cauchy--Schwarz and inverse moments apply. In Model 1 the frame is fixed after relabeling. A relative change of at most $\epsilon$ in all scalar gains changes the weighted vector by at most $\epsilon$ times its length for a fixed signal history. Hence this comparison of normalized values costs $C\epsilon$ even with only second moments. Bias correction is exponentially small at these indices. Summing the last term against $h_i$ costs at most $\ell\sum_{I^+}h_i^2=O_R(\ell/T)$ on the enlarged interval $I^+$.

On the frozen window expand the RMS readout at shift zero. Uniform inverse moments and the derivative bounds give a conditional $L^{4/3}$ remainder at most $C\min(|x|,|x|^2)\le C|x|^{3/2}$ at standardized shift $x$. Its unconditional norm is $O_R(T^{-3/4})$. Center the derivative and multiply by the frozen shift. In each residue class modulo $\ell$ these terms are martingale differences. Orthogonality within classes and Cauchy--Schwarz across classes bound the weighted sum in second norm by $C_R(\ell\sum_I h_i^2/T)^{1/2}$. The mean derivative is $\chi+O(\eta^\ell)$, by restoring the omitted past. Indeed the weighted input vector and its shift direction have tails of second norm $O(\theta^{\ell/2})$. Differencing the derivative of a normalized linear functional costs these tail norms times inverse first and second powers of the recent length, which have bounded moments. Rotating back gives $\chi H\Sigma^{-1/2}$ for $\mathrm Y$ and $\chi H/s$ for $\mathrm C$. For $\mathrm M$ the response after removing $\tau_*$ is exactly linear in the infinite window. Restore the pure-noise past at geometric cost and replace the frozen parameter by $X_{i-1}$ using~\eqref{eq:app_win24}.

The same window comparison in second norm, now using the first derivative bound, gives a uniformly vanishing error from the zero-signal inputs. Thus the moment averages, Grams, guard and restored multipliers converge uniformly to their zero-signal formulas by Cauchy--Schwarz and continuity on the compact sets above. In physical coordinates the limiting multipliers act by $p_{g,i}$ on each group. A deterministic $o_R(1)$ multiplier error costs $o_R(T^{-1/2})$ on the weighted signal by Lemma~\ref{lem:app_suffix}, and on the noise by the geometric covariance bound and $\sum h_i^2=O_R(1/T)$. This proves~\eqref{eq:app_local24}.

\begin{lemma}[Lower bound by a plane curve]\label{lem:app_log_ibp}
Define
\[
 r=\frac{\clip(q_{\rm eff},R_{\delta_-}(t),R_{\delta_+}(t))}{q_{\rm eff}},\qquad
 \gamma_r(x)=(\sqrt{\varpi_1}\,x,\sqrt{\varpi_2}\,x^r),\quad 0\le x\le1 .
\]
Along any sequence of population paths, $\liminf_{T\to\infty}2T\mathcal L_T\ge\operatorname{Length}(\gamma_r)^2$.
\end{lemma}
\begin{proof}
Pass to a subsequence with bounded $T\mathcal L_T$, since otherwise the assertion is immediate. Use $I$ from Lemma~\ref{lem:app_suffix}. Set $F_{g,i}=\exp(-\sum_{j=i+1}^T h_j A_{g,j})$ and let $e_i=0$ for training or $e_i=\prod_{j=i}^T(1-w_j)$ for averaging. Iterating the linear recursion in~\eqref{eq:app_local24} gives
\[
 X_{\rm out}v_{ga}=F_{g,s-1}X_{s-1}v_{ga}
   -\sum_{i=s}^T h_i p_{g,i}(F_{g,i}-e_i)\xi_{ga,i}
   +o_{L^p,R}(T^{-1/2}).
\]
Future products differ from their exponentials by $O_R(\sum_I h_i^2)$. The EMA adds $\sum_I e_i h_i U_i$ to $X_T$ up to an exponentially small entrance term. Its drift costs $O_R(T^{-1/2}\sum_I e_i h_i)=O_R(T^{-1})$.

Let $x_i=F_{1,i}$, $y_i=F_{2,i}$ and let $\psi(x)$ be the increasing-$x$ unit tangent to $\gamma_r$. Use all basis directions to form two random vectors
\[
 P_{ga}=\frac{1}{\sqrt{k_g d_g}}\sum_{i=s}^T\psi_g(x_i)\,\widetilde\xi_{ga,i},
 \qquad Y_{ga}=\sqrt{\lambda_g}\, X_{\rm out}v_{ga} .
\]
The tilde replaces all innovations before $s$ by a shared independent past. Thus $P$ is centered and independent of the entrance. For fixed $R$, $x_i$ stays away from zero and the tangent changes by $o_R(1)$ over bounded lags. Summing lag covariances and using $\sum_g\psi_g^2=1$ gives
$\E|P|^2=|I|+o_R(T)$, while $\E|Y|^2=2\mathcal L_T$. For RMS also $\|P\|_{L^4}=O(\sqrt T)$. Indeed the martingale projection of a readout at lag $j$ has fourth norm at most $C\eta^j$ by the second-norm replacement bound and boundedness. Sum these projections first at fixed lag using the fourth-moment martingale inequality, then sum the geometric bounds. For $\mathrm M$ only the second norm is needed.

Join consecutive points $(x_i,y_i)$ linearly in logarithmic coordinates starting at $i=s-1$, giving a path $\mathcal C$ to $(1,1)$. Pair the recursion with $P$ to obtain
\[
 -\E(P\cdot Y)=
 \int_{\mathcal C}\left(\sqrt{\varpi_1}\psi_1(x)\,dx+
                      \sqrt{\varpi_2}\psi_2(x)\,dy\right)+o_R(1).
\]
In detail, each fixed lag contributes its limiting covariance times the corresponding tangent weight. Missing endpoints and the $e_i$ terms cost $O_R(\max_I h_i)$ at fixed lag. Replacing the past before $s$ costs the same by geometric decay from $s$. Longer lags have uniformly summable tails, and H\"older's inequality controls the remainder in the recursion. Summing over $a$ gives $\sqrt{k_g\lambda_g d_g}\,p_{g,i}=\sqrt{\varpi_g}A_{g,i}$. Replacing $h_i A_{g,i} F_{g,i}$ by the corresponding increment and integrating the tangent costs $O_R(\sum_I h_i^2)$.

Each positive step has $d\log y/d\log x=R_{\delta_i}(t)/q_{\rm eff}$. If $r>1$, all slopes are at least $r$, hence $y\le x^r$ and $\psi_2$ increases. If $r<1$, $y\ge x^r$ and $\psi_2$ decreases. At $r=1$ the tangent is constant. In every case
\[
 \int_{\mathcal C}\psi_2\,d(y-x^r)
   =[\psi_2(y-x^r)]_{x_{s-1}}^1-\int(y-x^r)\,d\psi_2\ge-Ce^{-cR}.
\]
Both starting coordinates decay exponentially in $R$ because the two rates $A_{g,i}$ are bounded away from zero. The missing initial graph has length at most $\sqrt{\varpi_1}x_{s-1}+\sqrt{\varpi_2}x_{s-1}^r$. Apply Cauchy--Schwarz to the pairing, use $|I|\le T$, and take $T\to\infty$ followed by $R\to\infty$. This proves the claim.

The same comparison on the full interval is strict for two distinct powers on the same side of one, since the integral against $d\psi_2$ then has strict sign in the interior. At one use strictness of the chord inequality for a curved graph. Thus length strictly decreases up to power one and strictly increases thereafter.
\end{proof}

\subsection{A schedule attaining the lower bound}

\begin{lemma}[Constant speed along the curve]\label{lem:app_attain}
Choose a constant damping attaining $R_\delta(t)=r q_{\rm eff}$ and let $p_g,A_g$ be the resulting constants in~\eqref{eq:app_pg_ag}. There is a deterministic schedule, common to all population paths for this choice, for which $2T\mathcal L_T\to\operatorname{Length}(\gamma_r)^2$ for either output.
\end{lemma}
\begin{proof}
Use $n_0=\lceil T^{3/4}\rceil$ zero rates, then $\lceil C_1 T^{2/3}\log T\rceil$ rates $T^{-2/3}$ with $C_1$ sufficiently large. With $N\sim T$ steps left define
\[
 \alpha=\min_g A_g,\qquad u_{\max}=\frac{\log T}{3\alpha},\qquad
 v(u)=\left(\sum_g k_g\lambda_g d_g p_g^2 e^{-2A_g u}\right)^{1/2}.
\]
Partition $[0,u_{\max}]$ into $N$ intervals of equal integral of $v$. Use their lengths as rates in reverse order. Since $v(u)\ge c e^{-\alpha u}$, the maximum rate $h_* = O(T^{-2/3})$ satisfies the cap eventually, and $\sum h_i=O(\log T)$. For bounded $T$ use any feasible schedule. Below $\widetilde O$ suppresses fixed powers of $\log T$.

\textbf{Entering the small-error region in fixed frames.}
For now take a fixed aligned frame for $\mathrm Y$, keeping the physical frames for $\mathrm C,\mathrm M$. In the aligned frame sign symmetry and permutation symmetry within groups give diagonal multipliers constant within groups. Model 1 already has this description after relabeling. In Model 2 the aligned reference uses the same Gaussian initial error and innovations as the moving process.

Stop at the first deterministic index with $\|X_i\|_{L^2}>M_0$, for a large constant $M_0$. Until this stop the input gains and multiplier singular values have uniform bounds. Write $z=XH$ in the chosen coordinates. Compare on intervals of total rate at most two with the deterministic recursion started at the actual row at the interval entrance,
\[
 z^+=z-h_i\Phi(z)K_i,\qquad
 \Phi_j(z)=\begin{cases}
 z_j & \mathrm M,\\
 \mu(z_j/s)&\mathrm C,\\
 \mu(z_j/\sigma_{g(j)})&\mathrm Y,
 \end{cases}
 \qquad \mu(x)=\E R_0(x).
\]
Here $K_i$ is the actual deterministic right multiplier on the readout times $H$, including the current input gain for the raw numerator. It is symmetric positive definite with eigenvalues in a positive compact interval, by commutation. For $\mathrm C$ the comparison uses marginal means even though coordinates are correlated.

The function $\mu$ is odd and Lipschitz by the inverse moments. Conditional on the mixing scales and shifted magnitudes, each shifted sign has mean $\tanh(x|u_j+x|/B_j)$. Hence $\mu(x)>0$ for $x>0$. Also $\mu'(0)=\chi>0$ and $\mu(x)\to1$ as $x\to\infty$ by bounded convergence. Thus $|\mu(x)|$ is comparable to $\min(|x|,1)$. In the aligned case the deterministic recursion shrinks each absolute coordinate, by at least $c h_i$ above a fixed threshold and by a factor at most $1-c h_i$ below it. For $\mathrm C$ use
\[
 U(z)=\sum_j\int_0^{z_j}\mu(u/s)\,du,\qquad
 U(z^+)\le U(z)-c h_i|\Phi(z)|^2\le U(z)-c' h_i\min(U(z),1).
\]
Indeed $U$ is comparable to $\sum_j z_j^2/(1+|z_j|)$ and its gradient is Lipschitz. Also $\sqrt U$ is Lipschitz since $|\Phi|^2\le C U$. For $\mathrm M$ the Euclidean length contracts by a factor at most $1-c h_i$.

\textbf{Tracking over intervals of bounded total rate.}
For $\mathrm M$ truncate the numerator at $\ell=\lceil C_2\log T\rceil$ and freeze the gain and signal at their current values. The error is $O_{M_0}(\ell h_*+\eta^\ell)$ in second norm since the gains vary by at most $C_{M_0} h_*$ per step and the signal moves by this order in second norm. The remaining noise is a stationary linear filter with deterministic bounded multipliers. Its weighted sum on any such interval has second norm $O_{M_0}(\sqrt{h_*})$ by summable covariances. Applying Gronwall in second norm to each prefix bounds the tracking error by $\widetilde O(T^{-1/3})$ at every deterministic index. This argument needs only second moments.

For RMS we show simultaneous tracking to accuracy $\epsilon_T=\widetilde O(T^{-1/3})$ on all such intervals outside an event of probability $O(T^{-D})$ for any fixed $D$. The zero rates supply the preceding history. Freeze each shift at $i-\ell$ and the gain at its current value on the last $\ell$ observations, using the limiting clock. The constant gain cancels. Its relative variation $O_{M_0}(\ell h_*)$ costs the same order by the weighted-vector comparison used in~\eqref{eq:app_win24}. The shift moves by $O_{M_0}(\ell h_*)$ pointwise. With the stated failure bound, all frozen denominators are at least $T^{-1/8}$ by~\eqref{eq:app_inv} using a sufficiently long fixed subwindow. The old moment lengths have uniformly bounded second norms, so their geometrically weighted tails are at most $T^{-3}$ simultaneously by Markov's inequality and a sufficiently large $C_2$. Thus the readout error is at most $C_{M_0}T^{1/8}(\ell h_*+T^{-3})$. This argument also covers unbounded mixing scales.

The conditional mean of the frozen readout differs from the stationary mean at the frozen shift by at most $C\eta^\ell(1+|X_{i-\ell}|)$, by adding an independent past and using inverse moments. The initial length is $O_D(\sqrt{\log T})$ outside the stated exceptional probability, and total motion is $O_{M_0}(\log T)$. The centered frozen variables, taken before any restriction on denominators, are bounded martingale differences on each residue class modulo $\ell$. The bounded-difference exponential inequality on each class, $\sum h_i^2\le 2 h_*$ on each interval, and a union bound over all endpoints give errors $\widetilde O(\sqrt{h_*})$ in the weighted sums. The Lipschitz drift and Gronwall now give the asserted tracking estimate.

Divide the moving part into pieces ending at first crossings of one unit of accumulated rate, with a possible shorter last piece. There are $O(\log T)$ pieces. For $\mathrm M$, contraction and the tracking bound in second norm give $\sup_i\|z_i\|_{L^2}\le\|z_0\|_{L^2}+o(1)$ up to the stop. For $\mathrm Y$, each absolute coordinate is at most its initial magnitude plus $O(\epsilon_T\log T)$ on the good event. For $\mathrm C$ use the same bound for $\sqrt U$. Hence $|X_i|\le C(1+|X_0|)+o(1)$ there with $C$ independent of $M_0$. On the exceptional event use $|X_i|\le |X_0|+C_{M_0}\log T$. Choosing $M_0$ large excludes the stop in every case. In aligned coordinates this also gives $\sup_i\|X_{ij}\|_{L^2}\le x_{g(j)}+o(1)$ for $\mathrm Y$.

On the good event the initial absolute coordinates for $\mathrm Y$ and the initial $U$ for $\mathrm C$ are $O_D(\sqrt{\log T})$. Above a fixed bounded region each complete piece removes a fixed amount from these quantities, up to $o(1)$ tracking error. Once bounded, the coordinates or $\sqrt U$ contract by a fixed factor per complete piece up to $O(\epsilon_T)$. For $\mathrm M$ use contraction in second norm from the start. Taking $C_1$ large and using the exceptional-event bound with large $D$ gives throughout the final part and its preceding logarithmic window
\begin{equation}\label{eq:app_warm24}
 \|X_i\|_{L^4}=\widetilde O(T^{-1/3})\quad(\mathrm C,\mathrm Y),\qquad
 \|X_i\|_{L^2}=\widetilde O(T^{-1/3})\quad(\mathrm M).
\end{equation}

\textbf{Transferring the aligned construction to online QR.}
It remains to justify the reference frame for $\mathrm Y$ in Model 2. During the $n_0$ zero rates the normalized QR matrix is fixed. Its two eigenvalues have a strict gap in the required order by $1+x_1^2<b^2$. The alignment argument above with zero perturbation gives exponential approach to the aligned set. After matching column permutations, successive changes then decay geometrically. Choose a nearest aligned $Q^*$ at $n_0$. Throughout the last half of the zero rates the frame differs from $Q^*$ by $O(e^{-cn_0})$. Run the reference in this frame from step one. At $n_0$ parameters and input Gram averages agree, and~\eqref{eq:app_zeta_lip} gives an $O(e^{-c'n_0})$ discrepancy of the moment vectors in every fixed moment norm. The reference covariance stays scalar on each group. Before the common gain, its low eigenvalue is at most $1+x_1^2+o(1)$ and its high eigenvalue is at least $b^2$ by the coordinate bound just proved. Thus the reference QR matrices retain a uniform gap.

A stability estimate is needed because the frame is refreshed throughout training. With $R_0'=1+|X_0|$, write
\[
 d_i'=\E[R_0'|X_i-X_i^*|],\quad e_i'=\E[R_0'|U_i-U_i^*|],\quad
 y_i=\|Q_i-Q^*\|_F
\]
after matching permutations. Denote their running maxima from $n_0$ by $D_i',E_i',Y_i'$, starting with zero update discrepancy at $n_0$ by convention. Let $L_T$ denote bounds polynomial in $\log T$ which may change between occurrences. While $D_{i-1}',Y_{i-1}'\le T^{-3}$ both rows have bounded population second norms and pointwise lengths at most $C(R_0'+\log T)$. To see this, first stop at a large second norm. Bounded readouts give the pointwise estimate up to the stop, which bounds the difference of second moments by $L_T D_{i-1}'$ before step $i$ and excludes an earlier stop. The gain and shifted QR matrix discrepancies are at most $L_T D_{i-1}'$ as well. Cross-group order is preserved. The QR differential has norm at most one also in the within-group directions. Consequently
\[
 y_i\le y_{i-1}+Cy_{i-1}^2+L_TD_{i-1}',\qquad
 d_i'\le d_{i-1}'+h_i e_i'.
\]
We show for $\nu=3/5$ that
\begin{equation}\label{eq:app_transfer24}
 e_i'\le L_T(D_{i-1}'+Y_i'+e^{-cT^\nu})+C h_* T^\nu E_{i-1}' .
\end{equation}
In the readout comparison~\eqref{eq:app_zeta_lip} the entrance, gain and frame terms satisfy the first bound by Gaussian moment bounds and inverse moments of the reference denominator. For the remaining terms one must divide a geometric sum of $|X_{j-1}-X_{j-1}^*|$ by $\sqrt{V^*_{i,a}}$. Condition at $i-\ell_0$ for a sufficiently large fixed $\ell_0$ to control older terms by~\eqref{eq:app_inv}. For the most recent terms move the discrepancy back to this entrance, or to $n_0$ if later. This leaves at most a fixed number of increments $h_j|U_j-U_j^*|$, $j<i$. Conditional on $\mathcal F_{i-1}$ the fresh projection gives $\Pr\{\sqrt{V^*_{i,a}}\le u\mid\mathcal F_{i-1}\}\le Cu$. Below $e^{-T^\nu}$ use boundedness of the readout. Above it the truncated conditional inverse first moment is at most $C(1+T^\nu)$ by integration. This proves the required estimate for the readouts and their Grams.

For the guard use $|V_{i,a}-V_{i,a}^*|\le|\zeta_i-\zeta_i^*|(|\zeta_i|+|\zeta_i^*|)$. The last factor is at most $C(R_0'+\log T+\sum_{l\le i}\eta^{i-l}|E_l|)$. For the resulting terms $\E[|E_l||X_{j-1}-X_{j-1}^*|]$ use independence if $l\ge j$. Otherwise move the discrepancy back to $l-1$ where independence applies, and bound the intervening increments by truncating $|E_l|$ at $T^{\nu/2}$. The additional cost is at most
$Ch_*(j-l)(T^{\nu/2}E_{i-1}'+e^{-cT^\nu})$ by the Gaussian tail and bounded updates. The two geometric sums absorb $j-l$. The guard and length restoration are Lipschitz here, proving~\eqref{eq:app_transfer24}.

Since $h_* T^\nu=o(1)$, taking maxima absorbs the last term. Combining the three inequalities for $S_i=D_i'+T^{-1/2}Y_i'$ yields
\[
 S_i\le[1+L_T(T^{-1/2}+h_i\sqrt T)+CT^{-3}]S_{i-1}
                        +h_i L_T e^{-cT^\nu}.
\]
Total amplification is at most $\exp(L_T\sqrt T)$. The entrance error is exponentially small in $T^{3/4}$ and $1/2<\nu<2/3$. Both maxima therefore remain smaller than every inverse power of $T$, closing the induction. Multiplication by the pointwise length bound gives the same conclusion in second norm for the parameter discrepancy, also for any common convex average. This transfers the reference loss to the actual moving process.

\textbf{Terminal variance.}
On the final part in the fixed frames, repeat the window expansion~\eqref{eq:app_local24} in second norm using~\eqref{eq:app_warm24}. Motion and the quadratic RMS remainder cost $\widetilde O(T^{-2/3})$ per unit rate. Centering the derivative costs $O((\ell\sum h_i^2)^{1/2}\max_i\|X_i\|_{L^2})=\widetilde O(T^{-2/3})$. The multiplier errors are $\widetilde O(T^{-1/3})$ by the same window comparison of Grams and lengths. They multiply another such factor from the signal or the covariance bound for weighted noise. For $\mathrm M$ the numerator is linear and the gain is Lipschitz, so the second-norm estimates suffice. Total rate is logarithmic. The entrance attenuates by $T^{-1/3}$ or faster. The product-to-exponential error is $O(\sum h_i^2)=\widetilde O(T^{-2/3})$, and the last $O(\log T)$ rates are $O(1/T)$, making the averaging difference $o_{L^2}(T^{-1/2})$. With $u_i$ the remaining rate after step $i$, we obtain
\[
 X_{\rm out}v_{ga}=-\sum_{i\ {\rm final}}h_i p_g e^{-A_gu_i}\xi_{ga,i}
                    +o_{L^2}(T^{-1/2}).
\]
Since $|(\log v)'|$ is bounded, $h_i v(u_i)$ is uniformly asymptotic to $\int_0^{u_{\max}}v(u)\,du/N$. Each $h_i e^{-A_g u_i}$ is $O(1/T)$ with adjacent ratios tending uniformly to one. Sum the covariances first at fixed lag and then use the geometric tail. This gives
\[
 2T\mathcal L_T=T\sum_{i\ {\rm final}}h_i^2 v(u_i)^2+o(1)
        \longrightarrow \left(\int_0^\infty v(u)\,du\right)^2
        =\operatorname{Length}(\gamma_r)^2 ,
\]
where the last equality uses $x=e^{-A_1u}$ and $A_2/A_1=r$.
\end{proof}

\textbf{Online damping at full external fraction.}
For $\mathrm Y$ the same leading loss as the fixed choice $\delta=.12$ holds for the rule in Appendix~\ref{app:impl} with $\gamma_i=1$, using the schedule constructed for $.12$. Indeed at each fixed horizon $\|Y_i\|_F$ grows as $\sqrt m$ by Lemma~\ref{lem:app_row_lln}, so the internal candidate reaches its lower clip $.015$ in the population limit. The remaining rule is $.015+.105/\max(1,\rho_i)$. It is Lipschitz on the bounded ranges used in the tracking and frame comparisons. At zero error,
$\rho_*=\clip(c_\Theta/\sqrt{c_\Theta^2+\E|X_0|^2},.5,32)<1$.
Thus the rule equals $.12$ throughout the final part of the construction for large $T$ by~\eqref{eq:app_warm24}. On any competitive path it also equals $.12$ on each fixed-budget suffix by Lemma~\ref{lem:app_suffix}, giving the corresponding lower bound. This is the singleton comparison at $.12$.

\subsection{Terminal risk and the sign of damping}

\begin{theorem}[Schedule-Optimized Terminal Risk and Three-Input Coordinate Reversal]
\label{thm:app_reversal}
In the real-arithmetic models above assume~\eqref{eq:app_rescaled_eps} and fix $h_+>0$. Let $V_{m,T}$ be the infimum of $F(W_{\rm out})/m$ over all schedules $0\le h_i\le h_+$ and $\delta_i\in[\delta_-,\delta_+]$, including choices in hindsight from the realized sample. Use either training weights or the average specified above.
\begin{enumerate}[leftmargin=15pt,itemsep=2pt,topsep=2pt]
\item \textbf{Exact leading loss.} With $r,\gamma_r$ from Lemma~\ref{lem:app_log_ibp}, for every $\epsilon>0$,
\[
 \lim_{T\to\infty}\limsup_{m\to\infty}
 \Pr\!\left\{\left|2T V_{m,T}-\operatorname{Length}(\gamma_r)^2\right|>\epsilon\right\}=0 .
\]
Constant relative damping realizing the clipped ratio and the schedule of Lemma~\ref{lem:app_attain} attain this limit.
\item \textbf{Two distinct cutoffs.} In Model 1 fix $b>1$, $\alpha_{\rm fl}>0$ and $\delta_-<\delta_+$. Compare the two constant dampings, optimizing the entire rate schedule separately for each. Increasing damping strictly lowers leading loss exactly when $q>q_Y$ for $\mathrm Y$ and $q>q_M$ for $\mathrm M$. Equality holds at the respective unique cutoff and $q_Y<q_M$.
\item \textbf{Equal physical variances.} In Model 2 with $k\ge3$, increasing constant damping from $0$ to $.12$ strictly raises the schedule-optimized leading losses for $\mathrm M,\mathrm C$ and strictly lowers it for $\mathrm Y$ for all sufficiently large $b$ uniformly over $18\le l\le30$. In particular $b\ge100$ suffices throughout this range and $b\ge34$ suffices at $l=22$.
\end{enumerate}
\end{theorem}

\begin{figure}[!ht]
\centering
\includegraphics[width=0.98\textwidth]{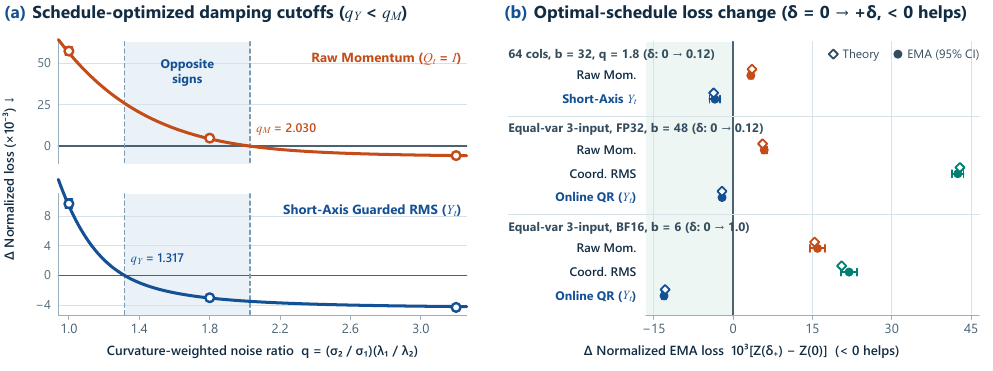}
\vspace{-4pt}
\caption{\textbf{Schedule-optimized damping reversal (Theorem~\ref{thm:app_reversal}).}
\textbf{(a)} At $b=32$, $k=7$, increasing damping to $.12$ helps $\mathrm Y$ and hurts $\mathrm M$ between $q_Y\simeq1.317$ and $q_M\simeq2.030$. Curves give predicted changes and circles give $16$-seed EMA means.
\textbf{(b)} The $64$-column comparison uses $q=1.8$. Equal-variance tests use FP32 at $b=48$ and BF16 at $b=6$. The latter illustrates a larger damping change outside the uniform range of Part 3.}
\label{fig:app_thresholds}
\end{figure}

\begin{proof}
\textbf{Part 1.}
At fixed $T$, let $a_T$ be the infimum over population paths and $b_T$ the supremum over those using the schedule of Lemma~\ref{lem:app_attain}. Allow every limiting clipping constant and compatible tie order. With probability tending to one, both $V_{m,T}$ and the prescribed schedule's loss per row lie in $[a_T-\epsilon/(4T),b_T+\epsilon/(4T)]$. Otherwise take paths within $1/m$ of the sample infimum or the prescribed paths on a subsequence with positive failure probability. Lemma~\ref{lem:app_row_lln} gives almost sure subsequential compactness, contradicting infinitely many failures. Strict sublevel sets of the infimum are projections of Borel sets, hence measurable in the completed law. Lemma~\ref{lem:app_log_ibp} on near minimizers and Lemma~\ref{lem:app_attain} on the prescribed paths squeeze $2Ta_T$ and $2Tb_T$ to the same value.

\textbf{Part 2.}
Write the length as $\sqrt{\varpi_1}\,L(r,z)$, where
\[
 L(r,z)=\int_0^1\sqrt{1+z^2r^2 x^{2r-2}}\,dx,\qquad z^2=\varpi_2/\varpi_1 .
\]
In Model 1 the weights are $w_g^*$ for $\mathrm M$ and $(\Lambda/\chi^2)w_g^*$ for $\mathrm Y$, so $z^2=Dq$ with $D=k_2 b/k_1$. Put $A=R_{\delta_-}(t)$ and $B'=R_{\delta_+}(t)>A$. By the strict length monotonicity in Lemma~\ref{lem:app_log_ibp},
\[
 \Delta(q)=L(B'/q,\sqrt{Dq})-L(A/q,\sqrt{Dq})
\]
is positive for $q\le A$ and negative for $q\ge B'$. We must account for the variation of $z$ with $q$.

At a zero $q_0\in(A,B')$, denoting differences at the two powers by $\Delta$, put $M=\Delta(z\partial_z L)$ and $K=\Delta(r\partial_r L)$. Then $d\Delta/d\log q=-K+M/2$. For $\xi$ exponential of mean one, put
\[
 c(s)=(1+s^2)^{-1/2},\quad d(s)=s c(s),\qquad
 u_r=zr e^{-(r-1)\xi},\quad v_r=zr e^{-(1-1/r)\xi}.
\]
Differentiating the integral and using $x=e^{-\xi}$ or $x^r=e^{-\xi}$ gives
\[
 L-z\partial_z L=\E c(u_r),\quad z\partial_z L=\E[z d(v_r)],\quad
 r\partial_r L=-\E[(1-\xi)c(u_r)]=\E[(1-\xi)z d(v_r)] .
\]
For the first expression for $r\partial_r L$ one may interchange axes using $L(r,z)=zL(1/r,1/z)$. Differentiation is dominated locally for $r>0$ by integrable powers times $1+|\log x|$.

Since the powers straddle one, both $H_1=-\Delta c(u_r)$ and $H_2=z\Delta d(v_r)$ are strictly decreasing functions of $\xi$. At the zero they both have mean $M$ and mean $K$ when multiplied by $1-\xi$. Their zeros are respectively
\[
 a_1=\frac{q_0\log(B'/A)}{B'-A},\qquad
 a_2=\frac{AB'\log(B'/A)}{q_0(B'-A)},\qquad a_1a_2\le1,
\]
where the last inequality follows from $2\sinh(u/2)\ge u$ for $u\ge0$. Choose the function $H$ with zero $a\le1$. On $[0,a]$ the conditional mean of $1-\xi$ is $c_a=a/(e^a-1)>1/2$. Positive covariance of two decreasing functions gives $\E[(1-\xi-c_a)H\mid\xi\le a]\ge0$. On $[a,\infty)$ both factors are nonpositive. Thus $K\ge c_a M$, and $K>0$ also follows from strict covariance on the whole line. Consequently $-K+M/2<0$ whether $M$ is positive or nonpositive. Every zero is a strict downward crossing, proving uniqueness.

Increasing either endpoint raises $\Delta$ at the old root while the powers straddle one, by length monotonicity. If the lower endpoint reaches the old root the sign there is also positive. Hence the cutoff increases strictly in each endpoint. By~\eqref{eq:app_rdelta_exact}, $1<t_{\mathrm Y}<b=t_{\mathrm M}$ orders both endpoints strictly. This proves $q_Y<q_M$. For $b=32$, $\alpha_{\rm fl}=1/4$ and $0\to.12$, numerical integration gives $(q_Y,q_M)\simeq(1.31655,2.02970)$ for $(k_1,k_2)=(3,4)$ and $(1.29155,1.96356)$ for $(31,33)$.

\textbf{Part 3.}
For $\mathrm C$, $q_{\rm eff}=t_{\mathrm C}/l<1<R_0(t_{\mathrm C})<R_{.12}(t_{\mathrm C})$ by the third-degree bound and~\eqref{eq:app_rdelta_exact}. Both powers are above one and increasing damping increases length. For $\mathrm M,\mathrm Y$ write $r_0=l R_0(t)/b$, $r_1=l R_{.12}(t)/b$ and $z^2=(k-1)b^2/l$.

\emph{Raw momentum.}
Here $t=b$. Since $f$ increases, $t/R_{.12}(t)<\sqrt{v/u}<\sqrt{1+3/(2\cdot .12^2)}<10.26$. Thus $r_1>7/4$ for $l\ge18$. At zero damping $D_{\rm sc}/v\ge2^{1/4}$ for $b\ge34$, because the row-sum ratio is at least $1+(1-b^{-2})/3$ and the fourth-power bound has at least two top terms. Consequently
\[
 r_0\ge a_*=\frac{18d_5(.85)}{L}>.406,\qquad z\ge8 .
\]
For $r_0\ge1$ use monotonicity. Otherwise set $U_r=rX^{r-1}$ for $X$ uniform on $(0,1)$. Since $\E U_r=1$, Cauchy--Schwarz with one factor $\sqrt{U_{r_0}}$ gives
\[
 L(r_0,z)^2-z^2\le\E U_{r_0}^{-1}=\frac1{r_0(2-r_0)}
 \le\frac1{a_*(2-a_*)}<1.545 .
\]
For $x_i=(i/16)^4$, let $P(z)$ be the polygonal length through $(x_i,z x_i^{7/4})$, $0\le i\le16$. For side lengths $d_i'$ and increments $v_i'=x_i^{7/4}-x_{i-1}^{7/4}$, $P P'/z=P\sum_i(v_i')^2/d_i'\ge1$. Therefore
\[
 L(r_1,z)^2-z^2>P(z)^2-z^2\ge P(8)^2-64>1.58 .
\]
For the last inequality round each side down to a multiple of $10^{-9}$ by squaring.

\emph{Learned frame.}
Here $t^2=(b^2+4)/5$. For $d=0,.12$, monotonicity of $d_5$ gives
\[
 \frac{R_d(t)}b\le
 \frac{\sqrt{(1+4/b^2)/5}}{d_5((1/t^2+d^2)/(1+d^2))}.
\]
Indeed $u-1\le d^2t^2$ in~\eqref{eq:app_rdelta_exact}. The right side decreases with $b$. At $b=34,48,100$ respectively the sums of the two bounds are below $.09032,.07824,.06646$, by substitution into the five polynomials. Thus $r_0+r_1<2$ in both stated ranges and also at the matched setting $b=48$, $l=48/R_{.12}(t_{\mathrm Y})\simeq20.671$ used in Figure~\ref{fig:app_thresholds}. If $r_1\le1$ use strict monotonicity.

For the straddling case we prove that $a<1<b'$ and $a+b'\le2$ imply $L(b',z)<L(a,z)$ for every $z>0$. First take $0<c<1<d$ with $1/c+1/d\le2$. Put $D(t)=\E[(t-U_d)_+-(t-U_c)_+]$. Its derivative is positive below $c$ and above $d$, and on $(c,d)$ it equals
\[
 (t/d)^{1/(d-1)}+(t/c)^{-1/(1-c)}-1 .
\]
This is strictly convex in $\log t$ and positive at both ends. Since $D(0)=D(\infty)=0$, the derivative must have signs $+,-,+$, so $D$ crosses once from positive to negative. Since $\E U_d=\E U_c$, replacing $(t-U)_+$ by $(U-t)_+$ in the difference leaves $D(t)$ unchanged. Here $c>1/2$ and
$\E U_r^2=[1-(1/r-1)^2]^{-1}$ for $r>1/2$. Hence $\int_0^\infty D(t)\,dt=(\E U_d^2-\E U_c^2)/2\ge0$. Integrating the second derivative of the length integrand yields
\[
 \frac{L(d,z)-L(c,z)}{z^2}
   =\int_0^\infty D(t)(1+z^2t^2)^{-3/2}\,dt>0 ,
\]
since the weight strictly decreases across the sign change. Apply this to $c=1/b'$, $d=1/a$ at weight $1/z$, and exchange axes using $L(r,z)=zL(1/r,1/z)$. Taking $a=r_0,b'=r_1$ proves the decrease for $\mathrm Y$.
\end{proof}

\textbf{Numerical scope.}
Both studies use $T=16{,}384$, omitting the first $32$ of $T+32$ equal-length segments. The two-group study ($448$ paths, normalized by $w_1^*+w_2^*$) confirms all $28$ predicted signs ($7$ settings $\times 2$ inputs $\times$ train/EMA) at simultaneous $95\%$ confidence (max mean-loss error $0.80\%$). In the three-input study ($624$ paths, divisor $1+2b^2/l$), FP32 EMA changes ($10^{-3}$ units) at $b=48$ are $+5.875$, $+42.464$, and $-2.093$ for $\mathrm M,\mathrm C,\mathrm Y$ (in BF16 at $b=48$, raw momentum's $[-1.698,.777]$ straddles zero because undamped BF16 raw Grams already suffer $36.1\%$ negative and $23.1\%$ zero rounding eigenvalues, eliminated under damping); online $\mathrm Y$ matches the planted-axis matrix oracle within $[-.810,.428]$ while beating the physical-axis matrix filter by $-31.361$.


\begin{thebibliography}{48}
\providecommand{\natexlab}[1]{#1}
\providecommand{\url}[1]{\texttt{#1}}
\expandafter\ifx\csname urlstyle\endcsname\relax
  \providecommand{\doi}[1]{doi: #1}\else
  \providecommand{\doi}{doi: \begingroup \urlstyle{rm}\Url}\fi

\bibitem[Ahn et~al.(2025)Ahn, Xu, Abreu, Fan, Magakyan, Sharma, Zhan, and
  Langford]{ahn2025dion}
Ahn, K., Xu, B., Abreu, N., Fan, Y., Magakyan, G., Sharma, P., Zhan, Z., and
  Langford, J.
\newblock {Dion}: Distributed orthonormalized updates.
\newblock \emph{arXiv preprint arXiv:2504.05295}, 2025.

\bibitem[Amsel et~al.(2026)Amsel, Persson, Musco, and
  Gower]{amsel2025polarexpress}
Amsel, N., Persson, D., Musco, C., and Gower, R.~M.
\newblock The {Polar Express}: Optimal matrix sign methods and their
  application to the {Muon} algorithm.
\newblock In \emph{International Conference on Learning Representations
  (ICLR)}, 2026.

\bibitem[Anson et~al.(2026)Anson, Houghton, and Milsom]{anson2026smuon}
Anson, B., Houghton, C., and Milsom, E.
\newblock Approximate {Muon} with low-rank adapters.
\newblock \emph{arXiv preprint arXiv:2608.14492}, 2026.

\bibitem[Bernstein \& Newhouse(2024{\natexlab{a}})Bernstein and
  Newhouse]{bernstein2024modular}
Bernstein, J. and Newhouse, L.
\newblock Modular duality in deep learning.
\newblock \emph{arXiv preprint arXiv:2410.21265}, 2024{\natexlab{a}}.

\bibitem[Bernstein \& Newhouse(2024{\natexlab{b}})Bernstein and
  Newhouse]{bernstein2024old}
Bernstein, J. and Newhouse, L.
\newblock Old optimizer, new norm: An anthology.
\newblock \emph{arXiv preprint arXiv:2409.20325}, 2024{\natexlab{b}}.

\bibitem[Chaitanya et~al.(2026)Chaitanya, Zhou, and
  Gionis]{chaitanya2026finegrained}
Chaitanya, M., Zhou, T., and Gionis, A.
\newblock Does {Muon} need fine-grained spectral shaping?
\newblock \emph{arXiv preprint arXiv:2610.07497}, 2026.

\bibitem[Cobbe et~al.(2021)Cobbe, Kosaraju, Bavarian, Chen, Jun, Kaiser,
  Plappert, Tworek, Hilton, Nakano, et~al.]{cobbe2021gsm8k}
Cobbe, K., Kosaraju, V., Bavarian, M., Chen, M., Jun, H., Kaiser, L., Plappert,
  M., Tworek, J., Hilton, J., Nakano, R., et~al.
\newblock Training verifiers to solve math word problems.
\newblock \emph{arXiv preprint arXiv:2110.14168}, 2021.

\bibitem[{Dao-AILab}(2025)]{dao2025gramns}
{Dao-AILab}.
\newblock Gram {Newton--Schulz}: Symmetric gram-space orthogonalization for
  {Muon}.
\newblock \url{https://github.com/Dao-AILab/gram-newton-schulz}, 2025.

\bibitem[Defazio et~al.(2024)Defazio, Yang, Mehta, Mishchenko, Khaled, and
  Cutkosky]{defazio2024road}
Defazio, A., Yang, X.~A., Mehta, H., Mishchenko, K., Khaled, A., and Cutkosky,
  A.
\newblock The road less scheduled.
\newblock In \emph{Advances in Neural Information Processing Systems
  (NeurIPS)}, 2024.

\bibitem[Fan et~al.(2026)Fan, Liu, Hong, Kompella, and Liu]{fan2026pion}
Fan, C., Liu, G., Hong, M., Kompella, R.~R., and Liu, S.
\newblock Rethinking {Muon} beyond pretraining: Spectral failures and high-pass
  remedies for {VLA} and {RLVR}.
\newblock \emph{arXiv preprint arXiv:2605.19282}, 2026.

\bibitem[Frans et~al.(2025)Frans, Abbeel, and Levine]{frans2025whitening}
Frans, K., Abbeel, P., and Levine, S.
\newblock What really matters in matrix-whitening optimizers?
\newblock \emph{arXiv preprint arXiv:2510.25000}, 2025.

\bibitem[Fukaya et~al.(2020)Fukaya, Kannan, Nakatsukasa, Yamamoto, and
  Yanagisawa]{fukaya2020shifted}
Fukaya, T., Kannan, R., Nakatsukasa, Y., Yamamoto, Y., and Yanagisawa, Y.
\newblock Shifted {CholeskyQR} for computing the {QR} factorization of
  ill-conditioned matrices.
\newblock \emph{SIAM Journal on Scientific Computing}, 42\penalty0
  (1):\penalty0 A477--A503, 2020.

\bibitem[Gao et~al.(2024)Gao, Tow, Abbasi, Biderman, Black, DiPofi, Foster,
  Golding, Hsu, Le~Noac'h, et~al.]{gao2024evalharness}
Gao, L., Tow, J., Abbasi, B., Biderman, S., Black, S., DiPofi, A., Foster, C.,
  Golding, L., Hsu, J., Le~Noac'h, A., et~al.
\newblock A framework for few-shot language model evaluation.
\newblock Zenodo, 2024.

\bibitem[Gavish \& Donoho(2017)Gavish and Donoho]{gavish2017optimal}
Gavish, M. and Donoho, D.~L.
\newblock Optimal shrinkage of singular values.
\newblock \emph{IEEE Transactions on Information Theory}, 63\penalty0
  (4):\penalty0 2137--2152, 2017.

\bibitem[Goyal \& Ramkumar(2026)Goyal and Ramkumar]{goyal2026spectrally}
Goyal, V. and Ramkumar, R.
\newblock Spectrally targeted {Muon}.
\newblock \emph{arXiv preprint arXiv:2610.10965}, 2026.

\bibitem[Graves et~al.(2006)Graves, Fern{\'a}ndez, Gomez, and
  Schmidhuber]{graves2006ctc}
Graves, A., Fern{\'a}ndez, S., Gomez, F., and Schmidhuber, J.
\newblock Connectionist temporal classification: Labelling unsegmented sequence
  data with recurrent neural networks.
\newblock In \emph{International Conference on Machine Learning (ICML)}, 2006.

\bibitem[Gulati et~al.(2020)Gulati, Qin, Chiu, Parmar, Zhang, Yu, Han, Wang,
  Zhang, Wu, and Pang]{gulati2020conformer}
Gulati, A., Qin, J., Chiu, C.-C., Parmar, N., Zhang, Y., Yu, J., Han, W., Wang,
  S., Zhang, Z., Wu, Y., and Pang, R.
\newblock Conformer: Convolution-augmented {Transformer} for speech
  recognition.
\newblock In \emph{Interspeech}, 2020.

\bibitem[Gupta et~al.(2018)Gupta, Koren, and Singer]{gupta2018shampoo}
Gupta, V., Koren, T., and Singer, Y.
\newblock Shampoo: Preconditioned stochastic tensor optimization.
\newblock In \emph{International Conference on Machine Learning (ICML)}, 2018.

\bibitem[Hayou et~al.(2024)Hayou, Ghosh, and Yu]{hayou2024loraplus}
Hayou, S., Ghosh, N., and Yu, B.
\newblock {LoRA+}: Efficient low rank adaptation of large models.
\newblock In \emph{International Conference on Machine Learning (ICML)}, 2024.

\bibitem[Higham(2008)]{higham2008functions}
Higham, N.~J.
\newblock \emph{Functions of Matrices: Theory and Computation}.
\newblock SIAM, 2008.

\bibitem[Hu et~al.(2022)Hu, Shen, Wallis, Allen-Zhu, Li, Wang, Wang, and
  Chen]{hu2022lora}
Hu, E.~J., Shen, Y., Wallis, P., Allen-Zhu, Z., Li, Y., Wang, S., Wang, L., and
  Chen, W.
\newblock {LoRA}: Low-rank adaptation of large language models.
\newblock In \emph{International Conference on Learning Representations
  (ICLR)}, 2022.

\bibitem[Hu et~al.(2024)Hu, Tu, Han, He, Cui, Long, Zheng, Fang, Huang, Zhao,
  et~al.]{hu2024minicpm}
Hu, S., Tu, Y., Han, X., He, C., Cui, G., Long, X., Zheng, Z., Fang, Y., Huang,
  Y., Zhao, W., et~al.
\newblock {MiniCPM}: Unveiling the potential of small language models with
  scalable training strategies.
\newblock \emph{arXiv preprint arXiv:2404.06395}, 2024.

\bibitem[Jordan et~al.(2024)Jordan, Jin, Boza, You, Cesista, Newhouse, and
  Bernstein]{jordan2024muon}
Jordan, K., Jin, Y., Boza, V., You, J., Cesista, F., Newhouse, L., and
  Bernstein, J.
\newblock Muon: An optimizer for hidden layers in neural networks.
\newblock Technical Report, 2024.

\bibitem[Karras et~al.(2024)Karras, Aittala, Lehtinen, Hellsten, Aila, and
  Laine]{karras2024analyzing}
Karras, T., Aittala, M., Lehtinen, J., Hellsten, J., Aila, T., and Laine, S.
\newblock Analyzing and improving the training dynamics of diffusion models.
\newblock In \emph{IEEE/CVF Conference on Computer Vision and Pattern
  Recognition (CVPR)}, 2024.

\bibitem[Kingma \& Ba(2015)Kingma and Ba]{kingma2015adam}
Kingma, D.~P. and Ba, J.
\newblock Adam: A method for stochastic optimization.
\newblock In \emph{International Conference on Learning Representations
  (ICLR)}, 2015.

\bibitem[Kovalev(2025)]{kovalev2025orthogonalization}
Kovalev, D.
\newblock Understanding gradient orthogonalization for deep learning via
  {Non-Euclidean} trust-region optimization.
\newblock \emph{arXiv preprint arXiv:2503.12645}, 2025.

\bibitem[Li et~al.(2025)Li, Liu, Liang, Chen, and Zhao]{li2025normuon}
Li, Z., Liu, L., Liang, C., Chen, W., and Zhao, T.
\newblock {NorMuon}: Making {Muon} more efficient and scalable.
\newblock \emph{arXiv preprint arXiv:2510.05491}, 2025.

\bibitem[Liu et~al.(2025)Liu, Su, Yao, Jiang, Lai, Du, Qin, Xu, Lu, Yan,
  et~al.]{liu2025muonscalable}
Liu, J., Su, J., Yao, X., Jiang, Z., Lai, G., Du, Y., Qin, Y., Xu, W., Lu, E.,
  Yan, J., et~al.
\newblock Muon is scalable for {LLM} training.
\newblock \emph{arXiv preprint arXiv:2502.16982}, 2025.

\bibitem[Liu et~al.(2022)Liu, Mao, Wu, Feichtenhofer, Darrell, and
  Xie]{liu2022convnext}
Liu, Z., Mao, H., Wu, C.-Y., Feichtenhofer, C., Darrell, T., and Xie, S.
\newblock A {ConvNet} for the 2020s.
\newblock In \emph{IEEE/CVF Conference on Computer Vision and Pattern
  Recognition (CVPR)}, 2022.

\bibitem[Liu et~al.(2026)Liu, Zhang, Wang, Zhao, Su, Yang, and
  Zhang]{liu2026muon2}
Liu, Z., Zhang, R., Wang, Z., Zhao, Y., Su, Y., Yang, Z., and Zhang, Z.
\newblock {Muon$^2$}: Boosting {Muon} via adaptive second-moment
  preconditioning.
\newblock \emph{arXiv preprint arXiv:2604.09967}, 2026.

\bibitem[Loshchilov \& Hutter(2019)Loshchilov and
  Hutter]{loshchilov2019decoupled}
Loshchilov, I. and Hutter, F.
\newblock Decoupled weight decay regularization.
\newblock In \emph{International Conference on Learning Representations
  (ICLR)}, 2019.

\bibitem[Milsom(2026)]{milsom2026muontikh}
Milsom, E.
\newblock {MuonTikh}: Implicit and explicit {Tikhonov} regularisation in
  {Muon}.
\newblock \url{https://edwardmilsom.github.io/blog/muon_ns_tikhonov/}, 2026.

\bibitem[Nakatsukasa et~al.(2010)Nakatsukasa, Bai, and
  Gygi]{nakatsukasa2010optimizing}
Nakatsukasa, Y., Bai, Z., and Gygi, F.
\newblock Optimizing {Halley's} iteration for computing the matrix polar
  decomposition.
\newblock \emph{SIAM Journal on Matrix Analysis and Applications}, 31\penalty0
  (5):\penalty0 2700--2720, 2010.

\bibitem[Penedo et~al.(2024)Penedo, Kydl{\'\i}{\v{c}}ek, Allal, Lozhkov,
  Mitchell, Raffel, Von~Werra, and Wolf]{penedo2024fineweb}
Penedo, G., Kydl{\'\i}{\v{c}}ek, H., Allal, L.~B., Lozhkov, A., Mitchell, M.,
  Raffel, C., Von~Werra, L., and Wolf, T.
\newblock The {FineWeb} datasets: Decanting the web for the finest text data at
  scale.
\newblock \emph{Advances in Neural Information Processing Systems (NeurIPS)},
  2024.

\bibitem[Pethick et~al.(2025)Pethick, Xie, Antonakopoulos, Zhu, Silveti-Falls,
  and Cevher]{pethick2025scion}
Pethick, T., Xie, W., Antonakopoulos, K., Zhu, Z., Silveti-Falls, A., and
  Cevher, V.
\newblock Training deep learning models with norm-constrained {LMOs}.
\newblock In \emph{International Conference on Machine Learning (ICML)}, 2025.

\bibitem[Shazeer \& Stern(2018)Shazeer and Stern]{shazeer2018adafactor}
Shazeer, N. and Stern, M.
\newblock Adafactor: Adaptive learning rates with sublinear memory cost.
\newblock In \emph{International Conference on Machine Learning (ICML)}, 2018.

\bibitem[Shulgin et~al.(2025)Shulgin, AlRashed, Orabona, and
  Richt{\'a}rik]{shulgin2025inexact}
Shulgin, E., AlRashed, S., Orabona, F., and Richt{\'a}rik, P.
\newblock Beyond the ideal: Analyzing the inexact {Muon} update.
\newblock \emph{arXiv preprint arXiv:2510.19933}, 2025.

\bibitem[Shulgin et~al.(2026)Shulgin, Laing, Orvieto, and
  Richt{\'a}rik]{shulgin2026quadratic}
Shulgin, E., Laing, S., Orvieto, A., and Richt{\'a}rik, P.
\newblock A quadratic lens on {Muon's} polar update: Benefits, pitfalls, and
  the role of {Newton--Schulz}.
\newblock \emph{arXiv preprint arXiv:2610.30280}, 2026.

\bibitem[Si et~al.(2025)Si, Zhang, and Shen]{si2025adamuon}
Si, C., Zhang, D., and Shen, W.
\newblock {AdaMuon}: Adaptive {Muon} optimizer.
\newblock \emph{arXiv preprint arXiv:2507.11005}, 2025.

\bibitem[Vyas et~al.(2025{\natexlab{a}})Vyas, Morwani, and
  Kakade]{vyas2025soapmuon}
Vyas, N., Morwani, D., and Kakade, S.
\newblock {SOAP\_MUON}: Combining {SOAP} eigenbasis preconditioning with
  {Newton--Schulz} orthogonalization.
\newblock \url{https://github.com/nikhilvyas/SOAP_MUON}, 2025{\natexlab{a}}.

\bibitem[Vyas et~al.(2025{\natexlab{b}})Vyas, Morwani, Zhao, Kwun, Shapira,
  Brandfonbrener, Janson, and Kakade]{vyas2025soap}
Vyas, N., Morwani, D., Zhao, R., Kwun, M., Shapira, I., Brandfonbrener, D.,
  Janson, L., and Kakade, S.
\newblock {SOAP}: Improving and stabilizing {Shampoo} using {Adam}.
\newblock In \emph{International Conference on Learning Representations
  (ICLR)}, 2025{\natexlab{b}}.

\bibitem[Wang et~al.(2019)Wang, Singh, Michael, Hill, Levy, and
  Bowman]{wang2019glue}
Wang, A., Singh, A., Michael, J., Hill, F., Levy, O., and Bowman, S.~R.
\newblock {GLUE}: A multi-task benchmark and analysis platform for natural
  language understanding.
\newblock In \emph{International Conference on Learning Representations
  (ICLR)}, 2019.

\bibitem[Wick et~al.(2019)Wick, Judd, and Holt]{wick2019performance}
Wick, R.~R., Judd, L.~M., and Holt, K.~E.
\newblock Performance of neural network basecalling tools for {Oxford Nanopore}
  sequencing.
\newblock \emph{Genome Biology}, 20\penalty0 (1):\penalty0 129, 2019.

\bibitem[Wu et~al.(2026)Wu, Shah, Silwal, and Zhang]{wu2026dynmuon}
Wu, F., Shah, R., Silwal, S., and Zhang, Q.
\newblock {DynMuon}: A dynamic spectral shaping view of {Muon}.
\newblock \emph{arXiv preprint arXiv:2605.17109}, 2026.

\bibitem[Yang(2026)]{yang2026prism}
Yang, Y.
\newblock {PRISM}: Structured optimization via anisotropic spectral shaping.
\newblock \emph{arXiv preprint arXiv:2602.03096}, 2026.

\bibitem[Yu et~al.(2026)Yu, Heo, Yun, and Han]{yu2026foam}
Yu, J., Heo, B., Yun, S., and Han, D.
\newblock Factored one-sided {Adam}-moment for practical and scalable {SOAP}.
\newblock \emph{arXiv preprint arXiv:2611.16905}, 2026.

\bibitem[Zhang et~al.(2026)Zhang, Xing, Huang, Lv, Zhou, Qiu, Guo, and
  Chen]{zhang2026mousse}
Zhang, Y., Xing, S., Huang, J., Lv, K., Zhou, Y., Qiu, X., Guo, Q., and Chen,
  K.
\newblock {Mousse}: Rectifying the geometry of {Muon} with curvature-aware
  preconditioning.
\newblock \emph{arXiv preprint arXiv:2603.09697}, 2026.

\bibitem[Zhao et~al.(2024)Zhao, Zhang, Chen, Wang, Anandkumar, and
  Tian]{zhaogalore2024}
Zhao, J., Zhang, Z., Chen, B., Wang, Z., Anandkumar, A., and Tian, Y.
\newblock {GaLore}: Memory-efficient {LLM} training by gradient low-rank
  projection.
\newblock In \emph{International Conference on Machine Learning (ICML)}, 2024.

\end{thebibliography}
\end{document}